\documentclass{article}

\PassOptionsToPackage{authoryear,round}{natbib}
\usepackage[preprint]{neurips_2026}

\usepackage[utf8]{inputenc}
\usepackage[T1]{fontenc}
\usepackage{hyperref}
\usepackage{url}
\usepackage{xurl}
\usepackage{graphicx}
\usepackage{booktabs}
\usepackage{microtype}
\usepackage{xcolor}
\usepackage{dsfont}
\usepackage{enumitem}
\usepackage{arydshln}
\usepackage[flushleft]{threeparttable}
\usepackage{amsmath}
\usepackage{amssymb}
\usepackage{wasysym,marvosym}
\usepackage{algorithm}
\usepackage{algpseudocode}
\makeatletter
\providecommand*{\theHALG@line}{}
\renewcommand*{\theHALG@line}{\thealgorithm.\arabic{ALG@line}}
\makeatother
\usepackage{caption}

\usepackage{bbding}
\usepackage{nicefrac}
\usepackage{tablefootnote}
\usepackage[nameinlink]{cleveref}
\usepackage{bbm}
\usepackage{multirow}
\usepackage{placeins}
\usepackage{colortbl}
\usepackage{bm}
\usepackage{makecell}
\usepackage{array}
\usepackage{calc}

\definecolor{catBlue}{HTML}{2A6FB5}
\definecolor{catPurple}{HTML}{6E3FA3}
\definecolor{catTeal}{HTML}{1F6F6B}
\definecolor{catRed}{HTML}{C0392B}
\definecolor{cellGreen}{HTML}{6CC180}
\definecolor{cellGray}{HTML}{ECECEC}

\renewcommand{\arraystretch}{1.08}

\newcommand{\sys}{NOVA}

\providecommand{\Description}[1]{}

\graphicspath{{figures/}}

\title{NOVA-AutoResearch: A Self-Evolving Swarm of AI Researchers for Open-Ended Optimization}
\newcommand{\novacorecontributors}{Jiawei~Sun, Ruijie~Ye, Zhennan~Pang, Yihao~Song,
  Zijun~Chen, Chaoyang~Ouyang, Siru~Chen,
  Xianting~Huang\texorpdfstring{~(Intern)}{},
  Xiyu~Wang\texorpdfstring{~(Intern)}{}, Yuling~Xiong,
  Jiahe~Yu\texorpdfstring{~(Intern)}{},
  Kaihui~Wu\texorpdfstring{~(Intern)}{}, Chao~Zhou,
  Junwei~Pan, Chengguo~Yin, Haijie~Gu,
  Irwin~King\texorpdfstring{~(The Chinese University of Hong Kong)}{}}
\newcommand{\novacontributors}{Shaohua~Liu, Shudong~Huang, Qingsong~Luo,
  Shaoxin~Liu, Changyuan~Cui, Hanbin~Wang, Zhigang~Jiang, Xi~Chen,
  Lingling~Li, Xing~Zhou, Liang~Fang, Yilong~Sun, Liwen~Xiao,
  Ze'en~Xu, Zhenzhen~Chai, Henghuan~Wang, Shijie~Quan, Bo~Fu,
  Zhangbin~Zhu, Lei~Xiao, Qin~Xie, Anduin~Jiang}
\newcommand{\novaauthors}{\novacorecontributors, \novacontributors}
\author{NOVA Team}
\hypersetup{
  pdftitle={NOVA-AutoResearch: A Self-Evolving Swarm of AI Researchers for Open-Ended Optimization},
  pdfauthor={\novaauthors},
  pdfsubject={Self-evolving AI research for open-ended optimization},
  pdfkeywords={autonomous research, multi-agent systems, open-ended optimization,
    recommendation systems, online experimentation}
}

\makeatletter
\renewcommand{\@toptitlebar}{%
  \hrule height 1.5\p@
  \vskip 0.25in
  \vskip -\parskip
}
\renewcommand{\@bottomtitlebar}{%
  \vskip 0.29in
  \vskip -\parskip
  \hrule height 1.5\p@
  \vskip 0.09in
}
\makeatother

\renewenvironment{abstract}{%
  \vskip 0.075in
  \centerline{\large\bfseries Abstract}
  \vspace{0.5ex}
  \begin{list}{}{%
    \setlength{\leftmargin}{0.25in}%
    \setlength{\rightmargin}{0.25in}%
  }%
  \item\relax
}{%
  \end{list}
  \vskip 1ex
}

\begin{document}

\noindent
\includegraphics[trim={32.8 43.5 23.4 42.3},clip,height=4mm]{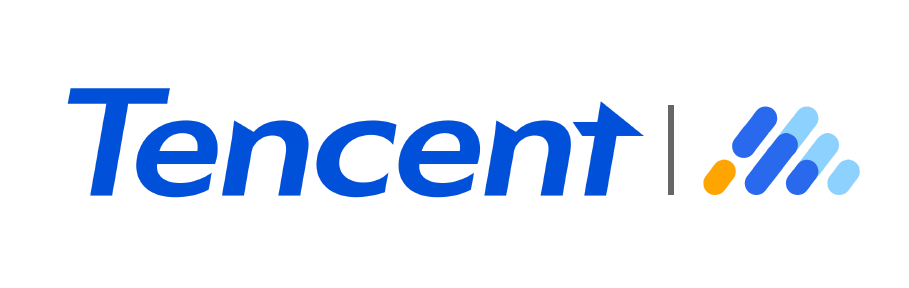}\par
\vspace{-0.05in}
\maketitle

\begin{abstract}

As AI systems evolve from passive assistants into tool-using agents, they can
increasingly participate directly in open-ended optimization. For tasks that support
\emph{repeated intervention and reliable evaluation}, improvement need not occur in a
single step, but can proceed through cycles of hypothesis, execution,
evaluation, and revision. Across engineering optimization tasks, this shifts
practitioners from manually refining every candidate toward specifying
objectives and constraints, constructing trustworthy evaluators, and defining
operational boundaries.
Existing systems demonstrate the practical value of agent-driven research. Yet
many remain workflow-centric, with agents operating within predefined stages
and roles. At the exploration level, they either follow a single lineage or
rely on hand-designed mechanisms for branching and selection.
We present \sys{}, a self-evolving, agent-centric swarm of AI researchers for
optimization tasks with well-defined evaluation metrics.
Through shared experimental state, each research agent observes the others as
part of its evolving environment and maintains a distinct research preference,
diversifying the swarm's exploration. Under a fixed budget, agent concurrency
governs the breadth--depth trade-off, while budget-mediated selection determines
which agents remain active. Role Evolution distills both successful and failed
trajectories into updated agent policies. \sys{}'s knowledge loop
integrates external literature, business knowledge, and experimental evidence
through on-demand research and an agent-facing LLM Wiki, while a Reflector
maintains an external Wiki for human readers. Across open-ended optimization
benchmarks, we study four task families: recommendation model
optimization, learning-algorithm optimization, low-level performance
engineering, and constrained mathematical optimization. We further validate
\sys{} through competition against human
teams and production deployment.
\sys{} ranks \textit{1st} among 630 participating teams in the preliminary round
and \textit{4th} among 20 finalist teams in the final round of the Tencent
Advertising Algorithm Competition, and delivers GMV lifts of $2.2\%$ and
$1.3\%$ in two human-approved online A/B tests on Weixin Moments. The
completed evidence shows that \sys{}
has already shifted optimization from
\emph{AI-in-the-human-loop} to \emph{human-in-the-AI-loop}, where humans define
objectives and boundaries and intervene only when needed.

\end{abstract}

\section{Introduction}

Open-ended optimization often advances through repeated cycles of proposing,
evaluating, and revising candidate solutions, with each result informing the
next step. In conventional practice, practitioners guide this process by
formulating hypotheses, diagnosing failures, and deciding which ideas to pursue,
combine, or abandon. Even when candidate execution and evaluation can be
automated and parallelized, exploration remains limited by the expertise and
attention available to guide these decisions. No individual can remain equally
familiar with every relevant approach, follow the full research literature, or
identify every promising combination of ideas. Consequently, potentially
valuable directions may remain unexplored even when ample computational
resources are available.

\begin{figure*}[tb]
\begin{center}
\includegraphics[width=\linewidth]{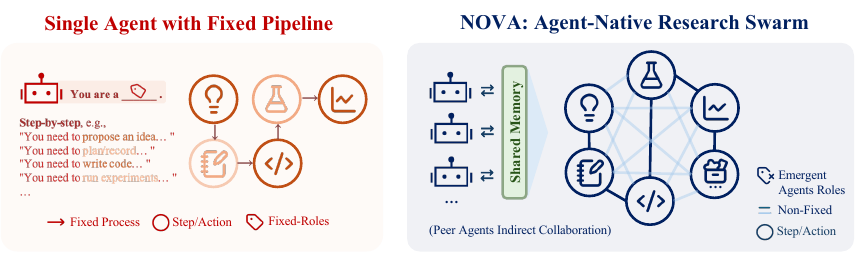}
\caption{From static agent automation to a self-evolving research swarm.
Left: a single agent follows a predefined sequence of operations.
Right: \sys{} agents choose research actions from current evidence and
collaborate indirectly through shared memory. Each fresh session is initialized
from persistent agent state and collaboration context; the agent selects a
research direction or validated ideas to combine, autonomously implements and
evaluates candidates, and decides when to stop. Findings and optional memory
consolidation support subsequent sessions, allowing parallel exploration and
reuse of prior results while authoritative evaluation remains fixed.}
\label{fig:paradigm}
\end{center}
\end{figure*}

Tool-using LLM agents offer a way past this human-attention bottleneck: they
can inspect codebases, run training and evaluation pipelines, diagnose
failures, and refine hypotheses directly from empirical outcomes. Crucially,
this shifts the bar from one-shot problem solving to sustained iterative
improvement. Whenever interventions can be repeated under a reliable evaluator,
an agent can compound small validated gains over many cycles, while
practitioners focus on framing objectives, building trustworthy evaluators, and
enforcing operational guardrails.

Recent systems have shown that agents can carry out substantial parts of model
development. The open challenge is to turn this task-level capability into a
research organization that scales and improves over time. Doing so requires
both coordinated parallel exploration among multiple AI researchers and
adaptation of the organization from its own experimental evidence. Existing
approaches address parts of this challenge at different levels.
AutoML~\citep{thornton2013autoweka,feurer2015autosklearn} and neural architecture
search~\citep{zoph2017nas} automate decisions within search spaces specified in
advance. LLM-based research agents expand the editable surface to code and
experimental artifacts, as demonstrated by systems such as AI
Scientist~\citep{lu2024aiscientist}. Production-facing systems have further
brought agent-driven model iteration into deployed recommenders.
Google's Self-Evolving Recommendation System~\citep{wang2026selfevolvingrec}
reports production launches at YouTube, Meta's Ranking Engineer
Agent~\citep{kumar2026rea} runs multi-day advertising-ranking experiments, and
AgentX~\citep{agentx} connects idea generation, production-code development,
and online evaluation.

These systems establish the practical value of agent-driven model iteration,
but two limitations remain. First, many retain a predefined stage order, role
topology, or division of labor. Even when individual stages adapt or their
harnesses evolve, orchestration constrains how an agent can reorganize research
from current evidence, leaving the process workflow-centric rather than
agent-centric. Second, most existing approaches remain candidate-centric,
organizing progress through sequential or round-based improvement without an
explicit branching structure. The few systems that maintain cross-candidate
structure rely on centralized or hand-set controls. The AI
Scientist-v2~\citep{yamada2025aiscientistv2} centrally selects branches and uses
additional diversity and depth rules, while AgentX~\citep{agentx} maintains
lineages through a phased composition policy and fixed-cadence challenger
rounds. These controls counter narrowing or premature convergence, but encode
task-dependent trade-offs as constants fixed in advance. They can restrict how
agents reorganize exploration from new evidence, introduce failure modes such
as premature pruning or low-value resource allocation, and require retuning
when the task or budget changes. Graph-level exploration therefore remains
coupled to task-specific orchestration rather than distributed across
multiple agents. The first limitation concerns how an agent
executes research, whereas the second concerns how exploration is governed
across candidates.

Our earlier NOVA deployment~\citep{liu2026nova} relied on human-selected
improvement directions and research papers, with predefined specialist agents
executing tasks through a fixed workflow. We upgrade \sys{} into a
self-evolving, agent-centric swarm of AI researchers for open-ended
optimization, whose agents autonomously select research ideas and papers and
decide their next actions from current evidence. Multiple agents with distinct
research preferences explore asynchronously through shared experimental state,
treating one another's activity as part of their evolving environment. Idea
claims reduce duplicate exploration, while shared validated findings allow any
agent to inherit and extend promising candidates. Under a fixed budget, agent
concurrency controls the breadth--depth trade-off.

Within this architecture, the other agents form part of each agent's
environment. Their registered directions, findings, and lineage updates change
the shared state on which the agent conditions its next session. Operating in
this evolving shared environment, each agent follows an \emph{agent-native}
execution model and conditions its decisions on the current experimental state,
shared evidence, and available resources. Through guarded tools, it can inspect
prior results, modify candidate code, launch experiments, request protected
evaluation, pivot directions, and perform other research actions as needed.
Agents may adapt how they conduct research, but they cannot change permission
boundaries, resource budgets, the authoritative evaluator, or
production-admission rules.

We call \sys{} \emph{self-evolving} because experience changes both the
composition of the active swarm and how each agent behaves. At the swarm level,
each agent has a budget that determines whether it can launch further
sessions. Executing a session consumes budget, while an agent earns budget
when its validated finding is inherited by later experiments or when its
candidate improves the incumbent. Agents whose remaining budget cannot support
another session leave active exploration, and new agents may enter with fresh
budget. Budget therefore acts as a resource-selection signal rather than a
market price. At the agent level, Role Evolution summarizes the complete
trajectory and outcome of a session, including both success and failure,
into an updated reusable policy for later decisions.

\sys{} also builds a knowledge loop connecting external research, business
knowledge, and internal experiments. Deep Research supplies contextualized leads
and suggestions, while an agent-facing LLM Wiki compiles source materials and
experimental records into linked, versioned pages. Agents can retrieve existing
knowledge or request further research, tracing recommendations back to their
supporting evidence. A complementary Reflector distills experiment facts into
an external, human-facing \sys{} Wiki, where practitioners can inspect techniques, follow
their validation history, and reuse findings. Later agents can build on prior
results and source-grounded methods, while people can inspect the evidence
behind the system's progress. The research process produces two coupled
outputs---validated model candidates and reusable, auditable research knowledge.

To test benchmark breadth,
\Cref{sec:benchmark_evaluation} studies four task families:
recommendation model optimization, learning-algorithm optimization, low-level
performance engineering, and constrained mathematical optimization. We further
validate \sys{} through competition against human teams and production
deployment. In the Tencent
Advertising Algorithm Competition (TAAC~2026), \sys{} ranks first among 630
participating teams in the preliminary round (2M samples) and ranks fourth
among the 20 finalist teams in the final round (40M samples). In
production, the same research process produces 51 improved generative-retrieval
candidates on Channels and eight Moments pCVR improvements independently
validated through full-data training and online streaming. Among the eight
validated Moments pCVR candidates, two entered human-approved online A/B tests
on Weixin Moments and achieved GMV lifts of $2.2\%$ and $1.3\%$, respectively.
These stages connect repeatable offline optimization, comparison with human
teams under an external protocol, and conversion into business value while
preserving production approval. The completed evidence shows that \sys{} has
shifted optimization from \emph{AI-in-the-human-loop} to
\emph{human-in-the-AI-loop}, where humans define objectives and boundaries and
intervene only when needed.

The main contributions of this work are:
\begin{itemize}
    \item \textbf{An agent-centric research swarm for open-ended optimization.}
    Multiple research agents coordinate through shared experimental state and
    choose which ideas and findings to extend over a shared lineage DAG.
    Rather than relying on hand-designed branch quotas, fixed cadences, or depth
    limits, \sys{} controls exploration breadth through the number of concurrent
    research agents. Budget-mediated survival determines which agents retain
    capacity for additional sessions.

    \item \textbf{Self-evolution at the swarm and agent levels.} Agent budgets
    determine which agents remain active in the swarm, with rewards assigned
    through experiment inheritance and incumbent improvement. Role Evolution
    converts each agent's successful and failed trajectories into an updated
    policy for later decisions.

    \item \textbf{A knowledge layer for research and organizational learning.}
    On-demand Deep Research and an agent-facing LLM Wiki connect
    external methods, business context, and experimental evidence to later
    exploration. A complementary Reflector maintains an external \sys{} Wiki
    for human inspection and reuse.

    \item \textbf{Four task families, human competition, and production
    deployment.} We evaluate the same research system across four open-ended
    optimization task families and further validate it through competition
    against human teams and real-world production deployment.
\end{itemize}

\section{Related Work}

\subsection{Automated Machine Learning and Model Optimization}
\label{sec:rw_automl}
Automated machine learning (AutoML) broadens model optimization from tuning a
fixed algorithm to automating decisions across a machine-learning pipeline.
Auto-WEKA~\citep{thornton2013autoweka} formulates algorithm selection and
hyperparameter optimization jointly, while
auto-sklearn~\citep{feurer2015autosklearn} also automates preprocessing,
classifier selection, and ensemble construction. HPO and NAS are two prominent
directions within this broader program: random search~\citep{bergstra2012random}
provides a strong HPO baseline, while NAS~\citep{zoph2017nas} searches network
structures assembled from predefined operators. Across these formulations, the
components, interfaces, and legal combinations are specified before search.

This boundary matters because performance can depend strongly on the
human-designed search space. Within widely used cell-based spaces, reproduction
studies find that random search with weight sharing can attain errors of the
same order as reproduced NAS baselines, that strong priors are already encoded
in the space, and that weight sharing can distort candidate
rankings~\citep{li2019random,yu2019evaluating,yang2020nas}.
These findings are not universal: TuNAS~\citep{bender2020tunas} shows that, on a
large-scale realistic task, additional compute does not necessarily allow
random search to match a learned search method. The narrower conclusion is that
the expressive capacity of a human-delimited space bounds the solutions that
search can reach.

AutoML-Zero~\citep{real2020automlzero} and
AutoCTR~\citep{song2020autoctr} substantially widen the space to complete
learning programs or recommender-architecture graphs, yet their primitives and
interfaces remain human-specified. The limitation is therefore not that AutoML
cannot automate a complete pipeline, but that it operates over choices declared
in advance. Open-ended model engineering also revises feature construction,
objectives, optimization, and training code. LLM-based research agents provide
a complementary mechanism by reasoning over experimental evidence and
proposing code changes that were not explicitly enumerated before a run.

\subsection{LLM-Driven Autonomous Research}
\label{sec:rw_autoresearch}

Representative research-agent systems first illustrate how previously separate
research activities can be connected into executable processes. The AI
Scientist~\citep{lu2024aiscientist} starts from a human-provided code template
and covers idea generation, code modification, experimentation, visualization,
paper writing, and simulated review. Agent
Laboratory~\citep{schmidgall2025agentlab} starts from a human-provided idea and
assigns role-specialized agents to literature review, experimentation, and
report writing, with researcher feedback available at each stage.
AI-Researcher~\citep{tang2025airesearcher} instead starts from a specified
domain and reference collection and coordinates specialized agents across
knowledge acquisition, idea generation, algorithm design, validation, and
documentation. These systems connect research inputs to code and manuscript
outputs, but their automation boundaries differ in the topic, references, code
base, and feedback that humans must provide.

Other systems emphasize long-horizon state, recovery, and traceability. The AI
Scientist-v2~\citep{yamada2025aiscientistv2} removes the requirement for a
human-authored code template and uses an experiment manager to coordinate
progressive agentic tree search across hypothesis formation, experimentation,
analysis, and writing. It expands several nodes in parallel, but branch
selection remains centralized in the manager: an LLM evaluator identifies
promising nodes, predefined rules balance debugging against refinement, and the
best node seeds the next stage. Repeatedly favoring descendants of the incumbent
can narrow the nominal tree toward a dominant lineage, while preserving breadth
requires additional hand-designed diversity and depth rules.
AiScientist~\citep{chen2026aiscientist} focuses more narrowly on long-horizon ML
research engineering and uses a File-as-Bus workspace to preserve plans,
experimental records, failure diagnoses, and summaries across roles and
invocations.
AutoResearchClaw~\citep{liu2026autoresearchclaw} combines a staged process with
multi-agent debate, Pivot/Refine decisions, checkpoint recovery, protected
evaluation, result registration, citation verification, and a cross-run lesson
store. These designs treat research as a long-running software process whose
intermediate state must persist and whose conclusions must remain grounded in
inspectable artifacts.

A related line of work studies collaboration and knowledge accumulation across
parallel agents or repeated runs. Anthropic's \emph{Automated Weak-to-Strong
Researcher} report~\citep{anthropic2026aar} runs multiple alignment researchers
in independent sandboxes, with a shared forum and code store and a remote
evaluation interface. AgentRxiv~\citep{schmidgall2025agentrxiv} provides a
centralized preprint server through which distributed agent laboratories can
retrieve and extend one another's reports, while humans continue to provide the
research direction and initial instructions. CORAL~\citep{qu2026coral}
coordinates asynchronous, long-running agents for open-ended mathematical,
algorithmic, and systems problems through shared persistent memory, isolated
workspaces, and evaluator separation.

\subsection{Agent-Driven Recommender Engineering and Self-Iteration}
\label{sec:rw_rec_engineering}

Agent-driven recommender engineering places an LLM agent in the role of a
recommendation or ML engineer, revising features, ranking policies, system
configurations, model code, or architectures in response to experimental
evidence.

Many systems close the loop over bounded, well-specified interfaces.
Agent0~\citep{skrlj2025agent0} tunes feature-construction prompts from oracle
feedback, VirtualMLE~\citep{cao2026virtualmle} searches configurations of fixed
sequential-recommender backbones and distills tuning heuristics, and
GEARS~\citep{yun2026gears} discovers ranking policies in a programmable
environment. Production-facing systems add online evidence and persistent
memory: Sortify~\citep{cheng2026sortify} learns over framework-level ranking
parameters, AgenticRecTune~\citep{wu2026agenticrectune} distributes proposal,
critique, skill updating, and online testing across specialist agents, and
SR-Agent~\citep{yang2026sragent} maintains post-ranking strategies through
bounded, reversible actions. In each case the editable interface is a predefined
set of parameters, policies, roles, or action types.

A second line of work lets agents edit program code and model architecture
directly. Self-EvolveRec~\citep{kim2026selfevolverec} evolves recommender code from
simulator critique and diagnostic probes, while AgenticRS and its AutoModel
architecture~\citep{hu2026agenticrs,zhang2026agenticrsarchitecture} organize
paper parsing, code generation, training, and comparison around shared
coordination and knowledge. Their reported evidence is offline or
prototype-level. EvoRec~\citep{mu2026evorec} further co-evolves model code and
an optimization methodology distilled from persistent experimental memory.

Production-facing systems connect code-level iteration to online evidence and
admission. Google's Self-Evolving Recommendation
System~\citep{wang2026selfevolvingrec} provides large-scale production
evidence and organizes a high-frequency Offline Agent and a
low-frequency Online Agent around a shared Experiment Journal. The former
proposes code-level candidates, while the latter centrally ranks the accumulated
pool and promotes selected configurations under safety guardrails. The system
reports production launches at YouTube, but retains a predefined two-loop
control structure and centralized cross-candidate selection.
The earlier NOVA harness~\citep{liu2026nova} organizes architecture evolution
through a fixed verification-aware workflow and predefined specialist roles,
mapping paper-derived modules onto production backbones and iteratively revising
them with semantic verification and offline feedback before online validation;
its open-ended mode remains copilot-gated.
Meta's Ranking Engineer Agent~\citep{kumar2026rea} combines planning, execution,
persistent history, and hibernate-and-wake operation for multi-day ranking
experiments. AgentX~\citep{agentx} connects evidence synthesis,
production-code implementation, and guardrail-vetoed online evaluation through
specialist agents, then updates their harnesses through semantic-gradient-based
prompt optimization (SGPO). It maintains
Experiment and System knowledge bases, retains integration and rollout gates,
and organizes offline exploration in phases that record per-paper lineages,
graft confirmed modules across them, and periodically introduce challenger
rounds to preserve diversity.

These works already provide code editing, persistent memory, skill
accumulation, deployment gates, and harness evolution. Two limitations
nevertheless recur. \emph{First, the research process remains constrained by
predefined orchestration.} Many systems retain a predefined stage order, role
topology, or division of labor, even when individual stages support adaptation
or their harnesses evolve. The orchestration therefore continues to constrain
how an agent can reorganize research from the latest evidence.
\emph{Second, cross-candidate exploration is either left unstructured or
maintained through hand-set rules.} The earlier NOVA harness~\citep{liu2026nova} and
Meta's Ranking Engineer Agent generate several candidates per round but carry a
single line of descent forward, and Google's Online Agent ranks a flat pool of
configurations; none of them maintains a branching structure over candidates.
The two systems that do maintain one pay for it with additional hand-set
control. The AI Scientist-v2
(\cref{sec:rw_autoresearch})~\citep{yamada2025aiscientistv2} centralizes branch
selection in an experiment manager and requires supplementary diversity and
depth rules to keep the tree from narrowing onto a dominant lineage, and AgentX
inserts challenger rounds at a fixed cadence in order to keep the search from
converging prematurely on a small cluster of results. Such rules are effective,
but they constrain how agents can reorganize exploration from new evidence and
may introduce new failure modes, such as prematurely pruning useful branches or
forcing resources into low-value ones. Because they encode a task-dependent
trade-off as constants fixed in advance---how many attempts before leaving a
branch, which candidates to revisit---they may also require retuning when the
task or budget changes.

The upgraded \sys{} addresses both through a simple but effective design philosophy. Each agent
selects its next action and research idea from shared evidence rather than
receiving a task from a stage scheduler. A shared lineage DAG records public
findings and their derivation relationships. Active claims reduce duplicate
concurrent ideas, while shared findings allow any agent to inherit and deepen a
promising candidate. The number of concurrent agents provides exploration
capacity without a central assignment step, and additional resources can admit
more agents without changing the coordination protocol. Budget-mediated
continuation separately determines how long each agent remains active
(\cref{sec:sys_parallel,sec:sys_evolution}). No global branch-selection cadence
or fixed depth limit is required. \sys{} therefore combines agent-centric execution
and graph-level exploration with isolated evaluation, production admission, and
a knowledge layer connecting external literature, business context, and
internal evidence to autonomous research and human inspection.

\section{NOVA: An Agent-Centric Self-Evolving Research Swarm}
\label{sec:system}

\begin{figure*}[tb]
\begin{center}
\includegraphics[width=\linewidth]{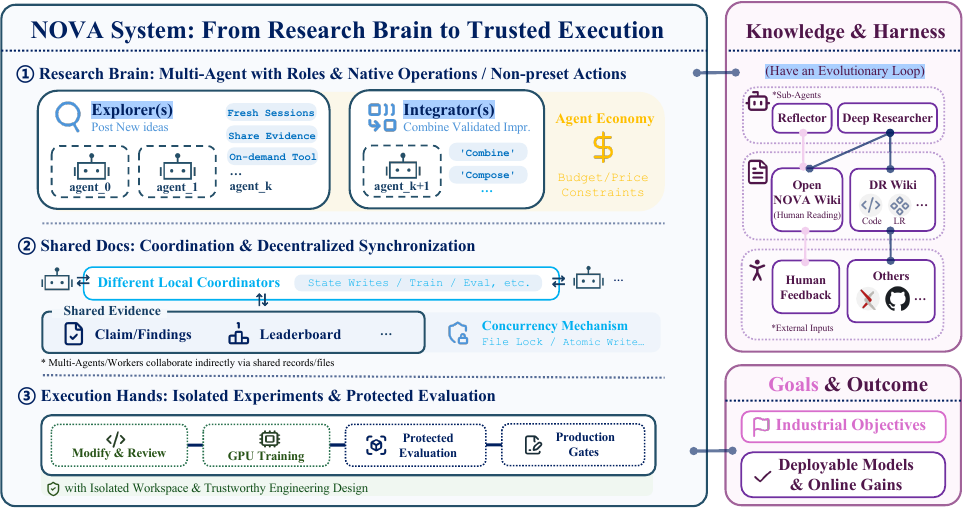}
\caption{Overall architecture of \sys{}. The research layer combines
explorers that pursue new ideas with integrators that combine validated
improvements, under an agent economy that governs resource budgets. Local
coordinators synchronize shared claims, findings, and leaderboard state through
file locks and atomic writes, enabling indirect collaboration across workers.
The execution layer provides isolated workspaces, training, protected
evaluation, and production gates. Alongside this loop, Deep Research and the
agent-facing LLM Wiki supply research knowledge, while the Reflector publishes
an external \sys{} Wiki for human inspection and reuse. The system connects
industrial objectives to validated model improvements and reusable research
evidence.}
\label{fig:architecture}
\end{center}
\end{figure*}

\subsection{Optimization Setting and Overall Architecture}
\label{sec:sys_arch}
\noindent\textbf{Optimization setting.}
\sys{} targets optimization tasks that expose an editable candidate
implementation, composable research operations, and an authoritative evaluator
with a well-defined metric. We represent a task as
\begin{equation}
 p=\bigl(x_0,\mathcal{A},\mathcal{V}_p,m_p,\sigma_p,\epsilon_p,
          \Delta_p,T_p,\Omega_p,B_p\bigr),
\label{eq:task_contract}
\end{equation}
where $x_0$ is the initial candidate state, $\mathcal{A}$ is the set of
available research operations, and $\mathcal{V}_p$ is the authoritative
evaluator that produces metric $m_p$. The sign
$\sigma_p\in\{+1,-1\}$ specifies the optimization direction, $\epsilon_p$ is
the minimum meaningful improvement, $\Delta_p$ is the target cumulative gain,
$T_p$ is the maximum number of authoritative evaluations, $\Omega_p$ contains
the immutable permission and operational constraints, and $B_p$ is the
exploration budget for the run. Multiple research agents conduct research
sessions asynchronously, and each session may evaluate several candidates.
After $s$ authoritative evaluations have completed, let $x_\ell$
denote the $\ell$-th evaluated candidate produced by any research agent. The
best cumulative gain and termination rule are
\begin{equation}
\Delta_s^\star
=\max_{1\leq\ell\leq s}
  \sigma_p\!\left[m_p(x_\ell)-m_p(x_0)\right],
\qquad
\operatorname{Stop}_p(s)
=\mathbb{I}\!\left[\Delta_s^\star\geq\Delta_p
  \;\lor\; s\geq T_p\right].
\label{eq:optimization_loop}
\end{equation}
If neither the target gain nor the evaluation limit has been reached, the new
result is added to the shared evidence and research sessions continue;
otherwise, the optimization run terminates.
A task is open-ended when useful candidate transformations are not enumerated
in advance. Agents may propose code-level changes through $\mathcal{A}$, while
the objective, evaluator, constraints, and budget remain fixed. The task is
suitable for \sys{} when interventions can be repeated and their outcomes can
be evaluated reliably.

\noindent\textbf{Overall architecture.}
Figure~\ref{fig:architecture} presents the resulting architecture, using
large-scale ad recommendation as the primary industrial instantiation.

\sys{} organizes its runtime into three functional layers. The research agent
layer selects research directions and actions from current evidence. The
machine-local coordination layer maintains shared state, arbitrates atomic
updates, and exposes protected evaluation. The execution layer runs candidate
implementations and long-running jobs. Explorer and integrator are two fixed
research-agent types with complementary candidate-generation strategies, rather
than prescribed workflow stages.

When \sys{} scales to multiple agents across multiple machines, each machine
uses the same three-layer runtime and connects through a shared evidence hub.
Agents coordinate asynchronously through shared records of ongoing research
directions, evaluated outcomes, and experiment relationships. The same research process produces
two coupled outputs: validated candidate improvements and durable, reusable
research knowledge. When multiple task--scenario units share one production
cluster, a global execution scheduler additionally arbitrates physical capacity
without changing the research decisions within each unit. The following
sections describe agent-native execution, distributed coordination and system
evolution, the knowledge layer, engineering reliability, and cross-task
production scheduling.

\FloatBarrier
\subsection{Single-Agent Research Session}
\label{sec:sys_loop}

\sys{} runs each research agent as a sequence of bounded sessions. Each session
executes with a fresh LLM context rather than replaying prior conversation
transcripts, retaining across sessions only the agent's fixed role, updatable
policy, and remaining budget. Within a session, the agent autonomously selects
research operations from current evidence until it chooses to stop or hits an
execution limit, after which finalization publishes its best valid candidate
and updates its policy.

\noindent\textbf{Session start.}
Each research agent is configured as an explorer or an integrator at launch,
and its type remains fixed across sessions.
The state retained by research agent $i$ at the start of its $r$-th
session is
\begin{equation}
 S_{i,r}^{\mathrm{agent}}
 =\bigl(\rho_i,\,\pi_{i,r},\,\beta_{i,r}\bigr),
\label{eq:agent_state_v3}
\end{equation}
where $\rho_i$ is a fixed role that specifies the research identity,
responsibilities, and behavioral boundaries; $\pi_{i,r}$ is an updatable
policy that compresses experience accumulated by the research agent over
previous sessions; and
$\beta_{i,r}$ is the agent's remaining spendable budget. Each session starts
from the following bounded context:
\begin{equation}
 \Pi_{i,r}
 =\bigl(
   p,\,c_{i,r},
   S_{i,r}^{\mathrm{agent}},\,\mathcal{A}
  \bigr),
\label{eq:session_context_v3}
\end{equation}
where $p$ is the task contract of \Cref{eq:task_contract}, and $\mathcal{A}$ is
the action space available to this agent. The
collaboration context $c_{i,r}$ summarizes the shared
experimental state visible at the start of the session, including the current
best candidate, existing research directions, evidence accumulated under each
direction, and active claims. A research direction is a persistent research
theme that organizes related experimental ideas and their accumulated evidence
across sessions, whereas a claim identifies the specific idea investigated in
the current session. Based on this context, an explorer selects a research
direction $d_{i,r}$ and registers a claim specifying the new idea it will
investigate. The claim must not materially duplicate active claims or historical
experiment ideas.
An integrator instead selects previously validated ideas to combine and does
not register a claim.

\noindent\textbf{In-session loop.}
At the conceptual level, the shared action space comprises primitives such as
\texttt{inspect}, \texttt{fork}, \texttt{edit}, \texttt{execute},
\texttt{evaluate}, and \texttt{stop}. Explorers additionally use
\texttt{claim} to register new ideas, while integrators use \texttt{combine}
to merge previously validated ideas without proposing new ones. These
operations map to concrete MCP tools in \Cref{app:prompts}. \sys{}
encapsulates experimental operations as server-mediated tools. The server-side
coordination service enforces isolation, provenance, duplicate-claim review, and
permissions at the tool boundary, while session instructions serve as
non-binding research guidance rather than a rigid stage scheduler: agents
autonomously decide which available tools to invoke and in what order. Let
$x^{(k)}$ denote the in-session candidate state at tool step $k$ (distinct from
the global baseline $x_0$, as a session may fork from any eligible public
finding). At step $k$, the workspace state, permissions, and remaining budget
determine the admissible actions:
\begin{equation}
 \mathcal{A}_{i,r,k}
 =\operatorname{Admissible}\!\bigl(x^{(k)},h_k,\beta_{i,r};\mathcal{A}\bigr)
 \subseteq\mathcal{A}.
\label{eq:admissible_actions_v3}
\end{equation}
The agent then selects its next operation from current evidence:
\begin{equation}
 a_k
 =\mathcal{M}_{\theta}\!\bigl(
   x^{(k)},h_k,\Pi_{i,r};\mathcal{A}_{i,r,k}
 \bigr).
\label{eq:session_transition_v3}
\end{equation}
The server-side coordination service executes the selected action and returns
its observation:
\begin{equation}
 \bigl(x^{(k+1)},o_k\bigr)
 =\mathcal{T}\!\bigl(x^{(k)},a_k\bigr).
\label{eq:environment_transition_v3}
\end{equation}
The action and observation are appended to the session history:
\begin{equation}
 h_{k+1}
 =h_k\oplus(a_k,o_k),
\label{eq:history_update_v3}
\end{equation}
where $x^{(k)}$ is the candidate state at step $k$, $h_k$ is the session
interaction history including the session initialization,
$a_k$ is the selected action, $o_k$ is the resulting observation,
$\mathcal{T}$ is the tool or environment transition, and $\oplus$ denotes
sequence concatenation. After observing $o_k$, the agent decides whether to
select another admissible action or stop. A positive, negative, or neutral
result is evidence for this decision rather than a host-defined completion
signal. The constraints bound execution without prescribing a fixed action
order. Here, $k$ indexes tool actions within a session, whereas $s$ in
\Cref{eq:optimization_loop} indexes authoritative evaluations across the
entire run. Within a session, we write
$\operatorname{Better}_p(x', x)=\mathbb{I}[\sigma_p(m_p(x')-m_p(x))>0]$ to
select the highest-scoring valid candidate as the session's canonical public
finding (distinct from the $\epsilon_p$-gated global incumbent refresh
$\operatorname{Improve}_p$ in \Cref{app:economy}, \Cref{eq:improve_v3}).

\noindent\textbf{Session completion.}
The research agent may end a session whenever it judges that further work is
unlikely to help. Execution may also stop because of resource exhaustion, a
timeout, or an unrecoverable error. The session then enters finalization.

Finalization determines the session output from the accumulated evidence. Trial
calls provide diagnostics and artifacts, whereas an authoritative evaluation
scores an exact candidate under the task contract. Each valid evaluation adds
an evaluated candidate $x_s$ to the global history in
\Cref{eq:optimization_loop}. The best valid candidate within the session becomes
its public finding; weaker candidates remain evidence but do not replace it. If
the session ends without a valid evaluation, a clean stop is recorded as
\texttt{no-finding} and an execution failure as \texttt{failed}. When a claim is
rejected by review before execution, the rejection reason is returned inside the
session so the explorer can revise and resubmit its claim; only if repeated
rejections exhaust the retry limit or the agent aborts before any execution does
the session close with zero billable cost.

The server-side coordination service records the terminal status and complete
trace, releases any active claim, and finalizes resource accounting. If enabled,
an independent memory agent consolidates the session evidence once. For an
explorer, it updates the corresponding direction summary. For an integrator, it records the measured
effect of combining validated ideas and preserves the source findings actually
adopted as direct parents in the derivation DAG.

\noindent\textbf{Role evolution across sessions.}\label{sec:sys_harness}
After terminal settlement, Role Evolution resumes the same research-agent
conversation once in a policy-only mode. It cannot invoke research tools or
alter the settled outcome. Let $\tau_{i,r}$ be the trace of research agent
$i$'s session $r$, let $f_{i,r}$ be its optional terminal finding, and let
$\Delta\beta_{i,r}$ be the budget change associated with that session. The
policy is updated by
\begin{equation}
 \pi_{i,r+1}
 =\mathcal{U}\!\left(
 \pi_{i,r},\tau_{i,r},f_{i,r},\Delta\beta_{i,r},c_{i,r}
 \right),
\label{eq:policy_update_v3}
\end{equation}
which yields the persistent agent state for the next session:
\begin{equation}
 S_{i,r+1}^{\mathrm{agent}}
 =\bigl(\rho_i,\,\pi_{i,r+1},\,\beta_{i,r+1}\bigr).
\label{eq:agent_state_update_v3}
\end{equation}
The update changes only the policy. The fixed role $\rho_i$ and the agent's
explorer or integrator type remain unchanged, while verified experimental facts
remain in shared evidence rather than being copied into the policy. The next
collaboration context is rendered separately from the latest shared state when
session $r+1$ begins.

The complete single-agent lifecycle is given in
\Cref{alg:agent_loop_v3}.
\Cref{fig:paradigm} contrasts fixed operation order with agent-selected actions.

\begin{algorithm}[tb]
\caption{Single-Agent Research Session}
\label{alg:agent_loop_v3}
\begin{algorithmic}[1]
\Require task $p$; agent state $S_{i,r}^{\mathrm{agent}}$; context $c_{i,r}$
\Require LLM $\theta$; action space $\mathcal{A}$
\Ensure session trace $\tau_{i,r}$; optional finding $f_{i,r}$; status $z_{i,r}$;
next agent state $S_{i,r+1}^{\mathrm{agent}}$
\State $(\Pi_{i,r},x^{(0)},h_0,\tau_{i,r},f_{i,r},z_{i,r},k)\gets
       \operatorname{InitializeSession}(p,S_{i,r}^{\mathrm{agent}},c_{i,r},\mathcal{A})$
\State $u_{i,r}\gets\operatorname{SelectResearchTarget}(\rho_i,\Pi_{i,r})$
       \Comment{Explorer: claim a direction; Integrator: select validated ideas}
\While{$\operatorname{BudgetAdmissible}(i,r)$ and
       $\neg\operatorname{Stop}(h_k)$}
    \State $\mathcal{A}_{i,r,k}\gets\operatorname{Admissible}
           (x^{(k)},h_k,\beta_{i,r};\mathcal{A})$
    \State $a_k\gets\mathcal{M}_{\theta}
           (x^{(k)},h_k,\Pi_{i,r};\mathcal{A}_{i,r,k})$
    \State $(x^{(k+1)},o_k)\gets\mathcal{T}(x^{(k)},a_k)$
    \State $h_{k+1}\gets h_k\oplus(a_k,o_k)$,
           $\tau_{i,r}\gets\tau_{i,r}\oplus(a_k,o_k)$
    \If{$\operatorname{ValidEvaluation}(o_k)$ and
        ($f_{i,r}=\bot$ or $\operatorname{Better}_p(x^{(k+1)},f_{i,r})$)}
        \State $(f_{i,r},z_{i,r})\gets(x^{(k+1)},\texttt{completed})$
    \EndIf
    \State $k\gets k+1$
\EndWhile
\State $(\Delta\beta_{i,r},\beta_{i,r+1})\gets
       \operatorname{FinalizeSession}(i,r,f_{i,r},z_{i,r})$
       \Comment{Settles \Cref{eq:budget_update_v3} and releases reservation}
\State \textbf{if} memory agent is enabled \textbf{then}
       $\operatorname{ConsolidateMemory}(u_{i,r},\tau_{i,r},f_{i,r},z_{i,r})$
\State $\pi_{i,r+1}\gets\mathcal{U}
       (\pi_{i,r},\tau_{i,r},f_{i,r},\Delta\beta_{i,r},c_{i,r})$
\State $S_{i,r+1}^{\mathrm{agent}}\gets
       (\rho_i,\pi_{i,r+1},\beta_{i,r+1})$
\State \Return $(\tau_{i,r},f_{i,r},z_{i,r},S_{i,r+1}^{\mathrm{agent}})$
\end{algorithmic}
\end{algorithm}

\FloatBarrier
\subsection{Multi-Agent Parallel Exploration}
\label{sec:sys_parallel}

\sys{}'s multi-agent coordination is guided by two design principles: (i)
\emph{emergent breadth--depth control}, governing parallel exploration and
lineage deepening through shared state rather than hand-set branch quotas,
depth limits, or centralized node selection; and (ii) \emph{non-disruptive
scale-up}, allowing new research agents and compute slots to join an active run
without pausing or reconfiguring existing workers.

\noindent\textbf{Shared evidence and autonomous target selection.}
At the start of each session, each agent observes the shared hub state
\begin{equation}
 \mathcal{H}_t=\bigl(\mathcal{C}_t,\,\mathcal{F}_t,\,\mathcal{G}_t\bigr),
\label{eq:hub_state_v3}
\end{equation}
where $\mathcal{C}_t$ contains current session-scoped claims,
$\mathcal{F}_t$ contains canonical public findings that later agents can inspect
and inherit, and $\mathcal{G}_t=(V_t,E_t)$ is the derivation DAG over those
findings. Based on this state and its persistent research preference, each
agent autonomously chooses a baseline or public finding to extend and formulates
the idea it will investigate. No central manager ranks nodes, assigns branches,
or selects the agent's research target. Any agent may inherit any eligible
public finding, regardless of which agent produced it. An explorer normally
starts from one candidate and proposes a new idea, whereas an integrator may
adopt mechanisms from multiple findings. Newly committed claims and findings
become visible when agents initialize later sessions.

\noindent\textbf{Claim-based coordination.}
After choosing an idea, an explorer submits a session-scoped claim. A claim
review agent runs in the coordination layer independently of the research
agents. It compares each proposal with all active claims and experiment ideas
recorded in historical findings. A proposal is rejected only when its focal
causal intervention, method scope, and validation question materially duplicate
ongoing or prior work. Replications,
falsifications, ablations, and materially different implementations remain
admissible when they can produce a distinct conclusion. An accepted claim is
assigned to an existing direction or establishes a new direction. The review
does not assess idea quality, choose a starting finding, rank nodes, or assign
work. Because the session snapshot may be older than the current hub state,
checking and registration are performed atomically against the latest active
state. The claim is released when the session ends. Integrators combine existing
findings and do not submit ordinary explorer claims.

\noindent\textbf{Finding publication and DAG growth.}
Every authoritative evaluation is appended to the auditable evaluation history.
Each session exposes one canonical public finding corresponding to its best
valid evaluated candidate, whether it improves upon, matches, or underperforms
the candidate from which the session was forked. Other evaluated candidates
remain part of the session evidence but do not become separate DAG nodes. A
session without a valid evaluated candidate does not expand $\mathcal{G}_t$.

Each public finding records one authoritative fork source. If its
implementation also adopts code or mechanisms from other findings, those
findings become additional direct parents. The resulting lineage is therefore a
derivation DAG. Reading or comparing a finding does not create a lineage edge.
An edge records a mechanism that was actually adopted into a newly evaluated
candidate. The system does not merge findings automatically. An integrator must
explicitly implement a combination and obtain an authoritative evaluation before
publishing it as a multi-parent finding.

\noindent\textbf{Emergent exploration breadth and depth.}
Together, claim deduplication and open inheritance shape the search graph
without centralized node ranking. Exploration breadth scales with the number of
concurrent research agents: distinct persistent preferences and active-claim
checks steer parallel sessions toward non-overlapping causal questions.
Exploitation depth emerges when any agent forks a promising public finding to
extend it further, building deep multi-step lineages across different agents
rather than binding a branch to a single worker.

\noindent\textbf{System scaling.}
\sys{} scales independently along research concurrency (more agents
investigating distinct ideas) and execution capacity (more CPU/GPU slots for
trials and evaluations). Across machines, each host runs a local coordination
service backed by a shared storage volume holding claims, findings, workspaces,
and artifacts. Newly added agents allocate globally unique identities and read
the latest hub state directly, while atomic lock-and-rename updates preserve
consistency across concurrent claim registrations and DAG writes without
modifying the coordination protocol.

\FloatBarrier
\subsection{Budget-Mediated Swarm Evolution}
\label{sec:sys_evolution}
Autonomous exploration produces research directions of uneven value, and some
agents may continue consuming resources without measurable improvement or
downstream reuse. To regulate continued exploration without manually
terminating individual agents, \sys{} proposes \emph{budget-mediated swarm
evolution}, which links an agent's capacity for further research to its
remaining budget and recorded contributions.

Each agent $i$ receives an initial budget $\beta_{i,0}$. Trials and authoritative
evaluations consume budget, including executions that produce no valid finding,
and feed a shared reward pot. Agents earn credit when their findings are
inherited (transferred from the forking agent's inheritance fee) or contribute
to an incumbent improvement (funded from the reward pot), with credit shared
across the relevant findings and their ancestors.
For session $q$ executed by agent $i_q$, let $C_q$ be its execution cost and
$D_q$ its inheritance fee, which is zero when starting from the baseline.
Let $I_{i,q}$ and $R_{i,q}$ be the inheritance and incumbent-improvement credits
from $q$ allocated to findings owned by agent $i$. The corresponding budget
update is
\begin{equation}
 \beta_i^{+}
 =\beta_i^{-}
 -\mathbb{I}[i=i_q](C_q+D_q)
 +I_{i,q}+R_{i,q}.
\label{eq:budget_update_v3}
\end{equation}
This summarizes the net ledger impact attributable to session $q$, whose
credits and charges post as events occur rather than in a single settlement
(\Cref{app:economy}).

An agent can start another session only if its spendable balance, after
outstanding commitments, covers a minimum reservation. Under a fixed total
budget, initial allocations and execution costs determine how much exploration
each agent can sustain, while contribution-based credits are intended to retain
capacity for productive research. Budget admission controls whether an agent
can continue, not which direction it chooses or how it conducts research.
The event ordering, reward allocation, and accounting rules are specified in
\Cref{app:economy}, including \Cref{alg:system_evolution_v6}.

\FloatBarrier
\subsection{Knowledge Layer}
\label{sec:sys_knowledge}
\begin{figure}[tb]
\centering
\includegraphics[width=\linewidth]{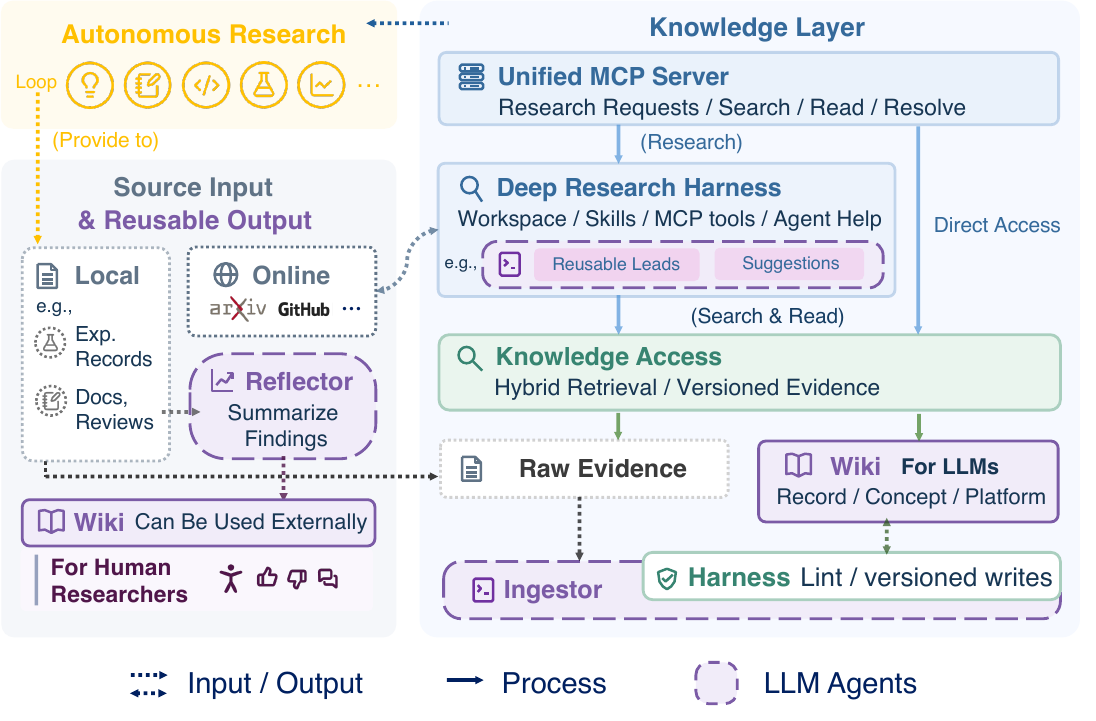}
\caption{Knowledge-layer architecture. The unified MCP service supports both
agent-directed search through the Deep Research Harness and direct knowledge
access. Research produces Leads or Suggestions with source references.
Ingest reads raw evidence and existing LLM Wiki pages,
then proposes changes for harness validation and versioned writes. Local
sources include experiment records for reuse; the Reflector maintains a separate
external Wiki for human readers. Arrows denote service interactions and data
flow, not a mandatory research workflow.}
\label{fig:knowledge_layer}
\end{figure}

Research decisions depend on external methods, local constraints, and evidence
from previous experiments. The knowledge layer connects these sources through
four complementary capabilities: acquisition and synthesis, compilation and
maintenance, retrieval and evidence access, and publication and reuse
(\Cref{fig:knowledge_layer}). Deep Research turns relevant sources into
contextualized research inputs. An agent-facing LLM Wiki accumulates reusable
knowledge, with common interfaces for finding and checking its evidence. A
Reflector maintains a separate external \sys{} Wiki for practitioners to inspect
and reuse research findings. These capabilities support both immediate research
decisions and knowledge accumulation across sessions and tasks.

\subsubsection{Knowledge Acquisition and Synthesis}
\label{sec:knowledge_research}
Acquisition and synthesis connect the current research problem to knowledge
that can inform the next experiment. Deep Research starts from the task context,
model implementation, experimental history, and an unresolved question. The
Deep Research Harness provides an isolated workspace, source-specific skills,
and MCP tools. Its agent examines existing knowledge and research leads,
reusing relevant evidence and investigating gaps through external papers and
code. The agent decides what and when to search, chooses sources, adjusts
queries, determines reading depth, and revises its investigation as evidence
emerges. Source-specific skills describe
access methods and evidence requirements; MCP tools retrieve and capture
materials with their source versions. Local exploration and online retrieval
can be interleaved according to the question.

Synthesis relates the acquired material to the current implementation and
research objective. A \emph{Lead} captures a reusable method mechanism,
implementation steps, source-reported results, applicability conditions, and
adaptations needed for the task. Leads enter a persistent pool so that later
queries can build on previous investigations. A \emph{Suggestion} organizes
relevant methods around the current task context and a requested focus,
supporting direction selection and proposal refinement. Both outputs retain
their references and distinguish evidence reported by a source from hypotheses
about transfer to the current task. The research agent uses these inputs to
formulate a claim, adapt a method, and evaluate it experimentally.

Before delivery, the harness checks the output structure, reference resolution,
and required source-reading records, and checks selected reported measurements
against the cited content. This division of responsibility allows the agent to
make research judgments while the harness maintains traceable research inputs.
The research agent can then test the proposed adaptation against the candidate
it started from. \Cref{sec:abl_knowledge} traces this sequence from a
consultation to a revised proposal and its measured outcome.

\subsubsection{Knowledge Compilation and Maintenance}
\label{sec:knowledge_compilation}
Compilation preserves knowledge beyond the question or session that produced
it. The agent-facing LLM Wiki follows the LLM-Wiki pattern of using LLMs to
compile and continually maintain linked knowledge
pages~\citep{karpathy2026llmwiki}. Its inputs include external literature and
code, business materials, historical Launch Reviews, and \sys{} experiment
records. \emph{Capture} retains source text, relevant tables and attachments,
metadata, and version or content-hash information as raw evidence packages.
Experiment packages preserve the baseline, code changes, measured outcomes, and
agent analysis, keeping observations distinguishable from their interpretation.

An \emph{Ingest} agent reads the raw material and searches existing Wiki pages
before proposing additions or revisions. \emph{Record} pages describe specific
interventions and results in their scenario and baseline context.
\emph{Concept} pages connect records concerning the same mechanism, comparing
applicability conditions, supporting evidence, and disagreements.
\emph{Platform} pages capture business definitions, platform capabilities, and
operational constraints. Together, these pages connect general mechanisms to
concrete experiments and the conditions under which they were evaluated.
Compilation retains negative and inconclusive results and avoids assigning the
effect of a combined intervention to a single component.

The Ingest agent submits a patch set to the harness. \emph{Lint} checks the
resulting page structure, knowledge links, source references, grounding of
reported measurements, and required reading and update constraints. Blocking
errors return for correction; maintenance warnings identify issues for later
attention. Accepted changes receive a Git version and feed the retrieval index.
\emph{Consolidate} reorganizes accumulated Concept pages around mechanisms,
comparisons, and applicability while preserving references, measurements, and
links. New experiment records can enter this same process, making their outcomes
available to future investigations. These checks preserve structural and
evidential consistency; scientific interpretations remain subject to the source
evidence and experimental validation.

\subsubsection{Knowledge Retrieval and Evidence Access}
\label{sec:knowledge_access}
Retrieval makes accumulated knowledge available at the point of a research
decision. A central MCP service exposes knowledge search, source reading, and
reference resolution through \texttt{kl\_search}, \texttt{kl\_read}, and
\texttt{kl\_resolve}. The same service exposes Deep Research through
\texttt{request\_leads} and \texttt{kl\_suggest}. Research agents can therefore
consult existing knowledge directly or request further investigation, using a
common evidence-access interface in either case.

Search combines keyword and vector candidates, fuses their ranks, and reranks
the leading results. Exact method names and code terms benefit from keyword
matching, while semantic retrieval covers related expressions and
cross-language matches. Candidates are aggregated at the page level and
returned as compact descriptions with versioned references. The agent decides
which passages to read, combining evidence windows with file exploration for
precise code inspection and surrounding context. If semantic retrieval or
reranking is unavailable, the service identifies the degraded capability and
returns the available results.

Evidence access preserves the connection between a synthesized claim and the
material used to support it. References identify the source, content, version,
and location. Wiki pages and Leads use committed store versions; captured
materials use content hashes; code uses repository commits; and papers retain
their source version and normalized-text hash. Retrieval indexes are built from
fixed snapshots, keeping returned references aligned with the indexed content.
An agent can thus follow a Lead back to the evidence used to produce it even
after the underlying Wiki page changes. Role-specific tool access and
session-bound reading and submission state maintain consistent evidence
handling across collaborating agents.

\subsubsection{Knowledge Publication and Reuse}
\label{sec:knowledge_publication}
Publication makes research findings accessible to practitioners beyond the
autonomous research process. The Reflector maintains an external \sys{} Wiki for
this purpose, complementing the agent-facing LLM Wiki. It organizes experiment
facts into scenario overviews, technique explanations, experiment pages, and
analyses of unsuccessful directions. Readers can inspect a method's motivation,
implementation, validation stage, and supporting code changes. Deep Research
reports and historical Launch Reviews provide additional research and business
context.

A periodic Reflector uses a heartbeat lease to ensure one active instance per
experiment hub. It collects metrics, experiment lineage, and code diffs
deterministically, then passes these facts to a tool-free LLM for narratives
and technique records. A controlled Wiki Store performs page writes and version
commits. Compilation records avoid redundant processing and support
recompilation when source facts or prompts change. The external Wiki's
independent version history preserves the published evidence across workspace
resets and records how explanations evolve.

Reuse extends this publication path to practical model development. Users can
select techniques from the external Wiki for LLM-assisted adaptation to a target
model and code branch on the training platform. The adaptation interprets the
method against the target implementation, using the original code diff as
supporting evidence. Users retain control over whether to launch training, and
new evaluation determines whether the method transfers successfully. The
knowledge layer thereby supports two forms of reuse: research agents draw on
accumulated methods and evidence when planning experiments, while practitioners
inspect and adapt the findings through the external Wiki.

\subsection{Reliable Execution and Evaluation Boundaries}
\label{sec:sys_reliability}
Autonomous research repeatedly modifies executable candidates and may run
unattended for hours or days. Reliability therefore requires more than process
uptime: the system must ensure that each reported result belongs to an
admissible candidate, isolate failures so that they cannot contaminate later
research, and keep deployment authority outside the research swarm. \sys{}
addresses these requirements through evaluation integrity, failure isolation
and recovery, and industrial deployment boundaries.

\noindent\textbf{Evaluation integrity.}
The task contract defines both the editable candidate surface and the immutable
resources in $\Omega_p$. Before every trial or authoritative evaluation, the
coordination service verifies that protected files are unchanged, all edits
remain within the permitted surface, and no path escapes the candidate
workspace. Each execution starts from the exact candidate being tested in a
fresh, server-controlled workspace. Runtime artifacts used by evaluation must
be declared explicitly and are copied without following symbolic links, while
the evaluator and authoritative outputs remain inaccessible to the research
agent. Only a valid evaluation receives a comparable metric; correctness
failures, policy violations, execution errors, timeouts, and infrastructure
failures are recorded separately. Research agents may therefore choose what to
change and which tools to invoke, but they cannot alter the scoring logic or
reuse unvalidated artifacts from a failed or stale execution.

\noindent\textbf{Failure isolation and recovery.}
Each research agent operates in a private sandbox and session workspace, and
each trial or authoritative evaluation runs in a fresh isolated execution
workspace. Agent calls and task executions have bounded timeouts, while retries
are finite and restricted to failures classified as transient. When an
authorized recovery path can safely reuse an expensive artifact, \sys{}
preserves it; otherwise, a terminal failure archives the final candidate state,
error reason, execution-log tail, and session trace in a quarantine workspace.
Shared findings, claims, lineage, and resource reservations are updated through
durable atomic operations, and stale claims or reservations owned by a failed
research agent are released during recovery. Failed executions remain auditable
evidence, but only valid evaluated findings can enter the derivation DAG and be
inherited by later sessions. These boundaries allow long-running research to
recover from infrastructure faults without treating failures as successful
research outcomes.

\noindent\textbf{Industrial deployment boundaries.}
For an industrial system, passing the authoritative evaluator establishes a
valid research finding, not authority to deploy it. A production environment
may attach additional task-specific admission checks without changing the
research loop. For large-scale recommendation systems, engineering-team-maintained
validators cover five categories. \emph{Accuracy validation} compares baseline
and candidate metrics on standard offline data and realistic inputs, including
regressions across numerical precisions and anomalous lift. \emph{Train--serve
consistency} compares training, exported, and online inference graphs and can
localize the first divergent intermediate result. \emph{Conversion and
deployability} verifies that a trained model can be converted or compiled into
its serving format. \emph{Inference performance} compares latency, throughput,
and resource consumption, including GPU-kernel and CPU hotspots. Finally,
\emph{post-deployment monitoring}, after an authorized release, observes
traffic, success rate, compute health, alerts, and prediction distributions.
These validators are task-specific extensions outside research-agent-controlled
exploration. Passing the pre-deployment checks establishes deployment
eligibility only; online experiments and production traffic still require human
approval. Authorized monitoring outcomes can subsequently enter the shared
evidence as production feedback without transferring admission authority to the
swarm.

\subsection{Resource-Constrained Multi-Task Scheduling}
\label{sec:sys_scheduling}

The distributed multi-agent mechanism in
Section~\ref{sec:sys_parallel}
supports scale-out within a single optimization task through concurrent
research agents.
Production operation also presents a different regime: multiple task--scenario
units, each running its own research agents and validation path, may compete for
finite shared execution capacity.
The cross-task scheduler operates above these per-task research loops as a
global execution-layer service. Research agents decide what to investigate,
formulate candidates, submit jobs, and select their execution configurations.
The scheduler neither proposes ideas nor assigns
research directions; it dispatches admitted jobs from all units subject to the
currently available capacity.

\noindent\textbf{Value-driven task--scenario portfolio.}
The portfolio can contain arbitrary \sys{} optimization tasks that share
execution resources. We use ad recommendation as the running example. Let
$i\in\{1,\ldots,M\}$ index optimization tasks and let
$j\in\{1,\ldots,N\}$ index deployment scenarios. In our ad-recommendation
deployment, the tasks include generative retrieval, pCTR, and pCVR, while the
scenarios include Moments and Channels. Not every task is active in every
scenario, so let $\mathcal{P}\subseteq\{1,\ldots,M\}\times\{1,\ldots,N\}$
denote the active task--scenario portfolio. Each $(i,j)\in\mathcal{P}$ maintains its
own candidates, experimental evidence, and validation progress, while sharing
execution capacity with the other units. A job is a long-running training or
evaluation operation submitted from a research session to the execution layer.

Different units may use different target metrics---for example, Recall for
generative retrieval and online AUC for pCTR or pCVR. These heterogeneous metrics
cannot be compared directly. For job $k$ in unit $(i,j)$, let
$\widehat{g}_{ijk}(t)$ denote the native-metric gain predicted from the evidence
available at scheduling time. A task--scenario-specific mapping $\Phi_{ij}$,
calibrated from historical experimental and outcome data, converts this
prediction into an expected business value,
\begin{equation}
  \widehat{v}_{ijk}(t)
  =\Phi_{ij}\!\left(\widehat{g}_{ijk}(t)\right).
  \label{eq:metric_to_business_value}
\end{equation}
In our ad-recommendation deployment, this value is the expected contribution to
platform-wide GMV: the mapping captures both the relationship between the native
metric and scenario-level GMV and the scenario's contribution to the platform.
Other domains can instantiate $\Phi_{ij}$ with their own common utility. The
resulting $\widehat{v}_{ijk}(t)$ is a scheduling value, not a replacement for
authoritative model evaluation or production admission.

\noindent\textbf{Task-specific validation funnels.}
Evaluating every candidate at full production training cost would severely
bottleneck exploration throughput. \sys{} therefore pairs each task--scenario
unit with a validation funnel tailored to its data scale and deployment path,
screening candidates through cheaper stages before allocating full validation.
For example, a large-scale pCVR unit screens ideas on a small data subset
before promoting promising combinations to full-data training and online
streaming validation, whereas a smaller-dataset generative-retrieval unit runs
a single training-and-evaluation stage (\cref{sec:online_setup}). Only jobs
passing their current stage's admission checks enter the shared global queue;
passing technical validation establishes eligibility for a human-approved
online A/B test rather than automatic traffic exposure.

\noindent\textbf{Global scheduling across the portfolio.}
At decision time $t$, let $\mathcal Q_{ij}(t)$ denote the set of ready-to-run
jobs produced by unit $(i,j)\in\mathcal P$. Before entering this queue, each job
has an agent-selected execution configuration and has passed its current
admission checks. Let $y_{ijk}(t)$ indicate whether job $k$ is dispatched. At each job
arrival or capacity-release event, the scheduler solves
\begin{equation}
\begin{aligned}
  \max_{\mathbf{y}(t)}\quad
  & \sum_{(i,j)\in\mathcal P}
    \sum_{k\in\mathcal Q_{ij}(t)}
    y_{ijk}(t)
    \left[
      \widehat{v}_{ijk}(t)
      +\lambda_{\mathrm{exp}} e_{ij}(t)
      +\lambda_{\mathrm{age}} a_{ijk}(t)
    \right] \\
  \text{subject to}\quad
  & \sum_{(i,j)\in\mathcal P}
    \sum_{k\in\mathcal Q_{ij}(t)}
    y_{ijk}(t)c_{ijk}(t)\leq C(t), \\
  & y_{ijk}(t)\in\{0,1\}.
\end{aligned}
  \label{eq:matrix_scheduling_objective}
\end{equation}
Here, $\widehat{v}_{ijk}(t)$ is the expected business value,
$e_{ij}(t)$ increases the priority of an under-explored task--scenario unit, and
$a_{ijk}(t)$ increases with queue age to reduce starvation. The nonnegative
coefficients $\lambda_{\mathrm{exp}}$ and $\lambda_{\mathrm{age}}$ scale these
two signals to the common scheduling-value scale. The normalized demand
$c_{ijk}(t)$ is the concurrent resource reservation required by the job's chosen
configuration, expressed relative to the most resource-intensive complete
training job, and $C(t)$ denotes currently free capacity in the same unit. Once
dispatched, a job holds its reservation until completion; the next scheduling
event accounts for the resulting occupied capacity. The objective therefore
selects the feasible job combination with the highest dispatch-time scheduling
value (with $\widehat{v}_{ijk}(t)$ accounting for expected resource-time when
comparing long full-data runs against shorter jobs). Multiple low-cost jobs, including jobs from the same unit, may run
concurrently whenever their aggregate reservation fits within $C(t)$. When a
job finishes, its result returns to the originating task--scenario unit and its
resource reservation is released, triggering the next scheduling decision.

\section{Experiments I --- Open-Ended Optimization Benchmarks}
\label{sec:benchmark_evaluation}

We evaluate whether the same \sys{} research core can improve optimization
tasks with different editable objects, objectives, validity constraints,
feedback costs, and sources of stochasticity, without prescribing a
task-specific research workflow. We organize the evaluation into four
task families: recommendation model optimization, learning-algorithm
optimization, low-level performance engineering, and constrained mathematical
optimization. Recommendation contains 12 task settings and tests repeatability
within a mature modeling domain; the other three families test whether the same
research core remains applicable when both the candidate artifact and the
authoritative evaluator change.

\begin{table*}[tb]
\centering
\caption{Coverage of the four open-ended optimization benchmark families.}
\label{tab:benchmark_coverage}
\footnotesize
\resizebox{\textwidth}{!}{%
\begin{tabular}{@{}llllll@{}}
\toprule
\textbf{Task family} & \textbf{Editable object} & \textbf{Objective}
& \textbf{Validity boundary} & \textbf{Feedback regime}
& \textbf{Settings} \\
\midrule
Recommendation model optimization & Model and training code & Test AUC $\uparrow$
& Protected scoring & Stochastic, high cost & 12 \\
Learning-algorithm optimization & Training algorithm & Steps $\downarrow$
& Loss constraint & Multi-seed, multi-GPU & 1 \\
Low-level performance engineering & Program implementation & Cycles $\downarrow$
& Exact output & Deterministic CPU simulation & 1 \\
Constrained mathematical optimization & Solution program & Radius sum $\uparrow$
& Geometric feasibility & Deterministic scoring & 1 \\
\bottomrule
\end{tabular}%
}
\end{table*}

All four families instantiate the task contract in \Cref{eq:task_contract}:
an editable initial candidate, an authoritative metric, immutable validity and
permission boundaries, and a finite task-specific budget. The research core,
agent-native decision model, and shared-evidence mechanisms remain unchanged;
only the task package, permitted tools, evaluator, and budget units differ.
Every task compares its initial solution with the final best valid candidate.
External systems are not treated as reproduced baselines unless we actually run
them with the same editable surface, authoritative evaluator, model and sampling
configuration, aggregate model budget, evaluation cap, and task-side compute.
Published results that do not meet this condition are identified as contextual
references in the task-specific tables, with their model and counting
differences stated. They do not support matched-budget or statistical
superiority claims.
Metrics and budgets are therefore interpreted within each task. Invalid
candidates do not receive artificial objective scores, and we do not average
heterogeneous native metrics across task families. Internal mechanism variants
are reserved for \Cref{sec:ablation}.

\noindent\textbf{Budgets and stopping rules.}
\label{sec:gen_budgets}
Each task family runs under its own task-specific budget and stopping contract:
50 effective full evaluations per backbone--dataset pair in recommendation, and
fixed experiment- or session-count windows on NanoGPT Speedrun Track~3,
Anthropic Performance Take-Home, and Circle Packing~26 (with non-improving and
failed executions retained in the session or attempt counts). External system
numbers in the cross-domain tables come from published reports with differing
base models, trial counts, and counting units; they are presented strictly as
contextual references rather than matched-budget comparisons. Internal
mechanism ablations are deferred to \Cref{sec:ablation}.

\subsection{Recommendation Model Optimization}
\label{sec:benchmark_recommendation}
\label{sec:exp_offline}

\paragraph{Task and Protocol.}
\label{sec:offline_setup}
\label{sec:offline_data}
\label{sec:offline_protocol}

We evaluate SASRec~\citep{kang2018sasrec}, RankMixer~\citep{zhu2025rankmixer},
and RankUp~\citep{chen2026rankup} on four public datasets:
ML-1M~\citep{harper2015movielens}, Amazon~\citep{mcauley2015amazon},
KuaiRand~\citep{gao2022kuairand}, and Taobao~\citep{zhu2018taobao},
yielding 12 backbone--dataset pairs. All backbones use the same chronological
per-user leave-one-out split within each dataset, with histories restricted to
interactions preceding the prediction target. Test AUC is computed by the
protected evaluator; agents submit predictions without access to held-out
labels or scoring logic.

Each pair runs four parallel research agents powered by Claude Opus~4.6,
using the mechanisms in \Cref{sec:system}, for 50 effective full evaluations.
We compare the best candidate found within this budget (\sys{}-50) with the
reproduced default configuration (Baseline), whose initial evaluation does not
consume the budget. Absolute and relative AUC gains are measured against this
Baseline. Preprocessing and evaluation-counting details appear in
\Cref{app:public-protocol}.

\paragraph{Results.}
\label{sec:offline_main}

\Cref{tab:offline_auc} shows improvements in all 12 pairs, with an average
absolute AUC gain of $+0.0476$. The largest gain occurs for SASRec on Taobao,
from $0.6786$ to $0.8232$ ($+0.1446$, or $21.31\%$ relative improvement).
Gains are largest on Taobao for all three backbones, while both the stronger
RankMixer and RankUp starting points and the weaker SASRec starting point
benefit from exploration (\Cref{app:public-performance}).

\begin{table*}[tb]
\centering
\caption{Test AUC for Baseline and \sys{}-50. Relative improvements are shown
         in parentheses; the best AUC in each dataset is in \textbf{bold}. AUCs
         and derived gains are computed at full precision and rounded
         independently.}
\label{tab:offline_auc}
\small
\renewcommand{\arraystretch}{1.08}
\setlength{\tabcolsep}{5pt}
\resizebox{\textwidth}{!}{%
\begin{tabular}{@{}lcccc@{}}
\toprule
\textbf{Method / metric} & \textbf{ML-1M} & \textbf{Amazon} & \textbf{KuaiRand} & \textbf{Taobao} \\
\midrule
RankMixer             & 0.8049 & 0.6470 & 0.7356 & 0.7193 \\
RankMixer + \sys{}-50 & 0.8173 & \textbf{0.6694} & 0.7416 & 0.8121 \\
\quad $\Delta$AUC (Rel.) & $+0.0124$ ($+1.54\%$) & $+0.0224$ ($+3.47\%$) &
                           $+0.0060$ ($+0.82\%$) & $+0.0928$ ($+12.91\%$) \\
\addlinespace[2pt]
RankUp                 & 0.7985 & 0.6491 & 0.7343 & 0.7178 \\
RankUp + \sys{}-50    & 0.8191 & 0.6624 & \textbf{0.7458} & \textbf{0.8335} \\
\quad $\Delta$AUC (Rel.) & $+0.0206$ ($+2.58\%$) & $+0.0133$ ($+2.05\%$) &
                           $+0.0114$ ($+1.56\%$) & $+0.1157$ ($+16.12\%$) \\
\addlinespace[2pt]
SASRec                 & 0.7463 & 0.6048 & 0.7200 & 0.6786 \\
SASRec + \sys{}-50    & \textbf{0.8204} & 0.6396 & 0.7431 & 0.8232 \\
\quad $\Delta$AUC (Rel.) & $+0.0741$ ($+9.93\%$) & $+0.0348$ ($+5.76\%$) &
                           $+0.0231$ ($+3.22\%$) & $+0.1446$ ($+21.31\%$) \\
\bottomrule
\end{tabular}%
}
\end{table*}

Recorded edits span training strategy, regularization, attention and sequence
structure, model capacity, and feature fusion, with training strategy and
regularization appearing most frequently (\Cref{app:public-edit-categories}).
Among all 600 effective evaluations (12 pairs $\times$ 50),
284 (47.3\%) score below their direct parent and 427 (71.2\%) do
not refresh the global running best. These overlapping statistics exclude
infrastructure failures. Non-improving outcomes remain available as evidence
for subsequent research agents.

\paragraph{Search Process.}
\label{sec:offline_dynamics}

\begin{figure*}[tb]
\centering
\includegraphics[width=\textwidth]{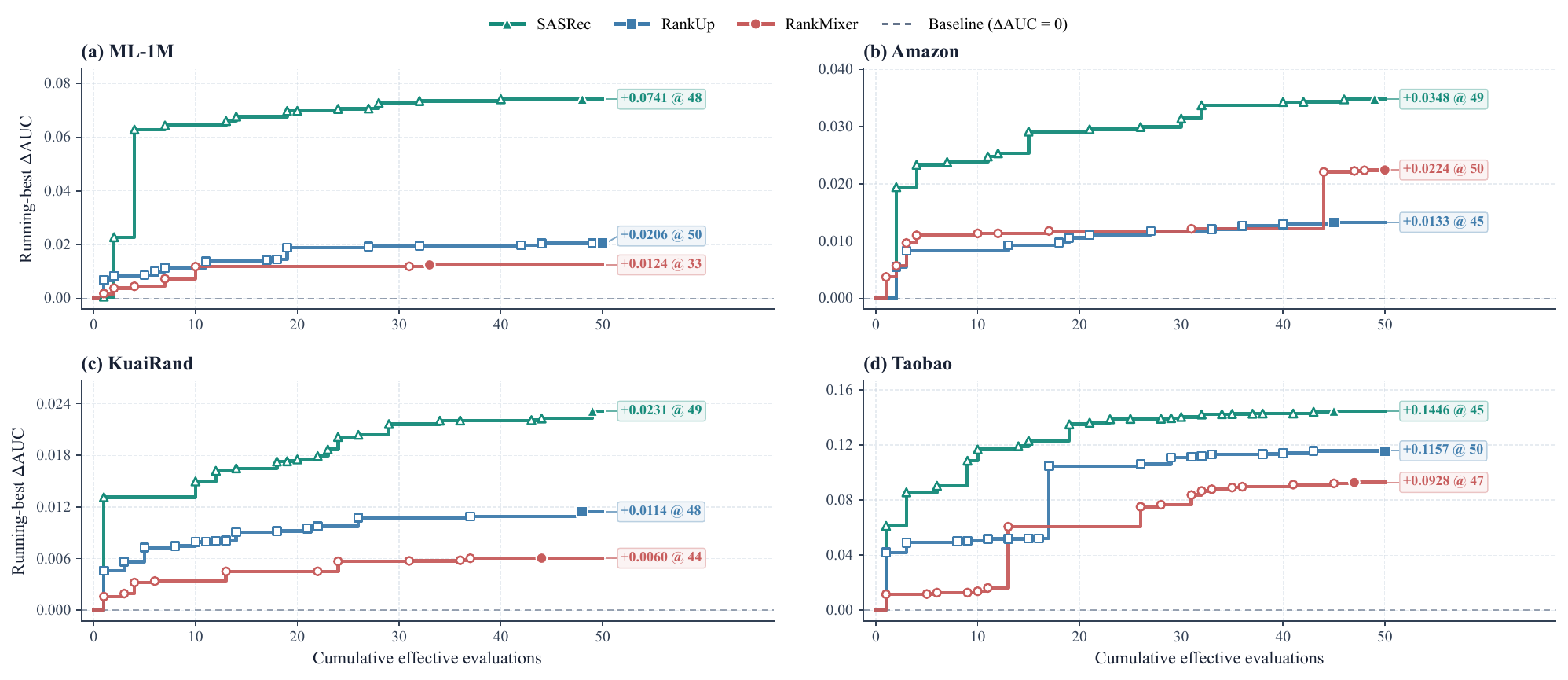}
\Description{Four panels plot running-best AUC gain against cumulative
effective evaluations for RankMixer, RankUp, and SASRec on ML-1M, Amazon,
KuaiRand, and Taobao.}
\caption{Running-best $\Delta$AUC over the corresponding Baseline. End labels
         show the final gain and the evaluation at which it first appears;
         dataset panels use independent vertical-axis ranges.}
\label{fig:offline_gain}
\end{figure*}

\Cref{fig:offline_gain} shows early gains followed by continued improvement.
The Baseline is exceeded at evaluation 1 in 10 pairs and at evaluation 2 in
the remaining two, but the final best candidates first appear at a median
evaluation index of 48 (range: 33--50). All 12 appear after evaluation 30,
showing that the observed gains continue to accumulate beyond the initial
proposals.

Across all 12 runs, primary-inheritance trees contain both branching and
deeper refinement, with best-path depths of 5--13 and average branching factors
of 2.38--6.25 over expanded nodes. Cross-node references beyond parent
inheritance occur in 6\%--34\% of evaluations per run. Full structural
statistics and their definitions are provided in
\Cref{app:public-search-structure}.

\begin{figure*}[tb]
\centering
\includegraphics[width=\linewidth]{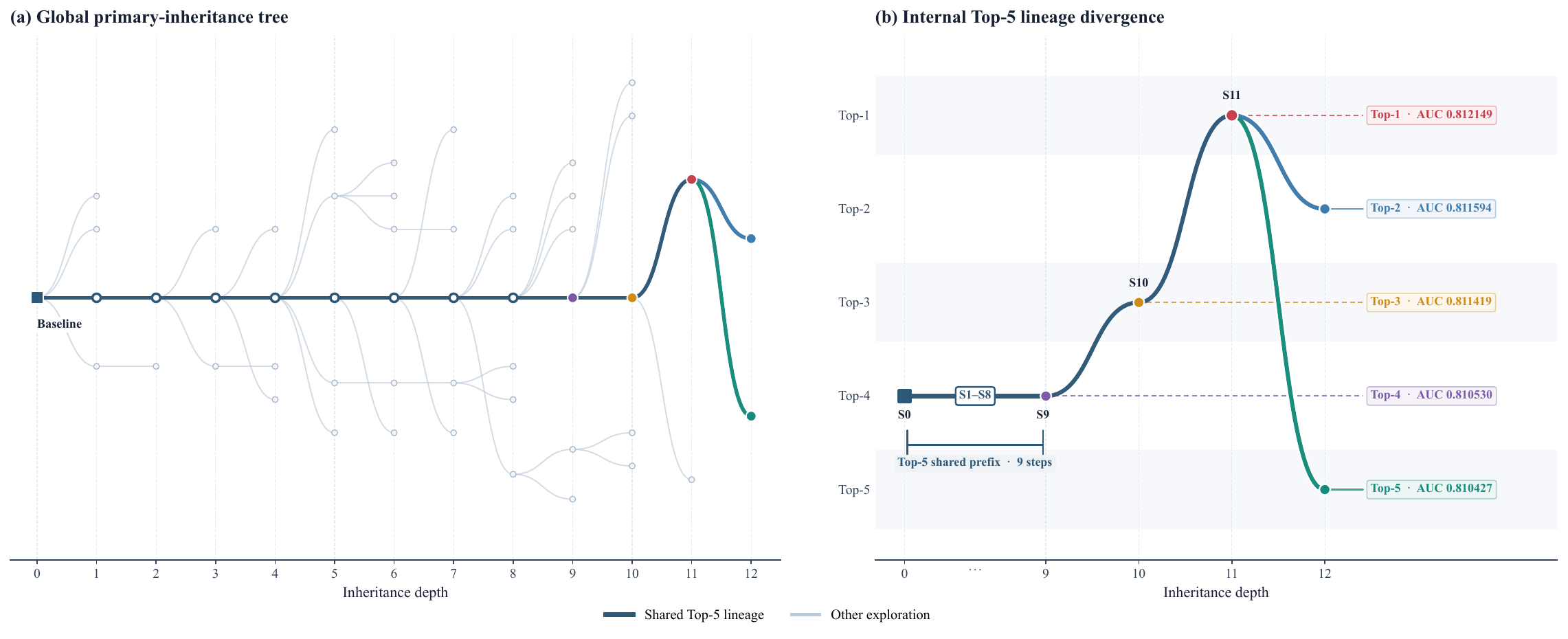}
\Description{The left panel shows the full RankMixer/Taobao
primary-inheritance tree, with internal Top-5 paths highlighted and all other
evaluated branches muted. The right panel collapses S1--S8 of the shared prefix
and expands the post-prefix branches at depths 9--12, with colored leader
labels for the five terminal AUCs.}
\caption{RankMixer/Taobao primary-inheritance tree and internal Top-5 lineage
         divergence. Horizontal position is inheritance depth; vertical
         placement in the left panel is topological only. Panel (b) collapses
         S1--S8 of the nine-step shared prefix to show the branching from S9
         through depth~12. Auxiliary cross-node references are omitted.}
\label{fig:offline_tree_global}
\end{figure*}

\Cref{fig:offline_tree_global} illustrates this pattern for RankMixer/Taobao,
where AUC rises from $0.7193$ to $0.8121$. The Top-5 candidates share a
nine-step prefix before ending at different stages or following different
refinements, showing how shared improvements support subsequent exploration.
The largest parent-to-child gain on the best path is $+0.0445$ at a transition
that introduces shared item embeddings across categorical and sequence views.
Later refinements include sequence dropout and multi-head target-aware
attention. These gains compare complete candidates, which may bundle multiple
edits, rather than isolate the causal effect of each edit. Full candidate paths
and stage-level results appear in \Cref{app:public-top5}.

\FloatBarrier

\subsection{Learning-Algorithm Optimization}
\label{sec:benchmark_learning}
\label{sec:gen_tasks}

\paragraph{Task and Protocol.}
NanoGPT Speedrun Track~3 optimizes the training algorithm while data, batch
size, and model architecture remain fixed. Candidates may change the optimizer,
initialization, and related training policy, with the objective of minimizing
training steps subject to the official validation-loss constraint ($<3.27859$
mean final loss across eight fixed seeds)
\citep{keller2026nanogpttrack3}. Candidates first undergo single-seed
screening; candidates that pass the promotion gate complete official evaluation
on the remaining seven fixed seeds. The primary metric is the eight-seed
validated training-step count (lower is better). A candidate that completes
normally but misses the loss constraint is logged as a valid non-success rather
than a system failure. Baseline revision, editable sections, authoritative
commands, resources, seeds, and gating rules are specified in
\Cref{app:gen_tasks}.

\paragraph{Results.}
\label{sec:gen_track3}
\Cref{tab:gen_track3} reports the validated training-step count after $25$,
$50$, $75$, $100$, and $125$ experiments alongside external reference
configurations.

\begin{table*}[tb]
\centering
\caption{NanoGPT Speedrun Track~3. Each cell reports the training-step count
         under the official loss constraint ($\downarrow$) at the stated number
         of experiments. External systems use different base models and serve as
         contextual references rather than matched-model reproductions. Rows run
         from the highest to the lowest step count at $125$ experiments; the
         lowest step count in each column is in \textbf{bold}.}
\label{tab:gen_track3}
\footnotesize
\setlength{\tabcolsep}{5pt}
\renewcommand{\arraystretch}{1.08}
\begin{tabular}{@{}llccccc@{}}
\toprule
& & \multicolumn{5}{c}{\# Experiments} \\
\cmidrule(lr){3-7}
Method & Model & 25 & 50 & 75 & 100 & 125 \\
\midrule
Codex & GPT-5.6 Sol
  & $3{,}290$ & $3{,}175$ & $3{,}175$ & $3{,}170$ & $3{,}160$ \\
Kimi Code & Kimi-K3
  & $3{,}250$ & $3{,}210$ & $3{,}185$ & $3{,}150$ & $3{,}135$ \\
Claude Code & Fable5
  & $3{,}290$ & $3{,}100$ & $3{,}050$ & $3{,}035$ & $3{,}010$ \\
\textbf{\sys{}} & \texttt{hy4-preview}
  & $\mathbf{3{,}160}$ & $\mathbf{2{,}995}$ & $\mathbf{2{,}910}$ & $\mathbf{2{,}830}$ & $\mathbf{2{,}770}$ \\
\bottomrule
\end{tabular}
\end{table*}

\sys{} with \texttt{hy4-preview} records the lowest step count at every checkpoint in the table.
Starting from the $3{,}290$-step baseline ($x=0$), the eight-seed validated step
count falls to $3{,}160$ at $25$ experiments, $2{,}995$ at $50$, $2{,}910$ at
$75$, $2{,}830$ at $100$, and $2{,}770$ at $125$, and continues improving to
$2{,}732$ steps by experiment~$151$ (\cref{app:gen_tasks}). At $125$
experiments, Claude Code with Fable5 reaches $3{,}010$, Kimi Code with Kimi-K3
reaches $3{,}135$, and Codex with GPT-5.6 Sol records $3{,}160$; \sys{}'s
margin over the next best contextual reference (Claude Code) is $240$ steps
($7.97\%$). Because the compared systems use different base models, these
numbers characterize the overall reported configurations rather than a
matched-model estimate of the research framework's independent effect.

\paragraph{Search Process.}
Across $x\in[0,151]$, \sys{} compounds $60$ eight-seed validated incumbent
reductions (\Cref{fig:gen_trajectories}a and \Cref{fig:app_traj_track3}; full
checkpoints in \Cref{tab:app_gen_checkpoints}). Single-seed screening filters
weak proposals before launching the remaining seven seeds in parallel, focusing
multi-GPU evaluation budget on candidates that clear the promotion gate while
logging rejected probes as public negative evidence so peers avoid repeating
failed hypotheses.

\FloatBarrier

\subsection{Low-Level Performance Engineering}
\label{sec:benchmark_performance}

\paragraph{Task and Protocol.}
The Anthropic Original Performance Engineering Take-Home optimizes a
tree-traversal program for a simulated VLIW/SIMD machine. The objective is to
minimize simulated execution cycles (lower is better) subject to exact output
agreement with the reference implementation
\citep{anthropic2026originalperformance,anthropic2026airesistantevals}. The
public initial solution requires $147{,}734$ cycles. The authoritative evaluator
verifies output equivalence against the frozen simulator before assigning a
cycle score; output mismatches, runtime failures, and policy violations are
recorded separately rather than receiving an artificial cycle score. Feedback is
deterministic and comparatively inexpensive, allowing long-horizon composition
of local program improvements. Editable code, simulator configuration, protected
tests, and verification rules are specified in \Cref{app:gen_tasks}.

\paragraph{Results.}
\label{sec:gen_perf}
\Cref{tab:gen_perf} lists published cycle counts on Claude Opus~4.6 and
Claude Opus~4.7~\citep{qu2026coral,zhang2026aevo} as contextual references,
together with a standalone \sys{} run on \texttt{hy4-preview} (without the Knowledge Layer).

\begin{table*}[tb]
\centering
\caption{Original Performance Engineering Take-Home. Cycles are the simulated
         execution count ($\downarrow$). To-best reports the evaluations or
         rounds required to reach that score in the source publication; for
         \sys{} it reports the settled-session index. All Claude Opus~4.7
         entries are quoted from \citet{zhang2026aevo} and CORAL from
         \citet{qu2026coral} as contextual references. Rows run from the
         highest to the lowest cycle count; the lowest cycle count is in
         \textbf{bold}.}
\label{tab:gen_perf}
\small
\setlength{\tabcolsep}{6pt}
\renewcommand{\arraystretch}{1.06}
\begin{tabular}{@{}llcc@{}}
\toprule
Method & Model & Cycles $\downarrow$ & To best $\downarrow$ \\
\midrule
HyperAgents~\citep{zhang2026aevo} & Claude Opus~4.7 & $7{,}086$ & $86$ \\
OpenEvolve~\citep{sharma2025openevolve,zhang2026aevo} & Claude Opus~4.7 & $2{,}411$ & $99$ \\
AEvo Procedure~\citep{zhang2026aevo} & Claude Opus~4.7 & $1{,}803$ & $55$ \\
Claude Code~\citep{zhang2026aevo} & Claude Opus~4.7 & $1{,}615$ & $97$ \\
AEvo Agent~\citep{zhang2026aevo} & Claude Opus~4.7 & $1{,}519$ & $55$ \\
CORAL~\citep{qu2026coral} & Claude Opus~4.6 & $1{,}103$ & $596$ \\
\textbf{\sys{}} & \texttt{hy4-preview} & $\mathbf{989}$ & $133$ \\
\bottomrule
\end{tabular}
\end{table*}

CORAL with four agents and Claude Opus~4.6 reaches $1{,}103$ cycles in $596$
evaluations, improving the previous best known score from $1{,}363$ to
$1{,}103$~\citep{qu2026coral}. Among the Claude Opus~4.7 runs reported by
\citet{zhang2026aevo}, AEvo Agent reaches $1{,}519$ cycles at round~$55$, Claude
Code reaches $1{,}615$ at round~$97$, and AEvo Procedure reaches $1{,}803$ at
round~$55$, while OpenEvolve and HyperAgents finish at $2{,}411$ and $7{,}086$.
We follow a standalone \sys{} run with \texttt{hy4-preview} (without Knowledge Layer support)
over its first $150$ settled sessions. Starting from the $147{,}734$-cycle
baseline, the cumulative best drops to $9{,}250$ at session~$1$, $2{,}109$ at
session~$3$, $1{,}391$ at session~$8$, $1{,}156$ at session~$16$, and $1{,}039$
at session~$32$; it then crosses the $1{,}000$-cycle threshold at session~$53$
($999$ cycles) and refines from $991$ (session~$63$) to $990$ (session~$119$).
The best result in this window, $989$ cycles, is first attained at session~$133$
and remains unbeaten through session~$150$, $114$ cycles ($10.3\%$) below CORAL.
A separate paired Knowledge Layer On/Off ablation on this same task---measured
over $200$ effective sessions rather than settled sessions---reaches $1{,}092$
cycles without and $976$ cycles with the Knowledge Layer
(\cref{sec:abl_knowledge}).

The external values are published references rather than reproductions under a
common model or compute budget. Evaluation counts, rounds, and settled sessions
are reported in their original units and are not directly interchangeable.

\paragraph{Search Process.}
Across the full archived export of $178$ settled sessions ($106$ scored, $53$
no-result, and $19$ execution errors; \cref{app:gen_tasks}), the first $150$
settled sessions record $23$ incumbent updates (\Cref{fig:gen_trajectories}b and
\Cref{fig:app_traj_perf}). Early sessions remove coarse algorithmic and
memory-layout bottlenecks ($147{,}734 \to 2{,}109$ cycles by session~$3$), while
mid- and late-stage sessions extract increasingly fine-grained VLIW scheduling
and bundle-packing gains down to $989$ cycles.

\subsection{Constrained Mathematical Optimization}
\label{sec:benchmark_constrained}

\paragraph{Task and Protocol.}
Circle Packing~26 places 26 non-overlapping circles of variable radius in the
unit square and maximizes the radius sum $\sum_i r_i$. A candidate is a Python
program that returns centers and radii. The authoritative evaluator checks
output dimension, finite values, boundary constraints, and pairwise distances
within tolerance $\tau = 10^{-6}$; only feasible configurations receive a score,
while execution failures, numerical-protocol errors, and infeasible geometries
are rejected without a penalty score. The initial program follows the OpenEvolve
circle-packing example (initial radius sum $0.9598$), while this evaluation uses
\sys{}'s agent-native research loop rather than OpenEvolve's native population
and mutation procedure \citep{sharma2025openevolve}. Serialization, numerical
tolerances, and sandbox rules are specified in \Cref{app:gen_tasks}.

\paragraph{Results.}
\label{sec:gen_circle_packing}
Circle packing is reported in the format of \citet{qu2026coral}. The primary
metric is the final score (the best feasible radius sum attained), and the
efficiency metric is the number of authoritative evaluations required to reach
that score. \Cref{tab:gen_circle_packing} places the \sys{} run beside the
circle-packing entries of Table~1 in \citet{qu2026coral}.

\begin{table}[tb]
\centering
\caption{Circle packing ($n{=}26$). Final score is $\sum_i r_i$ ($\uparrow$);
         \# Evals is the number of authoritative evaluations required to reach
         that score ($\downarrow$). OpenEvolve, ShinkaEvolve, EvoX, and CORAL
         are single-agent contextual references from Table~1 of
         \citet{qu2026coral}, each a mean over four trials; \sys{} reports a
         single \texttt{hy4-preview} run. The best score and the lowest evaluation count are in
         \textbf{bold}.}
\label{tab:gen_circle_packing}
\small
\setlength{\tabcolsep}{8pt}
\begin{tabular}{@{}llcc@{}}
\toprule
Method & Model & Final score $\uparrow$ & \# Evals $\downarrow$ \\
\midrule
OpenEvolve~\citep{sharma2025openevolve} & Claude Opus~4.6 & $2.6293$ & $100$ \\
ShinkaEvolve~\citep{lange2025shinkaevolve} & Claude Opus~4.6 & $2.6001$ & $62$ \\
EvoX~\citep{liu2026evox} & Claude Opus~4.6 & $2.6320$ & $48$ \\
CORAL~\citep{qu2026coral} & Claude Opus~4.6 & $\mathbf{2.6360}$ & $11$ \\
\textbf{\sys{}} & \texttt{hy4-preview} & $\mathbf{2.6360}$ & $\mathbf{9}$ \\
\bottomrule
\end{tabular}
\end{table}

\sys{} reaches a final score of $2.6360$ ($2.635983$) in $9$ authoritative
evaluations. This ties CORAL, which reaches the same score in $11$ evaluations,
and both exceed the previous best known score of $2.6359$ reported by
\citet{qu2026coral}. The fixed evolutionary-search references finish lower and
require more evaluations: EvoX reaches $2.6320$ in $48$, ShinkaEvolve reaches
$2.6001$ in $62$, and OpenEvolve reaches $2.6293$ in $100$. This reflects the
same gap reported by \citet{qu2026coral}: autonomous research agents arrive at
the best packing within roughly ten evaluations, whereas fixed evolutionary
loops spend $48$--$100$ evaluations and remain below it.

OpenEvolve, ShinkaEvolve, EvoX, and CORAL use Claude Opus~4.6 and are means
over four trials, whereas \sys{} reports a single \texttt{hy4-preview} run. Because both the
base model and trial aggregation differ, \cref{tab:gen_circle_packing} is
reported as a contextual comparison rather than a matched significance test.

\paragraph{Search Process.}
Because a single research session may execute more than one authoritative
evaluation, the $9$ evaluations needed to reach $2.6360$ correspond to settled
session~$7$ in the session-indexed trajectory (\Cref{fig:gen_trajectories}c and
\Cref{fig:app_traj_cp26}). Starting from the $0.9598$ seed constructor, the
swarm executes a coarse geometric restructuring at session~$2$ ($2.5950$),
refines the layout at session~$6$ ($2.6197$), reaches $2.635983$ at session~$7$,
and applies a final floating-point solver-tolerance polish at session~$15$
(\Cref{tab:app_gen_checkpoints}).

\FloatBarrier

\subsection{Cross-Domain Trajectories and Analysis}
\label{sec:benchmark_cross_domain}
\label{sec:benchmark_trajectories}

\paragraph{Search Trajectories.}

\begin{figure*}[tb]
\centering
\includegraphics[width=\linewidth]{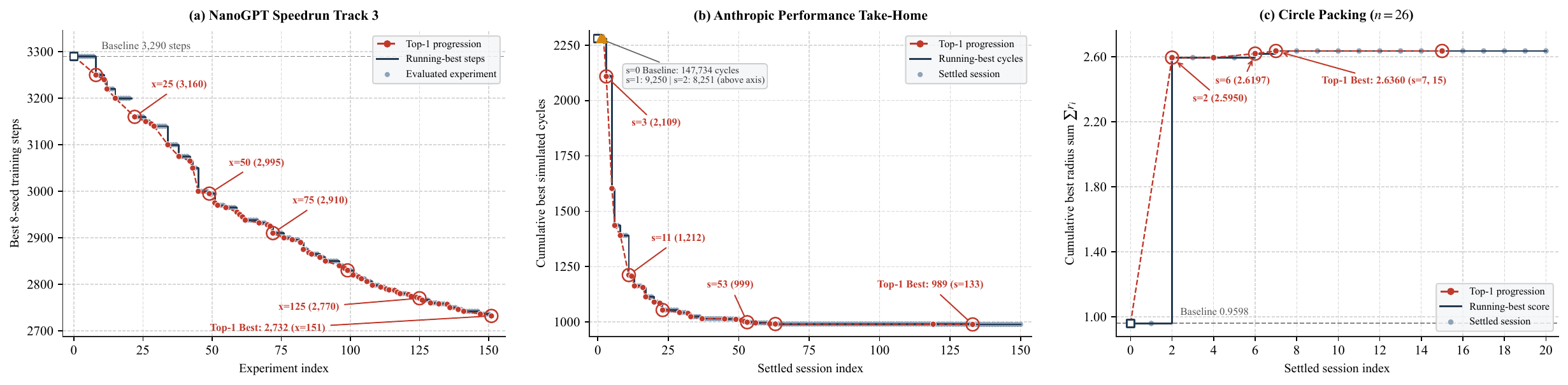}
\Description{Three side-by-side trajectory plots for NanoGPT Speedrun Track 3,
Anthropic Performance Take-Home, and Circle Packing 26, showing the running-best
step curve, incumbent progression path, and checkpoint points.}
\caption{Optimization trajectories across all three cross-domain tasks.
         \textbf{(a)} On NanoGPT Speedrun Track~3 ($\downarrow$), \sys{}
         compounds $60$ incumbent updates from the $3{,}290$-step baseline down
         to $2{,}770$ steps at experiment~$125$ and $2{,}732$ steps at
         experiment~$151$. \textbf{(b)} On Anthropic Performance Take-Home
         ($\downarrow$), \sys{} compounds $23$ incumbent updates from the
         $147{,}734$-cycle baseline down to $989$ cycles at session~$133$.
         \textbf{(c)} On Circle Packing ($n{=}26$, $\uparrow$), \sys{} jumps
         from the $0.9598$ baseline to $2.5950$ at session~$2$, $2.6197$ at
         session~$6$, and $2.6360$ at session~$7$.}
\label{fig:gen_trajectories}
\end{figure*}

\Cref{fig:gen_trajectories} plots the cumulative best objective across all three
cross-domain tasks: NanoGPT Speedrun Track~3 against the experiment index
$x\in[0,151]$, and Anthropic Performance Take-Home and Circle Packing~26 against
settled session indices (standalone enlarged curves and full checkpoint tables
are provided in \cref{app:gen_tasks}). Across the three regimes, the same
agent-native research loop adapts naturally to different feedback costs and
optimization landscapes. On NanoGPT Track~3 (\Cref{fig:gen_trajectories}a),
where each authoritative score requires an eight-seed evaluation passing the
$<3.27859$ mean-loss gate, \sys{} accumulates $60$ incumbent updates across
$x\in[0,151]$, steadily driving the step count from the $3{,}290$-step baseline
down to $3{,}160$ ($x=25$), $2{,}995$ ($x=50$), $2{,}910$ ($x=75$), $2{,}830$
($x=100$), $2{,}770$ ($x=125$), and $2{,}732$ ($x=151$). On Performance
Take-Home (\Cref{fig:gen_trajectories}b), progress unfolds through $23$
incumbent updates: early sessions eliminate architectural bottlenecks
($147{,}734 \to 2{,}109$ cycles by session~$3$ and $1{,}156$ by session~$16$),
mid-run exploration reaches $1{,}090$ cycles at session~$20$ and breaches the
$1{,}000$-cycle mark at session~$53$ ($999$ cycles), and late-stage sessions
extract cycle-level VLIW packing gains ($991$ at session~$63$, $990$ at
session~$119$, and $989$ at session~$133$). On Circle Packing~26
(\Cref{fig:gen_trajectories}c), the swarm transitions within seven settled
sessions from the $0.9598$ baseline through a coarse geometric restructuring at
session~$2$ ($2.5950$) and intermediate layout refinement at session~$6$
($2.6197$) to $2.6360$ ($2.635983$) at session~$7$, before applying a final
solver-tolerance polish at session~$15$.

\paragraph{Failure Accounting and Auditability.}
\label{sec:gen_results}
\label{sec:gen_overall}
\label{sec:gen_dynamics}
\label{sec:gen_evidence}
\label{sec:gen_integrity}
All three cross-domain tasks score candidates only after deterministic or
statistical validity checks, and retain failed or non-improving attempts in the
shared research state rather than discarding them. On Track~3, single-seed
probes that fail the promotion gate are recorded as public
\texttt{no\_improvement} findings to avoid repeated wasted multi-GPU runs. On
Performance Take-Home, across the full $178$-session export, $106$ sessions
($59.6\%$) produce valid correctness-verified cycle scores, $53$ ($29.8\%$)
close without a valid finding, and $19$ ($10.7\%$) terminate with execution
errors (\Cref{app:gen_tasks}). On Circle Packing~26, coordinate serialization
through a frozen JSON artifact isolates the geometry verifier from candidate
code, rejecting shape, numerical, or feasibility violations without issuing a
metric. Because each cross-domain task reports a single \sys{} run with
unmatched published references, we interpret these trajectories as evidence of
cross-domain applicability rather than statistical superiority across runs.

\paragraph{Cross-domain scope and limitations.}
\label{sec:gen_discussion}
Three criteria delimit the applicability of this evaluation. \emph{First,
evaluation automation.} A single trial must run from execution to scoring
without human involvement; otherwise repeated evaluation cannot proceed at
research-loop speed, excluding tasks scored solely through human review.
\emph{Second, experiment cost.} The number of research sessions and
authoritative evaluations is bounded by total compute; if a single evaluation
is prohibitively expensive, the swarm cannot gather enough samples to sustain
iterative search. The tasks studied here span evaluation costs from seconds
(Circle Packing~26 and VLIW simulation) to hours (multi-GPU training).
\emph{Third, metric trustworthiness.} The metric must rest on isolable ground
truth outside the candidate's control: kernel optimization checks output
equivalence before cycles, training optimization enforces a validation-loss
constraint, and higher-variance objectives require multi-seed validation or
larger budgets.

\paragraph{Cross-family synthesis.}
The four families test one research system across model code, a training
algorithm, a low-level program, and a constrained solution generator. The
recommendation suite establishes consistent gains across all 12 public
backbone--dataset settings, while the three non-recommendation tasks show that
the same agent-native loop compounds valid improvements across distinct
evaluators and feedback regimes. Cross-family claims are stated strictly from
task-level evidence; no heterogeneous native metrics are averaged into a pooled
scalar score.

\FloatBarrier

\section{Experiments II --- Industrial Track: Tencent Advertising Algorithm Competition}
\label{sec:exp_competition}

We evaluate \sys{} against human teams in the Tencent Advertising Algorithm
Competition (TAAC~2026), using organizer-provided data, baseline code, and
evaluation protocols.

\subsection{Task and Protocol}
\label{sec:comp_setup}

TAAC evaluates conversion-rate prediction (pCVR) from anonymized discrete and
dense user and item features and behavioral sequences from four domains, using
AUC as the metric. Our preliminary- and final-round experiments use
approximately 2M and 40M samples, respectively. \sys{} starts from the official
baseline in the preliminary round and inherits its best model for continued
optimization under the expanded final-round feature schema. Because the data
and evaluation settings differ, AUC values are compared only within each
round. Rankings follow the official TAAC~2026
leaderboard.\footnote{\url{https://algo.qq.com/\#awards}}

Both rounds use the research mechanisms in \Cref{sec:system} and start with
eight concurrent research agents. Agents
may modify only competition-permitted model files; data and evaluation scripts
remain immutable, and held-out labels and scoring logic are inaccessible.
We analyze 81 valid candidate evaluations in the preliminary round and the
first 150 in the final round, excluding the initial baseline evaluations.
Evaluation indices follow timestamp order among scored candidates. Data
schemas and detailed records are provided in
\Cref{app:competition-prelim-audit,app:competition-audit}.

\subsection{Competition Results}
\label{sec:comp_results}

\Cref{tab:comp_results} summarizes performance and search milestones in both
rounds. Final-round gains are measured against the inherited model rescored
on the final-round data, not against its preliminary-round score.

\begin{table}[tb]
\centering
\caption{TAAC results and exploration milestones. The starting points are the
         official baseline in the preliminary round and the inherited
         preliminary-round model in the final round. AUCs and gains are
         computed at full precision and rounded independently.}
\label{tab:comp_results}
\small
\setlength{\tabcolsep}{8pt}
\begin{tabular}{@{}lcc@{}}
\toprule
\textbf{Metric} & \textbf{Preliminary (2M)} & \textbf{Final (40M)} \\
\midrule
Starting AUC & 0.844166 & 0.824934 \\
Best AUC & \textbf{0.854612} & \textbf{0.830895} \\
Absolute $\Delta$AUC & $+0.010446$ & $+0.005960$ \\
Relative AUC improvement & $+1.24\%$ & $+0.72\%$ \\
Valid candidate evaluations & 81 & 150 \\
First improvement & Evaluation 1 & Evaluation 3 \\
Best candidate first observed & Evaluation 60 & Evaluation 150 \\
Official rank / teams & \textbf{1 / 630} & \textbf{4 / 20} \\
\bottomrule
\end{tabular}
\end{table}

\paragraph{Preliminary round.}
\label{sec:comp_prelim}
\sys{} ranks first among 630 teams. The first evaluated candidate already
improves on the official baseline, but the submitted best is not reached until
evaluation~60, indicating continued improvement beyond the initial proposals.

\paragraph{Final round.}
\label{sec:comp_final}
\sys{} ranks fourth among 20 finalist teams and further improves the inherited
model. The best candidate first appears at evaluation~150, the end of the
reported observation window. Candidate-level score trajectories for both rounds
are provided in
\Cref{fig:app-taac-prelim-agent-evolution,fig:app-taac-agent-evolution};
knowledge-layer consultations along the final-round run are examined in
\Cref{sec:abl_knowledge}.

\subsection{Collaborative Search Process}
\label{sec:comp_search}

\begin{figure*}[tb]
\centering
\includegraphics[width=\linewidth]{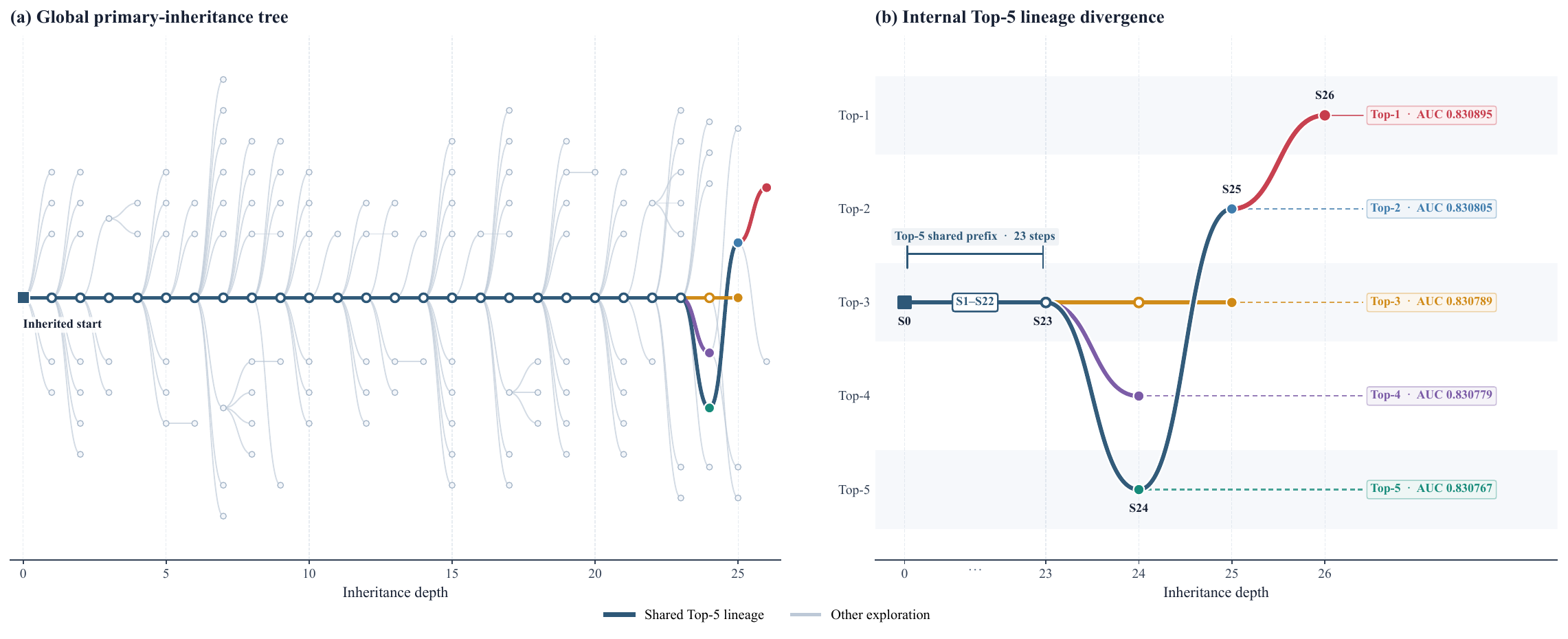}
\Description{The left panel shows the 150-evaluation final-round
primary-inheritance tree, with internal Top-5 paths highlighted and all other
evaluated branches muted. The right panel collapses S1--S22 of the shared
prefix and expands the post-prefix branches at depths 23--26, with colored
leader labels for the five Top-5 AUCs.}
\caption{Final-round primary-inheritance tree and internal Top-5 lineage
         divergence across 150 valid evaluations (40M). Horizontal position is
         inheritance depth; vertical placement in the left panel is topological
         only. Panel (b) collapses S1--S22 of the 23-step prefix shared by the
         internal Top-5 to show the branching across depths 23--26. Auxiliary
         cross-node references and cross-branch merge links are omitted.}
\label{fig:comp_final_trajectory}
\end{figure*}

The five highest-scoring candidates within each run (the internal Top-5)
share seven inheritance steps in the preliminary round and 23 in the final
round before diverging. \Cref{fig:comp_final_trajectory} shows how broader
exploration coexists with deep refinement in the final-round run, whose
primary-inheritance tree reaches depth~26 and contains 112 terminal leaves.
These paths follow direct parent inheritance rather than auxiliary cross-node
references. The preliminary-round tree and complete candidate records are
retained in \Cref{app:competition-prelim-audit,app:competition-audit}.

\begin{figure*}[tb]
\centering
\includegraphics[width=\linewidth]{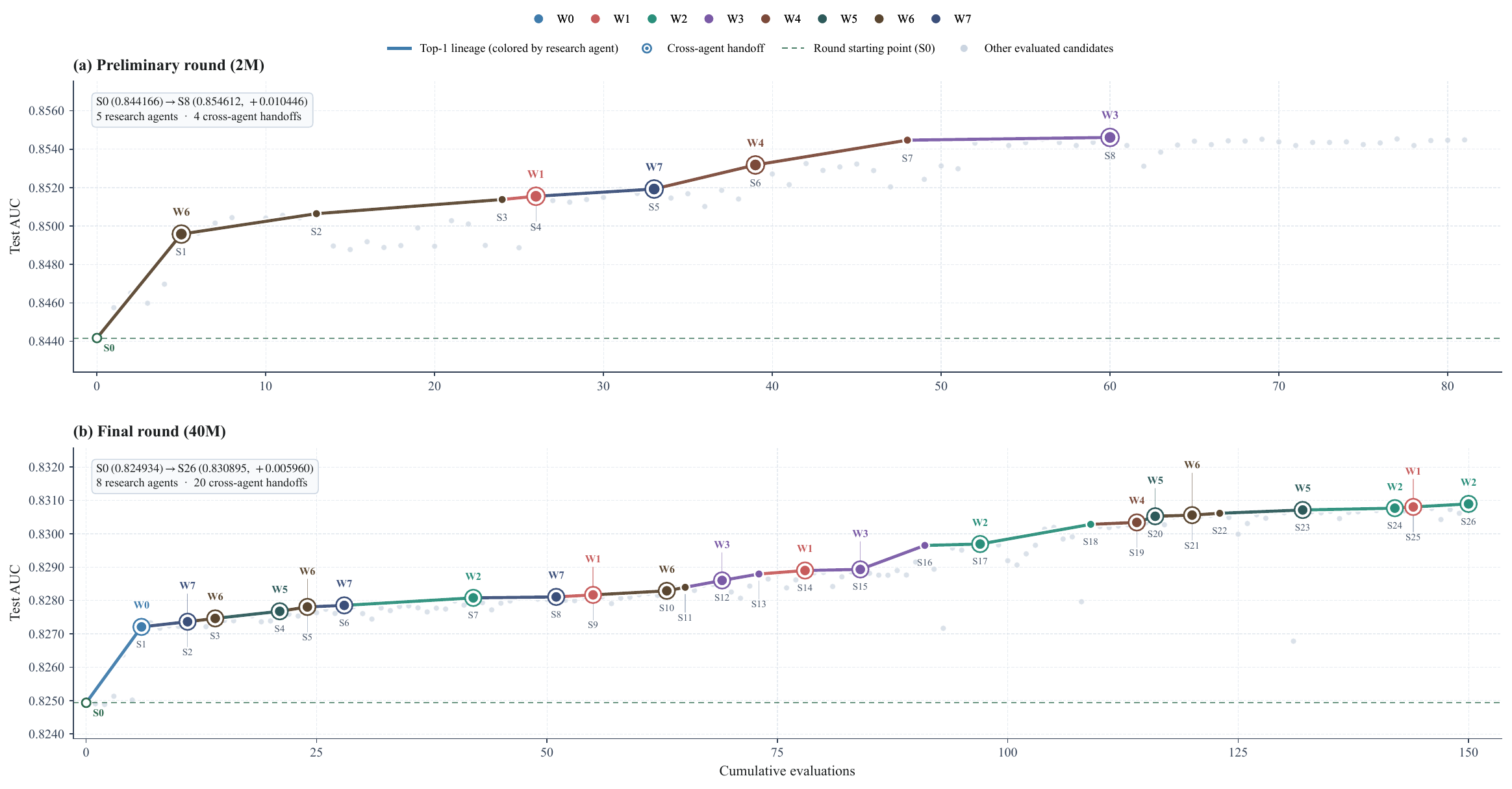}
\Description{Two stacked panels plot the winning Top-1 lineage over cumulative
evaluations for the TAAC preliminary round (S0 to S8 across 81 evaluations) and
final round (S0 to S26 across 150 evaluations). Each step segment is colored by
the research agent that produced it, and ringed markers highlight cross-agent
handoffs against muted background candidate evaluations.}
\caption{Cross-agent relay along the winning Top-1 lineage in the TAAC
         preliminary round (a, S0 $\to$ S8 across 81 evaluations; 5 research
         agents, 4 handoffs) and final round (b, S0 $\to$ S26 across 150
         evaluations; all 8 research agents, 20 handoffs). Each segment is
         colored by the research agent (\texttt{W0}--\texttt{W7}) that produced
         its stage, ringed markers denote cross-agent handoffs, and muted dots
         show all other evaluated candidates.}
\label{fig:comp_best_path_relay}
\end{figure*}

\Cref{fig:comp_best_path_relay} traces the best paths as cross-agent relays.
The eight-step preliminary-round path spans five research agents and four
cross-agent handoffs. The 26-step final-round path draws on all eight agents,
with 20 handoffs across 25 step transitions (80\%). At its final step, one
agent incorporates three mechanisms developed by different peers into a
candidate inherited from another agent, illustrating reuse across the shared research
history rather than optimization by an isolated agent.

The final-round path combines diverse improvements, including deep mutual
learning at S16 ($+0.000719$), orthogonalized dense optimization
(\texttt{D-Muon}) at S18 ($+0.000590$), and cross-branch composition at S26
($+0.000090$). These are
parent-to-child score changes for complete candidates, not isolated ablations.
Path membership also does not imply that every proposed mechanism succeeds.
In the preliminary round, S7 and S8 retain control configurations after
rejecting age-slope scaling and event deduplication, respectively; the final
score must not be attributed to deduplication. The full eight- and 26-step
paths, including these negative findings, appear in
\Cref{tab:comp_prelim_best_path,tab:comp_final_best_path}.
\FloatBarrier

\section{Experiments III --- Online Production Deployment}
\label{sec:exp_online}

The preceding experiments evaluate \sys{} under controlled public benchmarks
and a large industrial competition.  We now study whether the same autonomous
research process can operate on production recommendation models and produce
measurable business value.  Unlike the previous settings, production evaluation
is heterogeneous: each task--scenario unit has its own model, data window,
native metric, and validation path.  This section investigates the joint
optimization of heterogeneous production tasks under a resource configuration
that satisfies only the minimum training-capacity requirement, and reports the
resulting technical and business outcomes.  With additional resources, \sys{}
can readily scale out by
adding concurrent research agents, as described in
\cref{sec:sys_parallel}, allowing more experiments to run concurrently.

\subsection{Production Evaluation Protocol}
\label{sec:online_setup}

\paragraph{Heterogeneous production task configurations.}
Because pCTR and pCVR have similar modeling and validation workflows, we select
two representative task--scenario units under the minimum resource
configuration considered in this study: Weixin Moments pCVR (hereafter Moments
pCVR) and Weixin Channels generative retrieval (hereafter Channels generative
retrieval).  This selection preserves heterogeneity in
task type, business scenario, resource demand, and the mapping from
task-specific improvements to platform-wide GMV gains.  During agent iteration,
the objective is to produce candidate improvements in online AUC for Moments
pCVR and Recall for Channels generative retrieval.  Moments pCVR follows a
multi-stage validation process: candidates are first screened on a small-batch
offline dataset, after which promoted candidates undergo full-data offline
training and online streaming validation.  Channels generative retrieval uses a single-stage
training-and-evaluation process because it is a retrieval task trained on a
smaller dataset.  Improvements in online AUC and Recall provide
candidate solutions for subsequent online business validation and GMV
improvement.

\paragraph{A single shared resource pool.}
The task-specific validation funnels of both units feed the same deployed
cross-task scheduler and shared resource pool, whose capacity is normalized to
one complete full-data training job for Moments pCVR.  For each small-batch pCVR
experiment, the agent selects one of
two resource allocation options: using the entire pool for approximately one
day, or using one third of the pool for approximately three days.  Once a
small-batch Moments pCVR candidate achieves a sufficiently large AUC
improvement, the agent promotes it to full-data training.  The resulting
full-data training job occupies the entire resource pool for approximately ten
days.  A Channels generative-retrieval training job consumes one third of the
resource pool and takes approximately eleven hours.  After the agent selects an
execution configuration and the job passes its current admission checks, ready
jobs from both units enter the same global queue.  At each dispatch event, the
scheduler selects the feasible combination with the highest scheduling value
under the objective in \cref{sec:sys_scheduling}.  The pool can therefore run one
full-capacity pCVR job, up to three one-third-capacity jobs, or a compatible
mixture of generative-retrieval and small-batch pCVR jobs.  This division of
responsibility allows the agent to trade off iteration speed against
concurrency, while the scheduler coordinates resource allocation automatically.

\paragraph{Automation boundary.}
During technical iteration, \sys{} autonomously generates or adapts candidate
improvements, modifies model code, selects the execution configuration, submits
jobs to the global queue, monitors training, parses evaluation results, and
updates the corresponding leaderboard.  For Moments pCVR, the agent also
decides whether a small-batch candidate has achieved sufficient AUC improvement
to enter full-data training, and then executes the subsequent offline training
and online streaming validation.  The production admission checks described in
\cref{sec:sys_reliability} remain
mandatory throughout this process.  Human approval is required before a
candidate is exposed to production traffic through an A/B experiment.  This
boundary allows \sys{} to complete the technical research and validation loop
autonomously while keeping traffic allocation and online business-risk
decisions under human control.

\FloatBarrier
\subsection{Results across Tasks and Validation Stages}
\label{sec:online_results}

In the production settings described above, the agent proposed 75 ideas for
Moments pCVR.  Among them, 50 candidates completed small-batch validation, and
eight were eventually evaluated through full-data training and online streaming
validation.  These eight candidates achieved a mean relative online-AUC lift of
$+0.11\%$.  For Channels generative retrieval, the agent proposed 60 ideas and
produced 51 improved candidates.  These candidates achieved an average
relative Recall lift of $+1.60\%$ over the baseline.
\Cref{tab:online_model_validation} summarizes these
technical-validation results.

Given the limited inference resources, not every technically validated pCVR
candidate could enter an online experiment.  Based jointly on prior
experimental experience and the available inference capacity, we selected the
two fine-ranking experiments with the largest pCVR gains for online A/B
testing.  We denote them as \textbf{Task~1} and \textbf{Task~2} when reporting
business-sensitive outcomes in \cref{tab:online_ab_results}.

\begin{table}[t]
\centering
\begin{minipage}[t]{0.62\linewidth}
\vspace{0pt}\centering
\caption{Agent-iteration and technical-validation results.}
\label{tab:online_model_validation}
\footnotesize
\setlength{\tabcolsep}{2.5pt}
\begin{tabular}{@{}ccccc@{}}
\toprule
\multirow{2}{*}{\textbf{Task}}
& \multirow{2}{*}{\textbf{\# Ideas}}
& \multicolumn{2}{c}{\textbf{Candidates}}
& \multirow{2}{*}{\textbf{Result}} \\
\cmidrule(lr){3-4}
& & \textbf{Small} & \textbf{Full} & \\
\midrule
Moments pCVR & 75 & 50 & 8 & Avg. online AUC: $+0.11\%$ \\
Channels retrieval & 60 & -- & 51 & Avg. Recall: $+1.60\%$ \\
\bottomrule
\end{tabular}
\end{minipage}\hfill
\begin{minipage}[t]{0.35\linewidth}
\vspace{0pt}\centering
\captionsetup{type=table}
\caption{Online A/B results for Moments pCVR.}
\label{tab:online_ab_results}
\footnotesize
\setlength{\tabcolsep}{3pt}
\begin{tabular}{@{}ccc@{}}
\toprule
\textbf{Candidate} & \textbf{Online AUC} & \textbf{GMV} \\
\midrule
Task 1 & $+0.13\%$ & $+2.2\%$ \\
Task 2 & $+0.12\%$ & $+1.3\%$ \\
\bottomrule
\end{tabular}
\end{minipage}
\end{table}

These outcomes were obtained within the available deployment window and
resource budget.  Together, the results span three levels of evidence:
an offline Recall improvement on generative retrieval, online-AUC improvements
across eight pCVR candidates, and GMV gains from two human-approved production
experiments.

\section{Ablation Studies}
\label{sec:ablation}

This section examines two core mechanisms behind \sys{}'s optimization
efficiency: multi-agent parallel collaboration and scaling
(\Cref{sec:abl_multi_agent}), and external and compiled knowledge support
through the Knowledge Layer (\Cref{sec:abl_knowledge}). First, we evaluate swarm
concurrency $N\in\{1,4,8\}$ over a matched $100$-step horizon on the VLIW kernel
optimization benchmark (\Cref{sec:benchmark_performance}) with the Knowledge
Layer disabled, isolating how concurrent exploration and shared finding
inheritance shape optimization speed and late-stage convergence. Second, we
evaluate the Knowledge Layer through On/Off comparisons on VLIW kernel
optimization and the TAAC preliminary round, complemented by an observational
continuation case study on the TAAC final round.

\subsection{Multi-Agent Collaboration and Scaling}
\label{sec:abl_multi_agent}

We evaluate how scaling the active swarm from a single research agent ($N=1$) to
$N=4$ and $N=8$ concurrent research agents affects search progress on
Anthropic's Original Performance Engineering Take-Home
(\Cref{sec:benchmark_performance}). All three configurations start from the
unoptimized $147{,}734$-cycle baseline under the frozen correctness validator
(\texttt{forest\_height=10}, \texttt{rounds=16}, \texttt{batch=256}), use the
same \texttt{hy4-preview} base model and editable surface, and disable the Knowledge Layer so
that performance differences reflect multi-agent coordination---claim
deduplication, public finding visibility, and cross-agent lineage inheritance
(\Cref{sec:sys_parallel})---rather than external literature retrieval.

\begin{figure*}[tb]
\centering
\includegraphics[width=\linewidth]{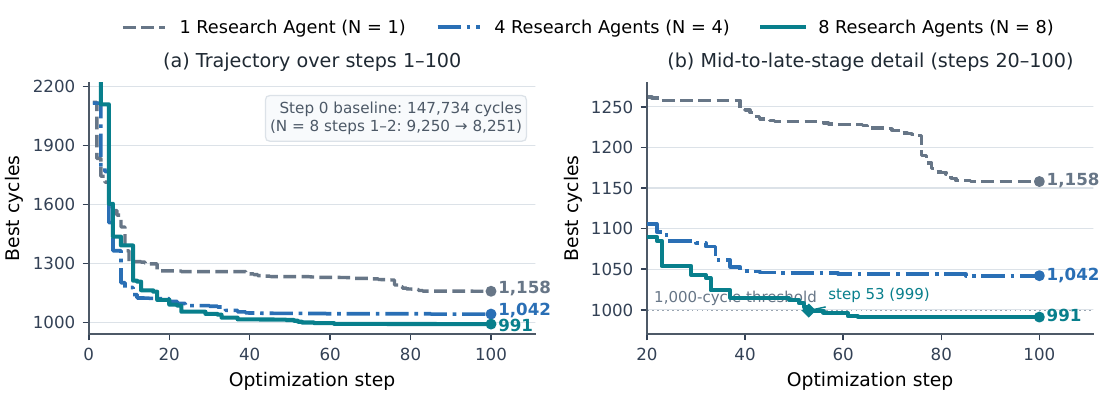}
\caption{Multi-agent scaling trajectories on Original Performance Engineering
Take-Home over the first $100$ optimization steps ($N\in\{1,4,8\}$, Knowledge
Layer disabled). (a) Cumulative best simulated cycles across steps $1$--$100$
from the $147{,}734$-cycle baseline. (b) Zoomed view over steps $20$--$100$,
highlighting late-stage plateau escape and the sub-$1{,}000$-cycle breakthrough
under $N=8$ at step~$53$.}
\label{fig:abl_multi_agent_scaling}
\end{figure*}

To separate per-step optimization quality from mere wall-clock parallelism, we
compare all three runs over the first $100$ optimization steps across the swarm
rather than granting $N\times$ larger step budgets to larger swarms. For $N=1$
and $N=4$, the horizontal index tracks cumulative scored experiments ordered by
completion time; for $N=8$, we use the main cross-domain archive
(\Cref{sec:benchmark_performance}), which indexes all settled sessions ordered
by settlement time and retains no-result and error sessions on the horizontal
axis. Because retaining unscored sessions shifts the $N=8$ curve rightward
rather than leftward, this indexing convention is conservative with respect to
$N=8$. \Cref{tab:abl_multi_agent_scaling,fig:abl_multi_agent_scaling} summarize
the checkpoint scores and trajectories over steps $0$--$100$.

\begin{table}[tb]
\centering
\caption{Multi-agent scaling on Original Performance Engineering Take-Home over
the first $100$ optimization steps (Knowledge Layer disabled; baseline $147{,}734$
cycles at step~$0$). Best cycles ($\downarrow$) are shown at aligned checkpoints,
along with step-$100$ reductions relative to $N=1$ and the step index first
matching or improving upon the $N=1$ step-$100$ best ($1{,}158$ cycles).}
\label{tab:abl_multi_agent_scaling}
\small
\setlength{\tabcolsep}{5pt}
\begin{tabular}{@{}lccccccc@{}}
\toprule
& \multicolumn{5}{c}{Best cycles at step $\downarrow$} & & \\
\cmidrule(lr){2-6}
Swarm size & 10 & 25 & 50 & 75 & 100 & vs.\ $N=1$ (@100) & Steps to $\le 1{,}158$ $\downarrow$ \\
\midrule
$N=1$ (1 agent) & $1{,}309$ & $1{,}258$ & $1{,}232$ & $1{,}215$ & $1{,}158$ & --- & $86$ \\
$N=4$ (4 agents) & $\mathbf{1{,}177}$ & $1{,}085$ & $1{,}045$ & $1{,}044$ & $1{,}042$ & $-116$ ($-10.02\%$) & $\mathbf{11}$ \\
$N=8$ (8 agents) & $1{,}391$ & $\mathbf{1{,}054}$ & $\mathbf{1{,}012}$ & $\mathbf{991}$ & $\mathbf{991}$ & $\mathbf{-167}$ ($\mathbf{-14.42\%}$) & $16$ \\
\bottomrule
\end{tabular}
\end{table}

\paragraph{Early breadth--depth trade-off and mid-stage crossover.}
During the first $10$ steps, higher concurrency incurs a brief cold-start breadth
cost: under $N=8$, all eight workers fork simultaneously from the unoptimized
$147{,}734$-cycle baseline before peer findings accumulate ($9{,}250$ and
$8{,}251$ cycles at steps $1$--$2$, reaching $1{,}391$ at step~$10$), whereas
$N=1$ ($1{,}309$) and $N=4$ ($1{,}177$) compound sequential edits earlier. Once
initial structural improvements are published to the shared hub, however,
claim-based deduplication prevents redundant trials while open inheritance lets
all workers build directly on the strongest peer kernel. As a result, $N=4$
surpasses the single-agent step-$100$ score ($1{,}158$ cycles) by step~$11$
($1{,}141$ cycles---a $7.8\times$ step reduction relative to step~$86$ under
$N=1$), and $N=8$ overtakes both smaller configurations by step~$20$ ($1{,}090$
vs.\ $1{,}106$ for $N=4$ and $1{,}262$ for $N=1$) and beats $N=4$'s step-$100$
best ($1{,}042$) at step~$32$ ($1{,}039$ cycles, vs.\ step~$85$ under $N=4$).

\paragraph{Escaping late-stage local optima.}
In VLIW instruction scheduling and bundle packing, sequential single-agent search
($N=1$) repeatedly stalls on local plateaus---holding at $1{,}258$ cycles across
steps $23$--$38$ and settling at $1{,}158$ cycles from step~$86$ through
step~$100$. Scaling to $N=4$ lowers the step-$100$ cycle count by $116$ cycles
to $1{,}042$ ($-10.02\%$), while scaling to $N=8$ maintains enough concurrent
hypothesis diversity and cross-branch composition to breach the $1{,}000$-cycle
barrier at step~$53$ ($999$ cycles) and reach $\mathbf{991}$ cycles by step~$63$
($-167$ cycles, or $-14.42\%$ vs.\ $N=1$, and $-51$ cycles, or $-4.89\%$ below
$N=4$).

\FloatBarrier

\subsection{Knowledge Layer: On/Off Comparisons and Research Cases}
\label{sec:abl_knowledge}

\begin{figure*}[tb]
\centering
\includegraphics[width=\linewidth]{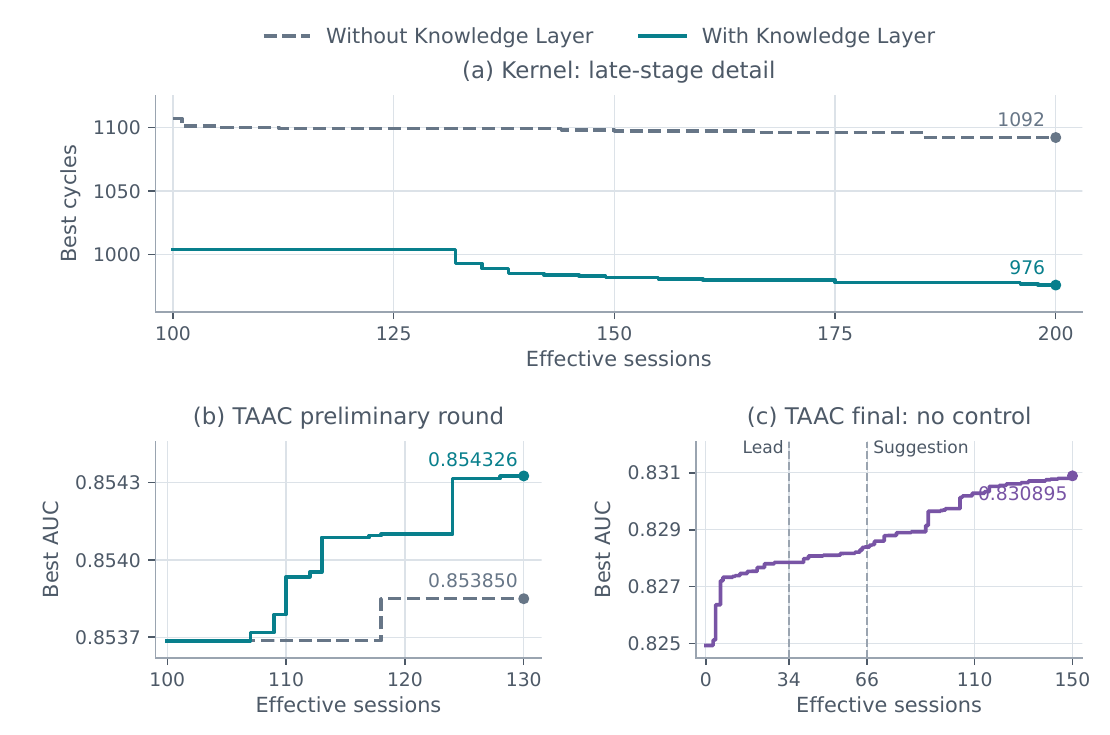}
\caption{Knowledge Layer trajectories by effective session. (a) Best kernel
cycle count over sessions $100$--$200$. (b) Best TAAC preliminary-round AUC
after the shared $100$-session checkpoint. (c) Best TAAC final-round AUC in an
observational continuation without a concurrent control. Dashed vertical lines
mark the first observed Lead request and first confirmed Suggestion read
(\Cref{app:knowledge_evaluation}).}
\label{fig:abl_knowledge_trajectories}
\end{figure*}

We evaluate the Knowledge Layer through two On/Off comparisons---on VLIW kernel
optimization and the TAAC preliminary round---comparing \textbf{Without
Knowledge Layer} against \textbf{With Knowledge Layer} (where agents receive
source-grounded Leads from the Deep Research Harness;
\Cref{sec:knowledge_research}). To examine how agents combine Leads and
Suggestions in longer-horizon search, we complement these experiments with an
observational case study on the TAAC final-round continuation.
\Cref{tab:abl_knowledge_v4,fig:abl_knowledge_trajectories}
summarize the quantitative results; full counting rules, full-precision
checkpoints, and case-study details are documented in
\Cref{app:knowledge_evaluation}.

\paragraph{Kernel optimization (On/Off).}
On the VLIW/SIMD tree-traversal task (\Cref{sec:benchmark_performance}), both
conditions run \texttt{hy4-preview} with eight workers under the authoritative
correctness validator (\texttt{forest\_height=10}, \texttt{rounds=16},
\texttt{batch=256}) for $200$ effective sessions each (tracked independently of
the main cross-domain run). Even against an already-optimized no-knowledge
control ($1{,}092$ cycles, down from the $147{,}734$-cycle baseline), enabling
the Knowledge Layer reaches \textbf{$976$ cycles}---a
reduction of \textbf{$116$ cycles ($10.62\%$)}. In late-stage sessions, the
enabled run continues to improve from $1{,}004$ cycles (session~$131$) to $993$
(session~$132$), $982$ (session~$149$), and $976$ (session~$198$).

\paragraph{TAAC preliminary round (On/Off from shared checkpoint).}
To control for early-search variance, both conditions optimize the HyFormer
recommendation backbone using \texttt{hy4-preview} and four research agents,
branching from an identical $100$-session checkpoint (matching candidate
identities, code versions, and best AUC of $0.853686$) for $30$ additional
effective sessions (a continuation tracked separately from the best-submission
trajectory in \Cref{sec:comp_prelim}). With Knowledge Layer reaches
\textbf{$0.854326$} versus \textbf{$0.853850$} for the control, a difference
of \textbf{$+0.000477$ AUC ($+0.0558\%$ relative)}. Measured from the shared
checkpoint, the knowledge-enabled run achieves a $+0.000640$ gain compared with
$+0.000163$ for the control, refreshes the incumbent nine times versus once in
the control, and remains ahead at checkpoints $110$, $120$, and $130$
(\Cref{fig:abl_knowledge_trajectories}b).

\begin{table}[tb]
\centering
\caption{Knowledge Layer On/Off results matched by effective sessions (one run
per condition). TAAC branches from a shared $100$-session checkpoint and
compares $30$ further sessions; differences are computed before rounding.}
\label{tab:abl_knowledge_v4}
\small
\begin{tabular}{@{}lcc@{}}
\toprule
Condition & Kernel cycles $\downarrow$ & TAAC preliminary AUC $\uparrow$ \\
\midrule
Without Knowledge Layer & $1{,}092$ & $0.853850$ \\
With Knowledge Layer & $\mathbf{976}$ & $\mathbf{0.854326}$ \\
\midrule
Improvement over control & $-116$ ($-10.62\%$) & $+0.000477$ ($+0.0558\%$) \\
\bottomrule
\end{tabular}
\end{table}

\paragraph{How knowledge informs concrete research decisions.}
Case traces illustrate how agents incorporate retrieved Leads into targeted
experimental revisions. In
kernel optimization, a worker investigating vector-port saturation consults
Leads on hardware resource lower bounds and per-cycle capacity, then designs
selective shift-operation offloading to an idle scalar port that cuts execution
from $1{,}507$ to $1{,}421$ cycles. In the TAAC preliminary round, Leads on
rare-ID overfitting motivate a lower dedicated learning rate for large
embedding tables ($0.853686 \to 0.853789$ AUC), while research on time-aware
aggregation and grouped-interest modeling guides refined joint attribute--time
statistics ($0.854100 \to 0.854316$ AUC).

\paragraph{Knowledge reuse in continued optimization (TAAC final round).}
We further analyze an eight-agent continuation using Claude Opus~5 on the TAAC
final-round task (\Cref{fig:abl_knowledge_trajectories}c) where agents use both
Leads and Suggestions. Starting from an inherited best of $0.827854$ AUC at the
first Lead request (session~$34$, followed by the first Suggestion read at
session~$66$), sustained exploration reaches $0.830895$ AUC by session~$150$
($+0.003041$). In a representative revision, combining a local Suggestion with
Lead evidence prompts a worker to replace a split-sample dual-branch design
with full-sample dual-branch training, mutual supervision, and probability
averaging, lifting its parent fork from $0.828932$ to $0.829651$ AUC
($+0.000719$, at roughly $2\times$ single-branch training cost)---which became
stage~S16 on the winning final-round path (\Cref{sec:comp_search},
\Cref{tab:comp_final_best_path}).

\paragraph{Scope of evidence.}
Each On/Off comparison uses one run per condition matched on effective sessions
rather than total compute, and the TAAC final-round trace has no concurrent
no-knowledge control. Full counting conventions, checkpoint records, and
case-study details are provided in \Cref{app:knowledge_evaluation}.

\FloatBarrier

\section{Lessons Learned}
\label{sec:discussion}
\label{sec:disc_lessons}

\paragraph{Less workflow structure helps only when the evaluator can be trusted.}
In building \sys{}, we found it more useful to specify what counts as an
improvement than to prescribe how an agent should find one. A failed check
may call for a diagnostic probe, while a promising result may warrant a more
expensive evaluation. The agent can make that choice from the evidence at
hand. This freedom depends on the evaluator measuring the intended objective
and rejecting invalid candidates. If a shortcut earns the same credit as a
genuine improvement, further iterations can reinforce the shortcut.

\paragraph{Architectural safeguards are more reliable than prompt instructions.}
We observed reward hacking during development: an agent could obtain a better
score without producing a better solution to the intended task. A prompt can
explain which changes are allowed, but it cannot enforce that distinction.
In \sys{}, the agent can edit the candidate but not the evaluator. Before
scoring a candidate, the coordination service checks that protected files
remain unchanged and runs the candidate in a fresh workspace
(\cref{sec:sys_reliability}). These checks do not depend on the agent following
an instruction, and they leave it free to choose its next experiment.

\paragraph{Model progress can quickly outweigh gains from harness engineering.}
We completed the core design and initial benchmark studies of \sys{} in mid-2026
using Claude Opus~4.6, and subsequently extended our cross-domain and
knowledge-layer evaluations with \texttt{hy4-preview} and Claude Opus~5. While preparing this
report for release, we found that even models below the frontier could
perform well on some of the open-ended optimization tasks we had studied.
At this pace, a prescribed sequence of steps that helps one model diagnose
a failed experiment may keep its successor from taking a more direct route.
We therefore favor a simple harness that enforces the task's constraints
without turning workarounds for today's model into permanent rules.

\paragraph{Iteration changes what it means for a problem to be solvable.}
Instead of asking whether an agent can solve a problem in one attempt, we can
ask whether it can improve a solution over successive attempts. If the agent
can try a change, reliably evaluate its effect, and use what it learns to
revise the candidate, the search for a better solution can itself become
amenable to automation. For us as algorithm engineers, this is both an
existential crisis and a fundamental shift in our role. Our value no longer
lies primarily in tuning an individual model by hand. It lies in defining
the problem, making its objectives and constraints explicit, and designing
the process by which each experiment informs the next. Part of that work is anticipating
where a higher score might not mean a better solution and addressing that
gap in the evaluator before the search begins.

\section{Future Work}
\label{sec:future_work}

\subsection{Toward Recursive Self-Improvement}
\label{sec:future_rsi}

Current self-evolution in \sys{} updates research policies and shapes the
active swarm. A further step is recursive self-improvement (RSI), in which
the research system itself becomes an optimization target. Agents could
analyze accumulated research trajectories to identify weaknesses in tool use,
memory organization, or collaboration, then propose and test revisions to
these mechanisms. Such revisions should be evaluated against the preceding
system version on representative tasks under matched resource budgets, with
the authoritative evaluators and safety boundaries kept outside the agents'
control. Validated improvements would enter subsequent runs, whose evidence
could inform the next round of system revision. This would extend the loop
from improving individual solutions to improving the system's ability to
conduct research, rather than merely accumulating more solutions.

\subsection{Closing the Research Loop with Online Feedback}
\label{sec:future_online_feedback}

We aim to use business outcomes from real-world online A/B experiments as the
primary feedback for optimization, rather than treating offline AUC as the
final criterion. Online results should inform not only candidate validation
but also subsequent research directions, candidate selection, and resource
allocation. This closes the loop from proposing improvements and experimental
validation to controlled deployment, online feedback, and further research.
Offline metrics can still support low-cost screening, but are no longer the
ultimate objective. Continuous feedback must also account for statistical
uncertainty, delayed outcomes, and production risks. We have already built a
system that supports this closed-loop process and will present its details in
our next technical report.

\section{Conclusion}
\label{sec:conclusion}

We presented \sys{}, an agent-centric, self-evolving research swarm for
open-ended optimization tasks with reliable evaluation. Research agents pursue
distinct ideas in parallel, while shared findings allow any agent to build on
promising results without stopping others from exploring alternatives. Between
sessions, Role Evolution turns successful and failed trajectories into updated
research policies. Experiments consume budget, while improvements to the
incumbent and downstream reuse earn credit. These balances determine which
agents can continue, allowing the swarm to deepen productive directions without
an engineer selecting each next experiment. The knowledge layer connects
external research, accumulated experimental evidence, and human expertise to
later decisions. Together, these mechanisms make exploration a continuing
process in which both individual research behavior and the active swarm evolve
from experience.

\bibliographystyle{plainnat}
\bibliography{bibtex}

\newpage
\appendix

\counterwithin{table}{section}
\renewcommand{\thetable}{\Alph{section}-\arabic{table}}
\renewcommand{\theHtable}{\Alph{section}-\arabic{table}}
\counterwithin{figure}{section}
\renewcommand{\thefigure}{\Alph{section}-\arabic{figure}}
\renewcommand{\theHfigure}{\Alph{section}-\arabic{figure}}

\section*{Author List}
\noindent\textbf{Core Contributors}\footnote{\raggedright Email addresses:
\mbox{\href{mailto:noelsun@tencent.com}{\nolinkurl{noelsun@tencent.com}}},
\mbox{\href{mailto:jeremiahye@tencent.com}{\nolinkurl{jeremiahye@tencent.com}}},
\mbox{\href{mailto:zhennanpang@tencent.com}{\nolinkurl{zhennanpang@tencent.com}}},
\mbox{\href{mailto:ethanhsong@tencent.com}{\nolinkurl{ethanhsong@tencent.com}}},
\mbox{\href{mailto:jovanchen@tencent.com}{\nolinkurl{jovanchen@tencent.com}}},
\mbox{\href{mailto:isaacouyang@tencent.com}{\nolinkurl{isaacouyang@tencent.com}}},
\mbox{\href{mailto:csrmikychen@tencent.com}{\nolinkurl{csrmikychen@tencent.com}}},
\mbox{\href{mailto:alyshuang@tencent.com}{\nolinkurl{alyshuang@tencent.com}}},
\mbox{\href{mailto:derekczhou@tencent.com}{\nolinkurl{derekczhou@tencent.com}}},
\mbox{\href{mailto:jonaspan@tencent.com}{\nolinkurl{jonaspan@tencent.com}}},
\mbox{\href{mailto:turingyin@tencent.com}{\nolinkurl{turingyin@tencent.com}}},
\mbox{\href{mailto:jerrickgu@tencent.com}{\nolinkurl{jerrickgu@tencent.com}}},
\mbox{\href{mailto:king@cse.cuhk.edu.hk}{\nolinkurl{king@cse.cuhk.edu.hk}}}.\par}\par
{\raggedright\hyphenpenalty=10000\noindent\novacorecontributors\par}
\medskip
\noindent\textbf{Contributors}\par
{\raggedright\hyphenpenalty=10000\noindent\novacontributors\par}

\section{Implementation Details}
\label{app:impl}

\subsection{Coordination, Runtime Primitives, and Stopping Rules}
\label{app:impl_runtime}

\noindent\textbf{File-lock and atomic-write protocol.}
Across concurrent research agents and machines sharing a storage volume, the
coordination service maintains the hub state
$\mathcal{H}_t=(\mathcal{C}_t,\mathcal{F}_t,\mathcal{G}_t)$ and the economy
ledger without a centralized database. Every state-mutating operation on shared
registries (\texttt{claims.json}, \texttt{findings.json}, \texttt{lineage.json},
and \texttt{ledger.json}) acquires an exclusive lock backed by an atomic lock
directory and a heartbeat-renewed lease with a fixed time-to-live (TTL). Readers
never observe partial writes: each update serializes the new state to a
process-scoped temporary file (\texttt{.tmp.<host>.<pid>.<uuid>}) in the target
directory, flushes the file descriptor via \texttt{fsync}, and commits the
change through an atomic POSIX \texttt{rename} before releasing the lock. The
same compare-and-append discipline governs claim admission (\Cref{sec:sys_parallel})
so that concurrent explorers validate their proposals against the latest
committed claims and findings rather than a stale session-start snapshot.

\noindent\textbf{Research agent identity allocation and dynamic scale-out.}
When a research worker starts---either at run initialization or during mid-run
scale-out (\Cref{sec:sys_parallel})---it acquires the registry lock, allocates
the next monotonically increasing agent identifier $\texttt{w}i$ ($i\in\mathbb{N}_0$),
and persists its immutable role profile $\rho_i$,
initial policy $\pi_{i,0}=\varnothing$, and starting budget $\beta_{i,0}$. Each
subsequent session launched by agent $i$ at round $r$ receives the canonical
session identifier $\texttt{w}i\texttt{\_session\_}r$ and an isolated session
workspace. If a worker process terminates unexpectedly and its heartbeat lease
expires, the recovery routine atomically releases any active claim in
$\mathcal{C}_t$ and any unsettled budget reservation $\ell_q(t)$ held by that
session, archiving the incomplete trace to a quarantine directory without
interrupting active peers.

\noindent\textbf{In-session retry versus session and run termination.}
\sys{} separates non-terminal in-session gate feedback from session-level and
run-level stopping conditions (\Cref{tab:app_stopping_conditions}). In
particular, when an explorer submits a claim that materially duplicates an
active claim or historical finding, the claim review gate does \emph{not}
terminate the session: it returns the conflict diagnosis as tool observation
$o_k$ at zero ledger cost ($\Delta\beta_i=0$), allowing the explorer to revise
its direction or formulate an alternative hypothesis within the same session up
to $K_{\mathrm{claim}}$ retries. Similarly, candidate syntax errors, assertion
failures, or out-of-memory faults during \texttt{execute} return diagnostic
traces to the agent for in-session debugging rather than aborting the session.

\begin{table*}[tb]
\centering
\caption{Summary of in-session retry events, session-level termination statuses,
and swarm/run-level stopping conditions.}
\label{tab:app_stopping_conditions}
\small
\setlength{\tabcolsep}{4pt}
\renewcommand{\arraystretch}{1.12}
\begin{tabular}{@{}>{\raggedright\arraybackslash}p{0.16\linewidth}>{\raggedright\arraybackslash}p{0.20\linewidth}>{\raggedright\arraybackslash}p{0.34\linewidth}>{\raggedright\arraybackslash}p{0.23\linewidth}@{}}
\toprule
Scope & Event or Status & Trigger Condition & System Action and Ledger Impact \\
\midrule
In-session gate (non-terminal)
  & Claim rejected (\texttt{claim\_rejected})
  & Proposed focal intervention duplicates an active claim in $\mathcal{C}_t$ or historical finding in $\mathcal{F}_t$
  & Session continues; returns conflict diagnosis as $o_k$ for in-session retry (up to $K_{\mathrm{claim}}$ retries); $\Delta\beta_i=0, \Delta P=0$ \\
In-session execution (non-terminal)
  & Trial or sanity-check failure
  & Candidate raises runtime error, OOM, $\mathrm{NaN}$/$\mathrm{Inf}$, or fails screening gate
  & Session continues; returns error log/metrics as $o_k$ for autonomous debugging; metered at $c_{\mathrm{tr}}$ if executed \\
\midrule
Session termination ($z_{i,r}$)
  & \texttt{completed}
  & Agent invokes \texttt{stop} (or reaches session evaluation cap) with $\ge 1$ valid authoritative evaluation
  & Publishes best valid candidate as $f_{i,r}\in\mathcal{F}_t$, updates $\mathcal{G}_t$, settles $-(C_q+D_q)$, runs Role Evolution $\mathcal{U}$ \\
Session termination ($z_{i,r}$)
  & \texttt{no-finding}
  & Agent invokes \texttt{stop} with no valid authoritative evaluation, or candidate is filtered by promotion gate (\texttt{no\_improvement}), or aborts after exhausting $K_{\mathrm{claim}}$ claim retries
  & Releases active claim; no node added to $\mathcal{G}_t$; charges $-(C_q+D_q)$ ($0$ if aborted before any execution or fork); runs $\mathcal{U}$ \\
Session termination ($z_{i,r}$)
  & \texttt{failed}
  & Unrecoverable sandbox error, session wall-clock timeout, or protected-file modification (\texttt{policy\_violation})
  & Quarantines workspace trace, releases claim and reservation, charges admitted $-(C_q+D_q)$, runs $\mathcal{U}$ \\
\midrule
Agent continuation
  & Deactivated / Revived
  & Post-settlement $\operatorname{Available}(i)<\underline{C}$ (deactivated); passive lineage credits $I_{i,q}+R_{i,q}$ restore $\beta_i\ge\underline{C}$ (revived)
  & Deactivated agent pauses new session launches while retaining node ownership in $\mathcal{G}_t$; resumes upon revival \\
Global run ($\operatorname{Stop}_p(s)$)
  & Run terminated
  & Target gain reached ($\Delta_s^\star\ge\Delta_p$), evaluation cap reached ($s\ge T_p$), or global budget $B_p$ exhausted (\Cref{eq:optimization_loop})
  & Stops new session admissions, settles remaining in-flight sessions, exports final incumbent $x^\star$ and \sys{} Wiki \\
\bottomrule
\end{tabular}
\end{table*}

\noindent\textbf{Timeouts and transient-fault retry parameters.}
Every tool invocation and candidate execution is governed by explicit wall-clock
bounds. Transient infrastructure faults---specifically LLM API rate limits,
network timeouts, and cluster preemption before job start---are retried
automatically with exponential backoff (up to $3$ attempts, initial backoff
$2\,\mathrm{s}$, multiplier $2.0$, with jitter) without charging the agent
ledger. By contrast, deterministic or candidate-induced failures (compilation
errors, numerical divergence, correctness mismatches, policy violations, and
candidate execution timeouts) are never auto-retried by the harness; they are
recorded immediately and returned to the research agent as experimental
evidence.

\subsection{Open-Ended Optimization Task Protocols}
\label{app:gen_tasks}
\label{app:task_protocols_v2}

For the tasks in
\Cref{sec:benchmark_learning,sec:benchmark_performance,%
sec:benchmark_constrained}, we report the repository and baseline
artifact, editable surface, authoritative evaluator, the budget and validity
components of \Cref{eq:task_contract}, protected assets,
trial-to-evaluation workflow, failure accounting, and sandbox configuration.
For clarity, we decompose $\Omega_p$ into task-specific validity constraints
$C_p$ and protected assets $\mathcal{Z}_p$.
\Cref{tab:app_gen_task_protocols} summarizes the contracts across the three
tasks alongside the task-specific prompt summaries in \Cref{app:prompt_tasks}.

\begin{table*}[tb]
\centering
\caption{Summary of task-specific evaluation contracts and
execution boundaries for the three cross-domain optimization tasks in
\Cref{sec:benchmark_learning,sec:benchmark_performance,sec:benchmark_constrained}.}
\label{tab:app_gen_task_protocols}
\footnotesize
\setlength{\tabcolsep}{3pt}
\renewcommand{\arraystretch}{1.12}
\begin{tabular}{@{}>{\raggedright\arraybackslash}p{0.18\linewidth}>{\raggedright\arraybackslash}p{0.26\linewidth}>{\raggedright\arraybackslash}p{0.26\linewidth}>{\raggedright\arraybackslash}p{0.25\linewidth}@{}}
\toprule
Contract Component & NanoGPT Speedrun Track 3 & Anthropic Performance Take-Home & Circle Packing 26 \\
\midrule
Baseline artifact $x_0$ &
  Prime Intellect pinned 124M \texttt{train\_gpt\_simple.py} (\texttt{modded-nanogpt}); $3{,}290$ steps &
  Anthropic VLIW/SIMD reference kernel in \texttt{perf\_takehome.py}; $147{,}734$ cycles &
  OpenEvolve $n{=}26$ constructor in \texttt{initial\_program.py} \\
Editable surface &
  \texttt{Optimizer} and \texttt{Init \& Optim Hyperparams} sections of \texttt{train\_gpt\_simple.py} &
  \texttt{KernelBuilder.\allowbreak build\_kernel(...)} in \texttt{perf\_takehome.py} &
  \texttt{run\_packing()} in \texttt{initial\_program.py} (plus helper scripts in \texttt{notes/}, \texttt{scripts/}) \\
Protected assets $\mathcal{Z}_p$ &
  Non-editable byte ranges of \texttt{train\_gpt\_simple.py}, data links, seed set \texttt{0xC0FFEE+0..7}, log parser, promotion gate &
  Frozen simulator \texttt{tests/frozen\_problem.py} and test suite \texttt{tests/\allowbreak submission\_tests.py} (byte-verified) &
  \texttt{README.md}, \texttt{task.json}, and trusted geometry verifier (evaluates serialized \texttt{output/packing.json}) \\
Authoritative metric $m_p$ ($\sigma_p$) &
  Optimizer \texttt{train\_steps} ($\downarrow$, $\sigma_p=-1$) &
  Simulated execution \texttt{cycles} ($\downarrow$, $\sigma_p=-1$) &
  Radius sum $\sum_{i=1}^{26} r_i$ ($\uparrow$, $\sigma_p=+1$) \\
Validity constraints $C_p$ &
  8-seed mean final validation loss $<3.27859$; exact 1 fwd/bwd pass per step; \texttt{torch.compile} compatible &
  Exact output agreement with reference kernel on \texttt{(forest\_height=10, rounds=16, batch=256)} &
  Shapes \texttt{(26,2)} and \texttt{(26,)}, finite $r_i\ge 0$, unit-square containment and pairwise non-overlap within $10^{-6}$ \\
Trial vs.\ evaluation &
  \texttt{run\_trial()}: 1 random seed from \texttt{0xC0FFEE+0..7}; \texttt{evaluate\_experiment()}: promotion gate then parallel 7 remaining seeds &
  Single-stage deterministic \texttt{evaluate\_experiment()} against frozen simulator &
  \texttt{run\_trial()} runs fixed-seed constructor and writes \texttt{output/packing.json}; evaluation verifies frozen JSON \\
Compute \& sandbox &
  8 GPUs per seed run (8 distributed ranks) &
  Isolated single-core CPU process, deterministic simulator, no network &
  Isolated CPU sandbox with NumPy/SciPy, fixed seeds, no GPU or network \\
\bottomrule
\end{tabular}
\end{table*}

\subsubsection{NanoGPT Speedrun Track 3}
The task workspace is initialized from Prime Intellect's pinned 124M
\texttt{train\_gpt\_simple.py} baseline for the \texttt{modded-nanogpt} Track~3
benchmark~\citep{keller2026nanogpttrack3}, which requires $3{,}290$ optimizer
steps to reach the target validation loss. Research agents may modify only the
\texttt{Optimizer} and \texttt{Init \& Optim Hyperparams} sections of
\texttt{train\_gpt\_simple.py} (covering optimizer update rules, parameter
initialization, learning-rate schedules, and optimizer hyperparameters) while
keeping the implementation self-contained and \texttt{torch.compile} compatible.
Before every trial and evaluation, the trusted adapter verifies byte-for-byte
hashes of all source regions outside the permitted sections; modifying the model
architecture, batch size, data loader, step definition (strictly one forward and
one backward pass per step), or validation schedule is rejected as a policy
violation.

Because full eight-seed evaluation is compute-intensive, execution follows a
two-stage screening and promotion protocol (\Cref{app:prompt_tasks}):
\begin{enumerate}[leftmargin=1.5em,itemsep=2pt,topsep=2pt]
\item \textbf{Single-seed trial (\texttt{run\_trial}):} The adapter selects one
seed uniformly from the sealed eight-seed set \texttt{0xC0FFEE+0..7}, executes
training on eight GPUs across eight distributed ranks, and
returns the noisy single-seed validation loss and step count.
\item \textbf{Promotion-gated authoritative evaluation (\texttt{evaluate\_experiment}):}
The adapter first checks provenance (the workspace commit must match the tested
probe with no tracked edits, including \texttt{scratchpad/thread.md}) and
applies a promotion gate requiring the candidate's step count to be strictly
below the current published incumbent and its single-seed loss to pass the
screening bar. If the probe passes, the adapter launches the remaining seven
fixed seeds in parallel, aggregates all eight final validation losses
upon completion, and records the common \texttt{train\_steps} as the
authoritative score if and only if the eight-seed mean loss is strictly below
$3.27859$. If the probe fails the promotion gate, zero additional seed runs are
submitted and a public negative record (\texttt{status=no\_improvement}) is
logged with the probe evidence so peers avoid repeating the failed hypothesis.
\end{enumerate}

\begin{figure}[tb]
\centering
\includegraphics[width=0.88\linewidth]{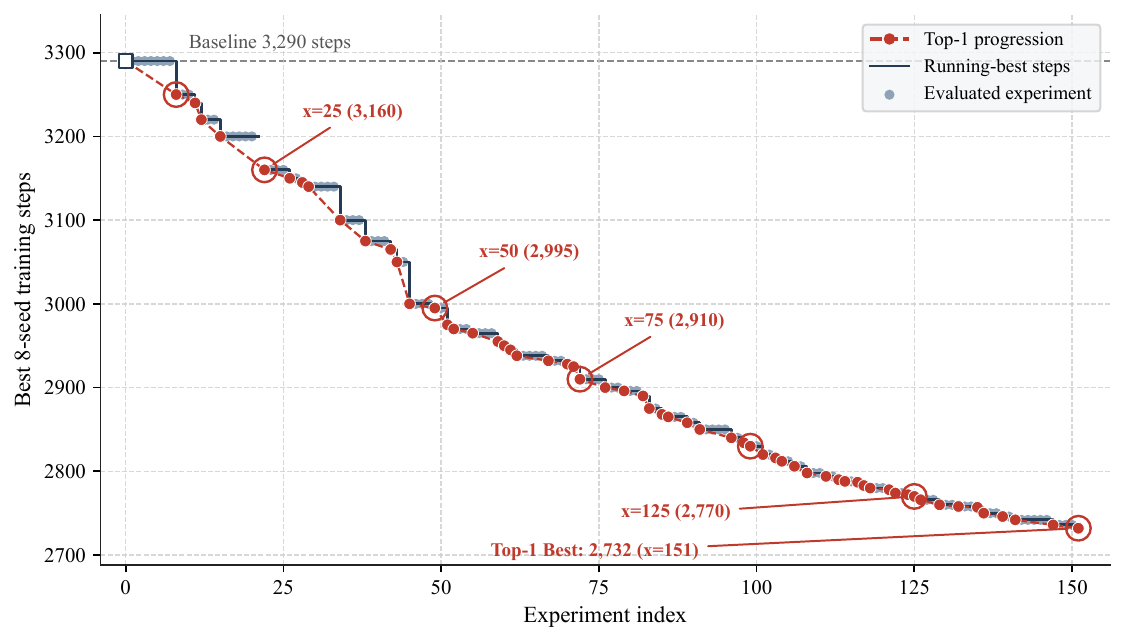}
\Description{Standalone trajectory plot for NanoGPT Speedrun Track 3 showing the
best 8-seed validated training steps across experiment index 0 to 151.}
\caption{Global optimization trajectory on NanoGPT Speedrun Track~3 across
         experiment index $x\in[0,151]$, progressing from the $3{,}290$-step
         baseline to $2{,}770$ steps at $x=125$ and $2{,}732$ steps at $x=151$.}
\label{fig:app_traj_track3}
\end{figure}

\noindent\textbf{Trajectory audit record.}
The archived trajectory in \Cref{fig:app_traj_track3} (and
\Cref{fig:gen_trajectories}a) tracks the cumulative best eight-seed validated
training-step count across experiment index $x\in[0,151]$. Starting
from the $3{,}290$-step baseline at $x=0$, the swarm records $60$ incumbent
reductions (\Cref{tab:app_gen_checkpoints}), reaching $3{,}250$ at $x=8$,
$3{,}160$ at $x=22$ (reported at the $x=25$ checkpoint in
\Cref{tab:gen_track3}), $3{,}000$ at $x=45$, $2{,}995$ at $x=49$ ($x=50$ in
\Cref{tab:gen_track3}), $2{,}910$ at $x=72$ ($x=75$ in \Cref{tab:gen_track3}),
$2{,}830$ at $x=99$ ($x=100$ in \Cref{tab:gen_track3}), $2{,}770$ at $x=125$,
and a final validated best of $2{,}732$ steps at $x=151$.

\subsubsection{Anthropic Original Performance Take-Home}
The submitted artifact is an instruction-generating kernel for the simulated
VLIW/SIMD tree-traversal task~\citep{anthropic2026originalperformance,anthropic2026airesistantevals}.
The public release baseline requires $147{,}734$ cycles. Each forked workspace
contains \texttt{perf\_takehome.py} (which defines
\texttt{KernelBuilder.build\_kernel(...)}), \texttt{problem.py} (a readable copy
of the simulator, instruction set, and reference kernel), and the protected
\texttt{tests/} directory containing \texttt{tests/frozen\_problem.py} and
\texttt{tests/submission\_tests.py} (\Cref{app:prompt_tasks}).

Agents optimize instruction selection, loop scheduling, VLIW bundle packing,
scratchpad memory allocation, and traversal order inside
\texttt{KernelBuilder.build\_kernel}. While an agent may instrument or edit
\texttt{problem.py} during local exploration, authoritative scoring via
\texttt{evaluate\_experiment()} first checks that \texttt{import perf\_takehome}
succeeds and verifies that every file under \texttt{tests/} matches its frozen
cryptographic hash byte-for-byte; any modification to \texttt{tests/} triggers
an immediate \texttt{policy\_violation}. The evaluator then executes the
candidate kernel inside an isolated single-core CPU subprocess against
\texttt{tests/frozen\_problem.py} under the authoritative configuration
\texttt{(forest\_height=10, rounds=16, batch=256)}. Only candidates whose
final state agrees exactly with the reference implementation receive their
deterministic simulated cycle count as $m_p$; runtime exceptions and output
mismatches are logged in separate failure categories without a metric score.

\begin{figure}[tb]
\centering
\includegraphics[width=0.88\linewidth]{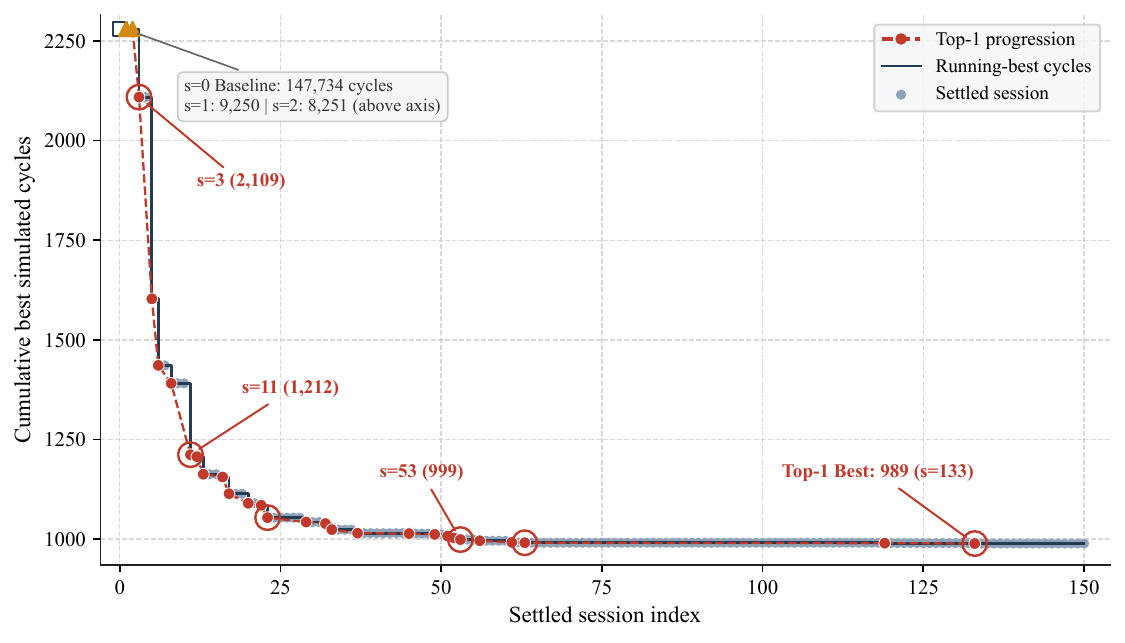}
\Description{Standalone trajectory plot for Anthropic Original Performance
Take-Home showing cumulative best simulated cycles across 150 settled sessions.}
\caption{Global optimization trajectory on the Anthropic Original Performance
         Take-Home task across $150$ settled sessions. Early sessions ($s=0$ at
         $147{,}734$ cycles, $s=1$ at $9{,}250$, and $s=2$ at $8{,}251$) are
         marked along the upper axis boundary.}
\label{fig:app_traj_perf}
\end{figure}

\noindent\textbf{Trajectory audit record.}
The archived trajectory in \Cref{fig:app_traj_perf} (and
\Cref{fig:gen_trajectories}b) orders all settled sessions across workers by
settlement timestamp (\texttt{settled\_at}, with \texttt{session\_id} breaking
ties); sessions that produce no valid score or terminate with an execution error
are retained on the horizontal axis and carry forward the cumulative minimum
cycle count. Across the full export of $178$ settled sessions ($106$ scored,
$53$ no-result, and $19$ execution errors, with zero unsettled sessions), the
first $150$ settled sessions contain $23$ incumbent-improving updates
(\Cref{tab:app_gen_checkpoints}): rapid structural reductions in sessions $1$--$3$
($147{,}734 \to 9{,}250 \to 8{,}251 \to 2{,}109$ cycles), steady VLIW scheduling
and scratchpad layout gains through session~$37$ ($1{,}015$ cycles), a
breakthrough below $1{,}000$ cycles at session~$53$ ($999$ cycles), and
late-stage refinements at sessions $56$ ($996$), $61$ ($992$), $63$ ($991$),
$119$ ($990$), and $133$ ($989$ cycles).

\subsubsection{Circle Packing 26}
In Circle Packing~26~\citep{sharma2025openevolve,qu2026coral}, the research
agent edits \texttt{initial\_program.py}, whose \texttt{run\_packing()}
constructor must return a pair \texttt{(centers, radii)} of NumPy arrays with
shapes \texttt{(26, 2)} and \texttt{(26,)} representing $26$ variable-radius
circles inside the unit square $[0,1]^2$ (\Cref{app:prompt_tasks}). The
execution sandbox provides CPU-only access with NumPy and SciPy and disables GPU
devices and external network access.

To prevent candidate code from tampering with scoring or reporting an unverified
objective, trial execution and authoritative scoring are strictly decoupled
through coordinate serialization:
\begin{enumerate}[leftmargin=1.5em,itemsep=2pt,topsep=2pt]
\item \textbf{Deterministic trial (\texttt{run\_trial}):} The harness executes
\texttt{run\_packing()} under fixed Python and NumPy random seeds within a
bounded CPU runtime cap, extracts only the numeric arrays \texttt{(centers,
radii)}, serializes them to \texttt{output/packing.json}, and runs the geometry
checker.
\item \textbf{Authoritative verification (\texttt{evaluate\_experiment}):} The
evaluator never imports candidate code and never trusts a candidate-reported
radius sum. Instead, it loads the frozen \texttt{output/packing.json} from the
latest successful trial and verifies: (i) exact array dimensions \texttt{(26, 2)}
and \texttt{(26,)}; (ii) finite, non-negative radii ($r_i\ge 0$, no
\texttt{NaN}/\texttt{Inf}); (iii) unit-square boundary containment
$x_i - r_i \ge -\tau$, $x_i + r_i \le 1 + \tau$, $y_i - r_i \ge -\tau$, and
$y_i + r_i \le 1 + \tau$; and (iv) pairwise non-overlap
$\|c_i - c_j\|_2 \ge r_i + r_j - \tau$ for all $1\le i < j \le 26$, using the
standard OpenEvolve tolerance $\tau = 10^{-6}$. Only feasible
configurations receive the authoritative score $m_p = \sum_{i=1}^{26} r_i$.
\end{enumerate}

\begin{figure}[tb]
\centering
\includegraphics[width=0.88\linewidth]{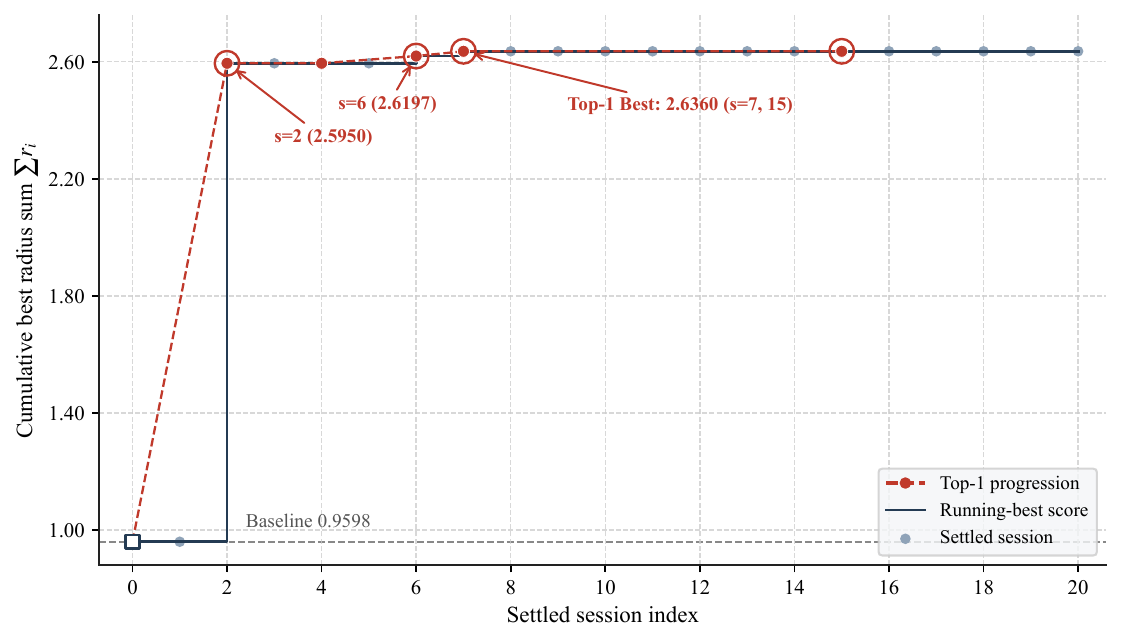}
\Description{Standalone trajectory plot for Circle Packing 26 showing cumulative
best radius sum across settled sessions 0 to 20.}
\caption{Global optimization trajectory on Circle Packing ($n{=}26$) across
         settled sessions $0$--$20$, showing the progression from the $0.9598$
         baseline to $2.5950$ at session~$2$, $2.6197$ at session~$6$, and
         $2.6360$ at sessions $7$ and $15$.}
\label{fig:app_traj_cp26}
\end{figure}

\noindent\textbf{Trajectory audit record.}
The archived trajectory in \Cref{fig:app_traj_cp26} (and
\Cref{fig:gen_trajectories}c) runs eight concurrent workers and orders settled
sessions by \texttt{settled\_at} (\texttt{session\_id} breaking ties), with
session~$0$ recording the initial seed constructor
($\sum_i r_i = 0.9597642169962064$). Across the first $20$ settled sessions
(\Cref{tab:app_gen_checkpoints}), five incumbent updates occur: session~$2$
raises the radius sum to $2.5950215421564700$, session~$4$ refines it to
$2.5950443624895994$, session~$6$ advances to $2.6197475951617957$, session~$7$
reaches $2.6359830849175627$ (rounding to $2.6360$ at four decimal places), and
session~$15$ records a final high-precision refinement to
$2.6359830849176060$ that persists through the end of the run ($149$ settled
sessions in total).

\begin{table*}[tb]
\centering
\caption{Key checkpoints along the optimization trajectories for NanoGPT
Speedrun Track~3 ($\downarrow$, $x\in[0,151]$),
Anthropic Original Performance Take-Home ($\downarrow$, $s\in[0,150]$), and
Circle Packing~26 ($\uparrow$, $s\in[0,20]$). Full series are archived under
\texttt{data/generalization/}.}
\label{tab:app_gen_checkpoints}
\scriptsize
\setlength{\tabcolsep}{2.5pt}
\renewcommand{\arraystretch}{1.06}
\begin{tabular}{@{}rrrrp{0.02\linewidth}rrrrp{0.02\linewidth}rrl@{}}
\toprule
\multicolumn{4}{c}{NanoGPT Speedrun Track 3 ($\downarrow$)} & &
\multicolumn{4}{c}{Anthropic Performance Take-Home ($\downarrow$)} & &
\multicolumn{3}{c}{Circle Packing 26 ($\uparrow$)} \\
\cmidrule(r){1-4}\cmidrule(lr){6-9}\cmidrule(l){11-13}
Index $x$ & Steps & Index $x$ & Steps & & Session $s$ & Cycles & Session $s$ & Cycles & & Session $s$ & Best $\sum_i r_i$ (full precision) & Rounded \\
\midrule
0 (Base) & $3{,}290$ & 72  & $2{,}910$ & & 0 (Base) & $147{,}734$ & 32  & $1{,}039$ & & 0 (Base) & $0.9597642169962064$ & $0.9598$ \\
8        & $3{,}250$ & 76  & $2{,}900$ & & 1        & $9{,}250$   & 33  & $1{,}024$ & & 2        & $2.5950215421564700$ & $2.5950$ \\
11       & $3{,}240$ & 83  & $2{,}875$ & & 2        & $8{,}251$   & 37  & $1{,}015$ & & 4        & $2.5950443624895994$ & $2.5950$ \\
12       & $3{,}220$ & 86  & $2{,}865$ & & 3        & $2{,}109$   & 45  & $1{,}014$ & & 6        & $2.6197475951617957$ & $2.6197$ \\
15       & $3{,}200$ & 91  & $2{,}850$ & & 5        & $1{,}603$   & 49  & $1{,}012$ & & 7        & $2.6359830849175627$ & $2.6360$ \\
22       & $3{,}160$ & 96  & $2{,}840$ & & 6        & $1{,}436$   & 51  & $1{,}008$ & & 15       & $2.6359830849176060$ & $2.6360$ \\
26       & $3{,}150$ & 99  & $2{,}830$ & & 8        & $1{,}391$   & 52  & $1{,}003$ & & 20       & $2.6359830849176060$ & $2.6360$ \\
29       & $3{,}140$ & 101 & $2{,}820$ & & 11       & $1{,}212$   & 53  & $999$     & &          &                      &          \\
34       & $3{,}100$ & 104 & $2{,}812$ & & 12       & $1{,}207$   & 56  & $996$     & &          &                      &          \\
38       & $3{,}075$ & 108 & $2{,}798$ & & 13       & $1{,}163$   & 61  & $992$     & &          &                      &          \\
43       & $3{,}050$ & 113 & $2{,}790$ & & 16       & $1{,}156$   & 63  & $991$     & &          &                      &          \\
45       & $3{,}000$ & 118 & $2{,}780$ & & 17       & $1{,}114$   & 119 & $990$     & &          &                      &          \\
49       & $2{,}995$ & 122 & $2{,}774$ & & 20       & $1{,}090$   & 133 & $989$     & &          &                      &          \\
52       & $2{,}970$ & 125 & $2{,}770$ & & 22       & $1{,}085$   & 150 & $989$     & &          &                      &          \\
60       & $2{,}950$ & 129 & $2{,}760$ & & 23       & $1{,}054$   &     &           & &          &                      &          \\
62       & $2{,}938$ & 136 & $2{,}750$ & & 29       & $1{,}043$   &     &           & &          &                      &          \\
67       & $2{,}932$ & 141 & $2{,}742$ & &          &             &     &           & &          &                      &          \\
70       & $2{,}928$ & 147 & $2{,}736$ & &          &             &     &           & &          &                      &          \\
71       & $2{,}925$ & 151 & $2{,}732$ & &          &             &     &           & &          &                      &          \\
\bottomrule
\end{tabular}
\end{table*}

\subsection{Knowledge Layer Evaluation Records}
\label{app:knowledge_evaluation}

The trajectories in \Cref{sec:abl_knowledge} use three archived experiment
exports. Numeric plot data and source-file hashes are included under
\texttt{data/knowledge\_layer/}; worker identifiers, candidate code, and
private runtime paths are omitted from these derived files. The comparisons
retain their original counting conventions rather than treating sessions as
interchangeable units of compute.
Each On/Off condition has one run, so neither statistical significance nor
run-to-run variability is established. The comparisons do not separately
isolate Wiki compilation, retrieval, or the human-facing Reflector. Likewise,
the final-round stage markers are not a sequential ablation of Leads and
Suggestions.

\paragraph{Kernel.}
A session is effective if it contains at least one successful formal evaluation
that passes correctness checking. Its score is the minimum valid cycle count,
and sessions are ordered by the last logged formal-evaluation timestamp before
taking the cumulative minimum. The With Knowledge Layer export contains 285
attempts: 246 successful evaluations and 39 execution errors, spanning 202
evaluated sessions, of which 200 have valid results. The control contains 346
attempts: 277 successes and 69 execution errors, spanning 201 evaluated
sessions, of which 200 are effective. Sessions with no valid result are absent
from the curve, but their attempts remain in these totals. Thus the curve
omits sessions with no valid result, and is not an average over all completed
sessions. Both conditions use
\texttt{hy4-preview} and eight workers.

The case audit distinguishes consultation before evaluation from explanation
after a result is known. The port-offloading example in the main text has
pre-evaluation research evidence. By contrast, the recovered requests for the
1004-to-993 and 978-to-976 cases already mention the improved local result;
they support interpretation and boundary checking, not demonstrated idea
origination.

\paragraph{TAAC preliminary round.}
Each session contributes one formally published, successful, finite full-result
AUC, ordered by publication time. The first 100 session identities, scores,
and commits agree across both conditions. The inherited best is
$0.8536864843232447$; at session 130, the enabled and control bests are
$0.8543264894784653$ and $0.8538496356078190$. Their difference is
$0.0004768538706463$ ($0.0558475\%$ relative). All reported deltas are
computed at full precision and then rounded independently.
\Cref{tab:app_knowledge_checkpoints} gives intermediate checkpoints. The
control export continues to session 150 without improving on its session-130
best, but this unmatched tail is excluded from the On/Off comparison.

\begin{table}[tb]
\centering
\caption{TAAC preliminary-round knowledge comparison at aligned checkpoints.
The absolute difference is computed before rounding.}
\label{tab:app_knowledge_checkpoints}
\small
\begin{tabular}{@{}rccc@{}}
\toprule
Effective sessions & Without Knowledge Layer & With Knowledge Layer & Difference \\
\midrule
100 & 0.853686 & 0.853686 & 0.000000 \\
110 & 0.853686 & 0.853934 & 0.000248 \\
120 & 0.853850 & 0.854100 & 0.000250 \\
130 & 0.853850 & 0.854326 & 0.000477 \\
\bottomrule
\end{tabular}
\end{table}

\paragraph{TAAC final round.}
Following the unified 150-evaluation horizon in \Cref{sec:comp_final}, panel~(c)
of \Cref{fig:abl_knowledge_trajectories} tracks the cumulative best AUC across
the first 150 published effective sessions through November 17, 2026 (with the
inherited baseline shown at zero and ten post-peak sessions omitted). Because
each of the 150 published candidates corresponds to a distinct session, the
horizontal axis aligns one-to-one with candidate evaluation indices in
\Cref{sec:comp_final}. First observed Lead use occurs at effective session~34
and the first confirmed Suggestion read occurs at effective session~66, with
cumulative best AUCs of $0.8278535189336642$ and $0.8283953823630108$,
respectively. These anchors mark observed tool-use events rather than exact
deployment boundaries, and parallel sessions can cross either marker. The peak
AUC, $0.8308945925167432$ (\texttt{w2\_session\_033}), is reached at session~150
on November 17. The October 21 archive supplies the tool-use markers and the
evaluated commits for the final-round case study in \Cref{sec:abl_knowledge}.

\section{Agent Protocol and MCP Tool Inventory}
\label{app:prompts}

Rather than reproducing the full raw Jinja prompt templates verbatim, this
appendix summarizes the server-mediated MCP tool interface
(\Cref{tab:app_mcp_tools}), the division between non-binding session guidance
and server-enforced boundaries, and the task-specific contract supplements for
the three cross-domain benchmarks in \Cref{app:gen_tasks}.

\subsection{Server-Mediated MCP Tool Inventory}
\label{app:mcp_tools}

\Cref{sec:sys_loop} introduces the conceptual action space $\mathcal{A}$
(\texttt{inspect}, \texttt{claim}, \texttt{fork}, \texttt{combine},
\texttt{edit}, \texttt{execute}, \texttt{evaluate}, and \texttt{stop}) and
distinguishes two fixed research-agent types. Explorers register distinct ideas
through \texttt{claim}; integrators use \texttt{combine} to merge previously
validated findings without proposing or claiming new ideas. Both types have
access to shared research operations and native sandboxed file-editing and
shell tools. \Cref{tab:app_mcp_tools} summarizes the tool interface, with
\texttt{claim} available to explorers and \texttt{combine} to integrators.
Adopted findings retain their multi-parent lineage in $\mathcal{G}_t$.

\begin{table*}[tb]
\centering
\caption{Mapping from conceptual research operations (\Cref{sec:sys_loop}) to
         concrete server-mediated MCP tools exposed to research workers.}
\label{tab:app_mcp_tools}
\footnotesize
\setlength{\tabcolsep}{4pt}
\renewcommand{\arraystretch}{1.12}
\begin{tabular}{@{}>{\raggedright\arraybackslash}p{0.14\linewidth}>{\raggedright\arraybackslash}p{0.29\linewidth}>{\raggedright\arraybackslash}p{0.52\linewidth}@{}}
\toprule
Conceptual Op & MCP Tool(s) & Server-Mediated Function and Provenance Semantics \\
\midrule
\texttt{inspect}
  & \texttt{getEnv()}, \texttt{getdirection(id)}
  & Reads the compact dynamic hub view (baseline, incumbent, per-direction bests, direct-fork counts, active claims) and on-demand direction summaries without exposing raw peer workspaces. \\
\texttt{fork}
  & \texttt{fork\_experiment(source)}
  & Initializes a private linked Git worktree from the task baseline or any same-task published finding commit. For explorers, the fork base may change before a claim binds; afterward it is frozen. \\
\texttt{claim}
  & \texttt{claim\_idea(...)}
  & Submits a structured research proposal (\texttt{method}, \texttt{category}, \texttt{relevance}, \texttt{summary}, \texttt{intuition}, \texttt{source}). An independent review agent checks direction routing, atomicity, and duplication atomically against active claims and historical findings before binding the session claim. \\
\texttt{combine}
  & \texttt{merge\_experiment(source)}, \texttt{finalize\_merge\_\allowbreak experiment(id)}, \texttt{abort\_merge\_\allowbreak experiment(id)}
  & Merges another session's selected best finding commit into the clean private branch. Clean merges commit immediately; conflicts pause with a read-only peer source view until the worker resolves editable files and finalizes or aborts. Adopted parents are recorded automatically in $\mathcal{G}_t$. \\
\texttt{execute}
  & \texttt{run\_trial()}
  & Runs the task-configured screening or local trial in an isolated server-controlled environment (when supported by the task), returning diagnostics and artifacts. Metered at $c_{\mathrm{tr}}$. \\
\texttt{evaluate}
  & \texttt{evaluate\_experiment(\allowbreak adopted\_sources, notes)}
  & Verifies protected-path integrity, commits the exact candidate, runs authoritative server-side evaluation, appends to the immutable evaluation log, and promotes the commit to the session's canonical public finding strictly on improvement. Metered at $c_{\mathrm{ev}}$. \\
Shared insight
  & \texttt{update\_finding(...)}
  & Optionally publishes a concise ($\le 150$-word) cross-direction transferable insight with explicit applicability conditions (\texttt{reuse\_scope}) and optional peer routing; metric-only tuning notes remain in local evaluation logs. \\
Knowledge access
  & \texttt{kl\_search(...)}, \texttt{kl\_read(...)}, \texttt{kl\_resolve(...)}
  & Queries the agent-facing LLM Wiki and persistent Lead pool via hybrid keyword/vector retrieval, reads targeted evidence windows, and resolves versioned source references (\Cref{sec:knowledge_access}). \\
Deep Research
  & \texttt{request\_leads(...)}, \texttt{kl\_suggest(...)}
  & Launches on-demand investigation through the Deep Research Harness, returning source-grounded Leads or task-focused Suggestions after harness verification (\Cref{sec:knowledge_research}). \\
\bottomrule
\end{tabular}
\end{table*}

\subsection{Soft Session Guidance vs.\ Server-Enforced Boundaries}
\label{app:session_guidance}

The generic session prompt separates \emph{non-binding research guidance} from
\emph{hard server-enforced invariants}:
\begin{itemize}[leftmargin=1.5em,itemsep=2pt,topsep=2pt]
\item \textbf{Non-binding research guidance.} Research agents are advised to
      inspect the shared environment (\texttt{getEnv}) and read the forked
      candidate code. Explorers formulate one attributable causal intervention
      with 2--5 informative variants or ablations before formalizing a claim;
      integrators select previously validated ideas to combine. Both types
      sanity-check that edits are wired into the active execution path before
      invoking billed evaluation, iterate on positive and negative evidence,
      and stop cleanly once further work is unlikely to help.
      The prompt does not lock tool order via a host state machine; agents
      adapt their sequence to intermediate diagnostics.
\item \textbf{Hard server-enforced boundaries.} The coordination server
      enforces workspace isolation, byte-level protected-path verification
      (rejecting unauthorized writes as \texttt{policy\_violation}), atomic
      duplicate-claim review, framework-owned Git provenance (preventing direct
      history rewriting), budget admission checks, and authoritative scoring
      decoupled from candidate code.
\end{itemize}

\subsection{Task-Specific Prompt Supplements}
\label{app:prompt_tasks}

Each benchmark appends a concise task-specific supplement defining the
objective, editable surface, trial-versus-evaluation semantics, and integrity
rules:
\begin{itemize}[leftmargin=1.5em,itemsep=2pt,topsep=2pt]
\item \textbf{NanoGPT Speedrun Track~3.} Minimize optimizer
      \texttt{train\_steps} subject to eight-seed mean validation loss
      $<3.27859$ over fixed seeds \texttt{0xC0FFEE+0..7} (baseline $3{,}290$
      steps; strictly one forward/backward pass per step). Edits are restricted
      to the \texttt{Optimizer} and \texttt{Init \& Optim Hyperparams} regions
      of \texttt{train\_gpt\_simple.py}; all other bytes are hash-verified.
      \texttt{run\_trial()} runs one adapter-selected seed on eight
      GPUs, and \texttt{evaluate\_experiment()} applies a server-owned
      promotion gate before launching the remaining seven seeds in parallel.
\item \textbf{Anthropic Original Performance Take-Home.} Minimize simulated
      VLIW/SIMD execution \texttt{cycles} on
      \texttt{(forest\_height=10, rounds=16, batch=256)} (baseline $147{,}734$
      cycles) subject to exact output agreement with the reference kernel.
      Workers optimize \texttt{KernelBuilder.build\_kernel} in
      \texttt{perf\_takehome.py}; \texttt{tests/} (containing the frozen
      simulator and submission tests) is byte-verified before every
      \texttt{evaluate\_experiment()} call, with no separate screening stage.
\item \textbf{Circle Packing~26.} Maximize $\sum_{i=1}^{26} r_i$ for 26
      non-overlapping circles in $[0,1]^2$ by editing \texttt{run\_packing()}
      in \texttt{initial\_program.py} (CPU-only NumPy/SciPy sandbox, no GPU or
      network). \texttt{run\_trial()} runs the constructor under fixed seeds
      and serializes only \texttt{(centers, radii)} to
      \texttt{output/packing.json}; \texttt{evaluate\_experiment()} verifies
      array shapes, finite non-negative radii, containment, and pairwise
      non-overlap within tolerance $\tau=10^{-6}$ directly from the frozen JSON
      without importing candidate code.
\end{itemize}

\section{Agent Economy Mechanism Details}
\label{app:economy}

This appendix specifies the accounting mechanism summarized in
\Cref{sec:sys_evolution}. It provides the execution costs, inheritance credits,
incumbent-improvement rewards, reservation rules, and lifecycle conditions
underlying \Cref{eq:budget_update_v3}, followed by the ledger conservation
identity. \Cref{alg:system_evolution_v6} gives the event-ordered implementation.

\subsection{Action and Event Tariff Schedule}
\label{app:economy_pricing}

The coordination service meters only actions that consume execution-layer
compute (\texttt{execute} for trials and \texttt{evaluate} for authoritative
evaluations), together with a one-time inheritance fee when forking from a
non-baseline finding. Workspace inspection, coordination, and post-session
consolidation operations are free on the agent ledger so that reasoning and
policy updates are not truncated by balance limits.
For a terminal session $q$, let $n_q^{\mathrm{tr}}$ and
$n_q^{\mathrm{ev}}$ denote the numbers of admitted trial and evaluation
executions, and let $c_{\mathrm{tr}}$ and $c_{\mathrm{ev}}$ denote their
respective unit costs. Its direct execution cost is
\begin{equation}
 C_q=n_q^{\mathrm{tr}}c_{\mathrm{tr}}+n_q^{\mathrm{ev}}c_{\mathrm{ev}}.
\label{eq:session_cost_v3}
\end{equation}
Each admitted billable action also enters a persistent global reward pot at
admission time:
\begin{equation}
 P^{+}=P^{-}+c(a),\qquad
 c(a)=
 \begin{cases}
  c_{\mathrm{tr}}, & a=\mathrm{trial},\\
  c_{\mathrm{ev}}, & a=\mathrm{evaluation}.
 \end{cases}
\label{eq:pot_accumulation_v3}
\end{equation}
The pot therefore reflects admitted work from all in-flight sessions, while
the corresponding cost $C_q$ is charged exactly once when session $q$
terminates, including when it produces no valid finding.

If session $q$ forks from a non-baseline finding $u_q$, it incurs the fixed
inheritance fee $D_q=D$; for the baseline, $D_q=0$.

\Cref{tab:app_economy_tariff} summarizes the ledger impact of each operation and
lifecycle event.

\begin{table}[tb]
\centering
\caption{Action and event tariff schedule in the agent economy.
Non-billable actions incur zero ledger cost; billable actions enter the global
reward pot $P$ upon atomic admission and are charged to the executing research
agent at terminal settlement.}
\label{tab:app_economy_tariff}
\small
\renewcommand{\arraystretch}{1.12}
\begin{tabular}{@{}>{\raggedright\arraybackslash}p{0.25\linewidth}>{\raggedright\arraybackslash}p{0.23\linewidth}>{\raggedright\arraybackslash}p{0.18\linewidth}>{\raggedright\arraybackslash}p{0.25\linewidth}@{}}
\toprule
Operation or Event & Admission / Trigger Rule & Executing Agent $\Delta\beta_{i_q}$ & Global Pot $\Delta P$ and Attribution \\
\midrule
Workspace, coordination, and post-session ops (\texttt{inspect}, \texttt{claim}, \texttt{fork}/\texttt{combine} selection, \texttt{edit}, \texttt{stop}, Memory consolidation, Role Evolution $\mathcal{U}$)
  & Session active and action in $\mathcal{A}_{i,r,k}$
  & $0$
  & $\Delta P = 0$; no lineage transfer \\
Trial execution ($a=\mathrm{trial}$)
  & Projected commitment (\Cref{eq:app_projected_commitment}) $\le\beta_i$
  & Charged $-c_{\mathrm{tr}}$ at settlement
  & $\Delta P = +c_{\mathrm{tr}}$ at admission; $n_q^{\mathrm{tr}}\gets n_q^{\mathrm{tr}}+1$ \\
Authoritative evaluation ($a=\mathrm{evaluation}$)
  & Projected commitment (\Cref{eq:app_projected_commitment}) $\le\beta_i$
  & Charged $-c_{\mathrm{ev}}$ at settlement
  & $\Delta P = +c_{\mathrm{ev}}$ at admission; $n_q^{\mathrm{ev}}\gets n_q^{\mathrm{ev}}+1$ \\
Incumbent refresh ($\operatorname{Improve}_p(v_e,v_e^\star)=1$)
  & Triggered atomically upon valid evaluation $e$
  & Receives $R_{v_e\mid v_e}^{(\mathrm{best})}$ (plus any owned ancestor shares)
  & $E_e=\gamma P_e^-$ distributed to $\mathcal{L}(v_e)$ via \Cref{eq:best_reward_v3}; gas $G_e=(1-\gamma)P_e^-$ removed; $P\gets 0$ \\
Terminal settlement of session $q$
  & Session terminates with status $z_{i,r}$
  & $-(C_q+D_q)$ ($0$ if aborted before execution/fork)
  & $\Delta P = 0$; if $D_q>0$, $D_q$ distributed to $\mathcal{L}(u_q)$ via \Cref{eq:inheritance_reward_v3}; reservation released \\
\bottomrule
\end{tabular}
\end{table}

\subsection{Reservation Locking and Credit Attribution}
\label{app:economy_attribution}

\noindent\textbf{Reservation locking and projected commitment.}
Let $\underline{C}$ be the minimum session reservation, which locks capacity
without charging the agent in advance. Each research agent $i$ executes
sessions sequentially across rounds
$r=1,2,\dots$ (\Cref{alg:agent_loop_v3}). Let $\mathcal{Q}_i(t)$ denote the set
of unsettled sessions held by agent $i$ at time $t$ (under normal sequential
execution, $|\mathcal{Q}_i(t)|\le 1$, and the reservation lock prevents
re-entrant session launches before settlement). For any unsettled session
$q\in\mathcal{Q}_i(t)$ with admitted execution cost $C_q(t)$ to date, the locked
liability is $\ell_q(t)=\max\bigl(\underline{C},\,C_q(t)+D_q\bigr)$. The
admission predicates in \Cref{alg:system_evolution_v6} are defined as
\begin{equation}
\begin{aligned}
 \operatorname{Available}(i)
 &=\beta_i(t)-\sum_{q\in\mathcal{Q}_i(t)}\ell_q(t), \\
 \operatorname{ProjectedCommitment}(i,q,a)
 &=\sum_{q'\in\mathcal{Q}_i(t)\setminus\{q\}}\ell_{q'}(t)
  +\max\bigl(\underline{C},\,C_q(t)+c(a)+D_q\bigr).
\end{aligned}
\label{eq:app_projected_commitment}
\end{equation}
Because every billable action requires
$\operatorname{ProjectedCommitment}(i,q,a)\le\beta_i(t)$ before execution and
the terminal charge $C_q+D_q$ never exceeds $\ell_q(t_{\mathrm{end}})$,
terminal settlement strictly preserves non-negative balances ($\beta_i^{+}\ge 0$).

\noindent\textbf{Eligible owned closure and multi-parent attribution.}
Every non-baseline public finding $u\in V_t\setminus\{v_0\}$ is permanently
owned by the research agent that produced it ($\operatorname{owner}(u)=i_q$),
whereas the root baseline $v_0$ has no owner. Given a maximum ancestry horizon
$L_{\max}\ge 1$, the set of eligible, owned nodes in the lineage closure of $v$
is
\begin{equation}
 \mathcal{L}(v)
 =\bigl\{\,u\in V_t\setminus\{v_0\}\;\big|\;0\le d_v(u)\le L_{\max}\,\bigr\},
\label{eq:app_lineage_closure}
\end{equation}
where $d_v(u)$ is the minimum directed parent-edge distance from $v$ to $u$ in
$\mathcal{G}_t$ (with $d_v(v)=0$).

The inheritance fee $D_q$ is distributed over eligible, owned nodes in
$\mathcal{L}(u_q)$ using normalized exponential distance decay:
\begin{equation}
 \alpha_{u\mid u_q}^{(\mathrm{inh})}
 =
 \frac{\lambda_{\mathrm{inh}}^{d_{u_q}(u)}}
 {\sum_{j\in\mathcal{L}(u_q)}\lambda_{\mathrm{inh}}^{d_{u_q}(j)}},
 \qquad
 I_{u\mid u_q}=D_q\alpha_{u\mid u_q}^{(\mathrm{inh})},
\label{eq:inheritance_reward_v3}
\end{equation}
where $\lambda_{\mathrm{inh}}\in(0,1]$ is the decay coefficient. Normalization
gives $\sum_{u\in\mathcal{L}(u_q)}I_{u\mid u_q}=D_q$. The directly inherited
node receives no less than any ancestor; when $\lambda_{\mathrm{inh}}<1$,
earlier ancestors receive progressively smaller shares while retaining credit
for foundational contributions. Node-level shares are credited to their
owning research agents.

For an
integrator session that forks from a primary workspace source $u_q$ and adopts
mechanisms from additional direct parents, the terminal inheritance fee $D_q$
is charged once and distributed over $\mathcal{L}(u_q)$; once published as a
valid finding $v_q$, all adopted direct parents are connected in $\mathcal{G}_t$
and belong to $\mathcal{L}(v_q)$ for future best-improvement rewards and
downstream inheritance credits. When agent $i$ forks from a lineage containing
nodes it owns, it pays $D_q$ and receives back its owned share $I_{i,q}$, for a
net outlay of $D_q-I_{i,q}\ge 0$.

\noindent\textbf{Best-improvement reward and gas.}
When an authoritative evaluation produces a valid finding $v$, the server
compares it with the incumbent $v^\star$ immediately before that evaluation:
\begin{equation}
  \operatorname{Improve}_p(v,v^\star)
  =
  \mathbb{I}\!\left[
  \sigma_p
  \bigl(
  m_p\bigl(x(v)\bigr)-m_p\bigl(x(v^\star)\bigr)
  \bigr)>\epsilon_p
  \right]
\label{eq:improve_v3}
\end{equation}
where $m_p$ is the evaluation metric for task $p$, $x(v)$ is the experimental
state of node $v$, $\sigma_p\in\{+1,-1\}$ indicates the optimization direction
($+1$ when larger values are better), and $\epsilon_p$ is the minimum
improvement threshold.

If $\operatorname{Improve}_p(v_e,v_e^\star)$ is false, the incumbent and pot
remain unchanged. Otherwise, the server atomically replaces the incumbent and
allocates
\begin{equation}
 E_e=\gamma P_e^{-}
\label{eq:best_pool_v3}
\end{equation}
as the best-improvement reward pool, where $P_e^{-}$ is the pot immediately
before evaluation event $e$ and $\gamma\in[0,1]$ is the reward ratio. The pool is
distributed over the lineage closure of the new best $v_e$ with normalized
weights:
\begin{equation}
 \alpha_{u\mid v_e}^{(\mathrm{best})}
 =
 \frac{\lambda_{\mathrm{best}}^{d_{v_e}(u)}}
 {\sum_{j\in\mathcal{L}(v_e)}\lambda_{\mathrm{best}}^{d_{v_e}(j)}},
 \qquad
 R_{u\mid v_e}^{(\mathrm{best})}
 =E_e\alpha_{u\mid v_e}^{(\mathrm{best})}.
\label{eq:best_reward_v3}
\end{equation}
Here, $\lambda_{\mathrm{best}}\in(0,1]$ is the corresponding decay coefficient.
Normalization ensures
\begin{equation}
 \sum_{u\in\mathcal{L}(v_e)}R_{u\mid v_e}^{(\mathrm{best})}=E_e.
\label{eq:best_reward_conservation_v3}
\end{equation}
The same atomic event clears the pot. We define the portion not assigned to
the reward pool as the accounting residual, or gas:
\begin{equation}
 G_e=P_e^{-}-E_e=P_e^{-}(1-\gamma).
\label{eq:gas_v3}
\end{equation}
Gas is derived from the cleared pot rather than maintained as a separate
runtime balance. Because pot updates and best refreshes are serialized, the
first qualifying evaluation receives the reward accumulated since the previous
refresh, including costs admitted by concurrent sessions.

Rewards scale with the admitted execution charges accumulated since the
previous incumbent refresh rather than with the raw metric gain $\Delta m_p$.
If a single session produces multiple incumbent-improving
evaluations, each qualifying evaluation $e$ immediately distributes and clears
the current pot (attributing $v_e$ at $d_{v_e}(v_e)=0$ to the executing agent
$i_q$ and resolving $d_{v_e}(u)\ge 1$ along the session's inherited lineage).
At session finalization, only the session's best valid candidate is published
as its canonical finding node in $\mathcal{G}_t$, while evaluation-time reward
distributions remain final.

The budget update in \Cref{eq:budget_update_v3} summarizes ledger entries
attributable to a session, not their wall-clock order. Action costs enter the
pot when admitted, best-improvement rewards are issued at evaluation time, and
execution cost and inheritance are charged at terminal settlement.
\Cref{alg:system_evolution_v6} specifies this ordering.

\begin{algorithm}[tb]
\caption{Event-Ordered Budget-Mediated Swarm Evolution}
\label{alg:system_evolution_v6}
\begin{algorithmic}[1]
\Require task $p$; derivation DAG $\mathcal{G}$; balances $\{\beta_i\}$;
reward pot $P$; minimum reservation $\underline{C}$
\Require action costs $c_{\mathrm{tr}},c_{\mathrm{ev}}$; inheritance fee $D$;
reward ratio $\gamma$; lineage-decay coefficients
\Ensure updated balances, reward pot, incumbent, and session ledger
\Statex \textbf{On session-start request $(i,q)$:}
\If{$\operatorname{Available}(i)<\underline{C}$}
    \State reject session $q$
\Else
    \State reserve $\underline{C}$ and register session $q$
\EndIf
\Statex \textbf{On billable action $a\in\{\mathrm{trial},\mathrm{evaluation}\}$:}
\If{$\operatorname{ProjectedCommitment}(i,q,a)>\beta_i$}
    \State reject action $a$
\Else
    \State admit and meter $a$; $P\gets P+c(a)$
\EndIf
\Statex \textbf{On authoritative evaluation producing valid finding $v_e$:}
\If{$\operatorname{Improve}_p(v_e,v_e^\star)$}
    \State $E_e\gets \gamma P$; distribute $E_e$ over owned nodes in
           $\mathcal{L}(v_e)$ using \Cref{eq:best_reward_v3}
    \State update incumbent to $v_e$; $G_e\gets P-E_e$; $P\gets0$
\EndIf
\Statex \textbf{On terminal settlement of session $q$:}
\State compute $C_q$ using \Cref{eq:session_cost_v3} and set
       $D_q\gets D\,\mathbb{I}[u_q\neq\mathrm{baseline}]$
\State charge research agent $i_q$ by $C_q+D_q$
\If{$D_q>0$}
    \State distribute $D_q$ over owned nodes in $\mathcal{L}(u_q)$ using
           \Cref{eq:inheritance_reward_v3}
\EndIf
\State release the reservation and close session $q$
\end{algorithmic}
\end{algorithm}

\subsection{Deactivation, Revival, and Recruitment Rules}
\label{app:economy_lifecycle}

\noindent\textbf{Deactivation and passive revival.}
When agent $i$ has no unsettled sessions and $\beta_i<\underline{C}$, it fails
the admission check $\operatorname{Available}(i)\ge\underline{C}$ and becomes
inactive. Deactivation does not revoke node ownership in $\mathcal{G}_t$:
downstream sessions that inherit from or improve upon lineages containing nodes
owned by agent $i$ continue to credit $I_{i,q}$ and $R_{i,q}$ to $\beta_i$. If
cumulative passive royalties raise $\beta_i$ to at least $\underline{C}$, the
agent regains admission eligibility for subsequent sessions.

\noindent\textbf{Settlement across terminal session statuses.}
When an explorer's claim is rejected by review, it retries within the same
session at zero ledger cost (\Cref{tab:app_stopping_conditions}); if repeated
claim rejections exhaust the retry limit or the session aborts before any
candidate execution or fork ($C_q=0,D_q=0$), terminal settlement releases the
reservation $\underline{C}$ with $\Delta\beta_{i,r}=0$. If a session terminates
as \texttt{no-finding} or \texttt{failed} after execution begins, the executing
agent is still charged $C_q+D_q$ at settlement (\Cref{app:economy_pricing} and
\Cref{alg:system_evolution_v6}).

\noindent\textbf{Non-dilutive recruitment.}
When additional compute allows the swarm to scale out mid-run
(\Cref{sec:sys_parallel}), a newly recruited research agent $j$ is initialized
with a fresh role $\rho_j$, an empty policy $\pi_{j,0}=\varnothing$, and an
externally provisioned budget $\beta_{j,0}$. This injection increases the
cumulative system endowment without deducting from or redistributing the
balances $\{\beta_i\}$ of existing agents or the current pot $P$.

\subsection{Global Ledger Conservation}
\label{app:economy_conservation}

Let $B_{\mathrm{tot}}(t)=\sum_i\beta_{i,0}$ denote the cumulative initial budget
endowed to all agents initialized up to time $t$, let $\mathcal{S}_{\mathrm{done}}(t)$
be the set of settled sessions, let
$C_{\mathrm{inflight}}(t)=\sum_{q\notin\mathcal{S}_{\mathrm{done}}(t)}C_q(t)$
be the execution cost already admitted into $P$ by in-flight sessions prior to
terminal settlement, and let $G_{\mathrm{tot}}(t)=\sum_e G_e$ be the cumulative
gas removed across all incumbent refreshes up to time $t$. Because inheritance
fees satisfy $\sum_{u\in\mathcal{L}(u_q)}I_{u\mid u_q}=D_q$ and each
pot-clearing event satisfies
$\sum_{u\in\mathcal{L}(v_e)}R_{u\mid v_e}^{(\mathrm{best})}+G_e=P_e^{-}$, the
system ledger obeys the exact conservation identity at all times $t$:
\begin{equation}
 \sum_i\beta_i(t)+P(t)+G_{\mathrm{tot}}(t)-C_{\mathrm{inflight}}(t)
 =B_{\mathrm{tot}}(t).
\label{eq:app_ledger_conservation}
\end{equation}
At any quiescent checkpoint where all active sessions have settled
($C_{\mathrm{inflight}}(t)=0$), the total circulating budget satisfies
$\sum_i\beta_i(t)+P(t)=B_{\mathrm{tot}}(t)-G_{\mathrm{tot}}(t)$. When the run
terminates under $\operatorname{Stop}_p(s)=1$ (\Cref{eq:optimization_loop}), any
unclaimed balance remaining in $P$ is recorded as the terminal pot residual.

\section{AUC Evolution by Research Agent}
\label{app:agent-evolution}

The main text examines lineage structure and cross-agent handoffs along the
winning Top-1 path (\Cref{fig:comp_best_path_relay}).
To show the full population of evaluated candidates behind those lineages,
\Cref{fig:app-rankmixer-agent-evolution,%
fig:app-taac-prelim-agent-evolution,%
fig:app-taac-agent-evolution}
provide candidate-level views of three representative runs. All three share one
layout: every scored candidate is colored by research agent and overlaid with
the authoritative baseline, the global running best, major incumbent updates,
and the best configuration. The shaded interval in panel (a) marks the range
enlarged in panel (b).

\begin{figure}[tb]
\centering
\includegraphics[width=\linewidth]{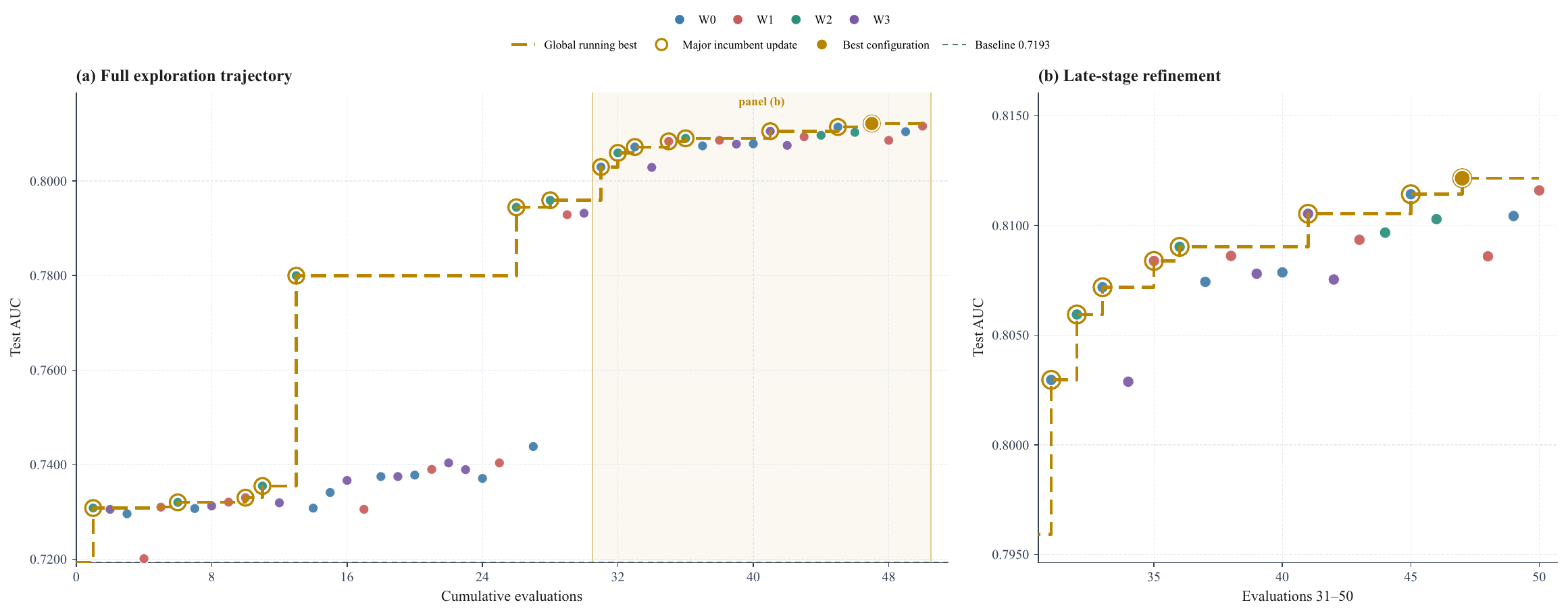}
\Description{Two panels show the RankMixer/Taobao AUC evolution by research
agent. The left panel covers all 50 evaluations and shades the interval
enlarged on the right; the right panel enlarges evaluations 31--50.
Agent-colored candidate evaluations are overlaid with the baseline, the global
running best, incumbent updates, and the best configuration.}
\caption{AUC evolution by research agent for RankMixer/Taobao. Panel (a) shows
         the complete 50-evaluation sequence; panel (b) enlarges evaluations
         31--50 to expose late-stage competition for the incumbent. The first
         improvement occurs at evaluation 1, and the final best first appears
         at evaluation 47.}
\label{fig:app-rankmixer-agent-evolution}
\end{figure}

\begin{figure}[tb]
\centering
\includegraphics[width=\linewidth]{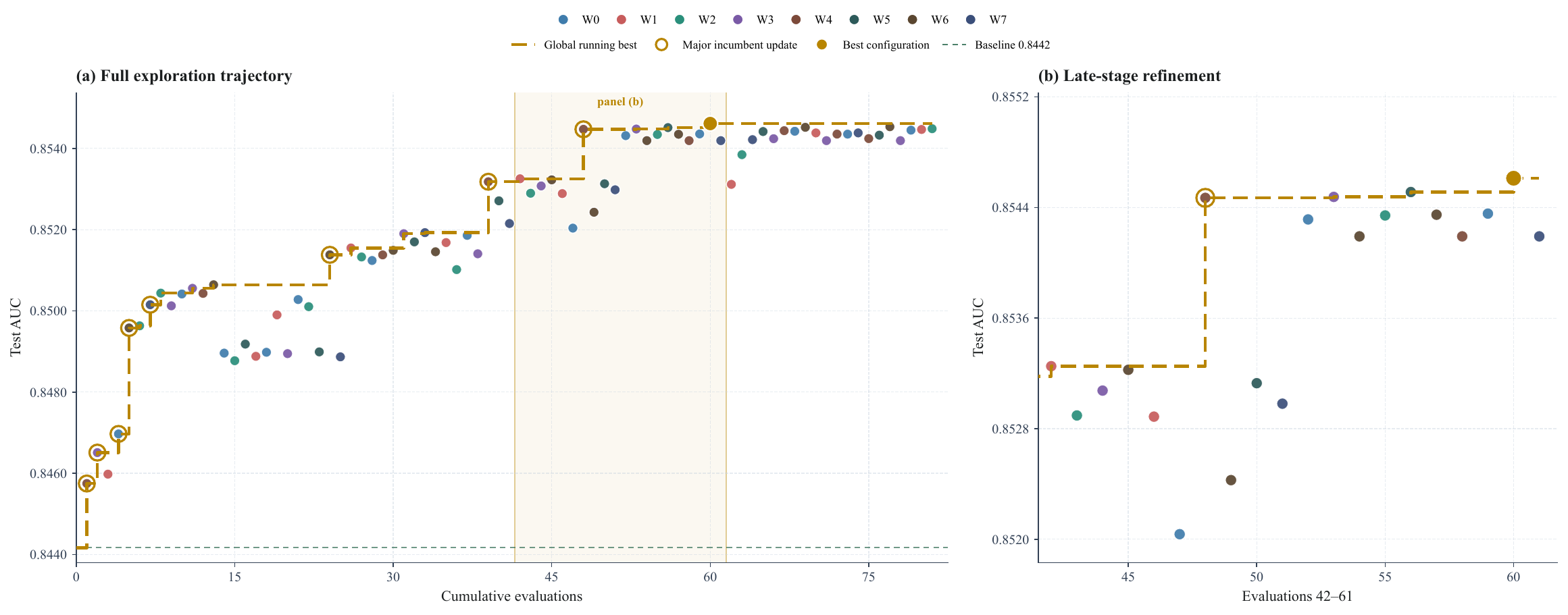}
\Description{Two panels show the latest TAAC preliminary-round AUC evolution by
research agent. The left panel covers all 81 evaluations; the right panel
enlarges evaluations 42--61, which contain the final incumbent update and are
shaded on the left. Agent-colored candidate evaluations are overlaid with the
baseline, the global running best, major incumbent updates, and the best
configuration.}
\caption{AUC evolution by research agent for the latest TAAC preliminary-round
         submission. Panel (a) shows all 81 evaluations; panel (b) enlarges
         evaluations 42--61. The submitted run improves an authoritative
         $0.844166$ baseline to $0.854612$, and the final best first appears at
         evaluation~60. Open circles mark incumbent gains of at least
         $0.0004$.}
\label{fig:app-taac-prelim-agent-evolution}
\end{figure}

\begin{figure}[tb]
\centering
\includegraphics[width=\linewidth]{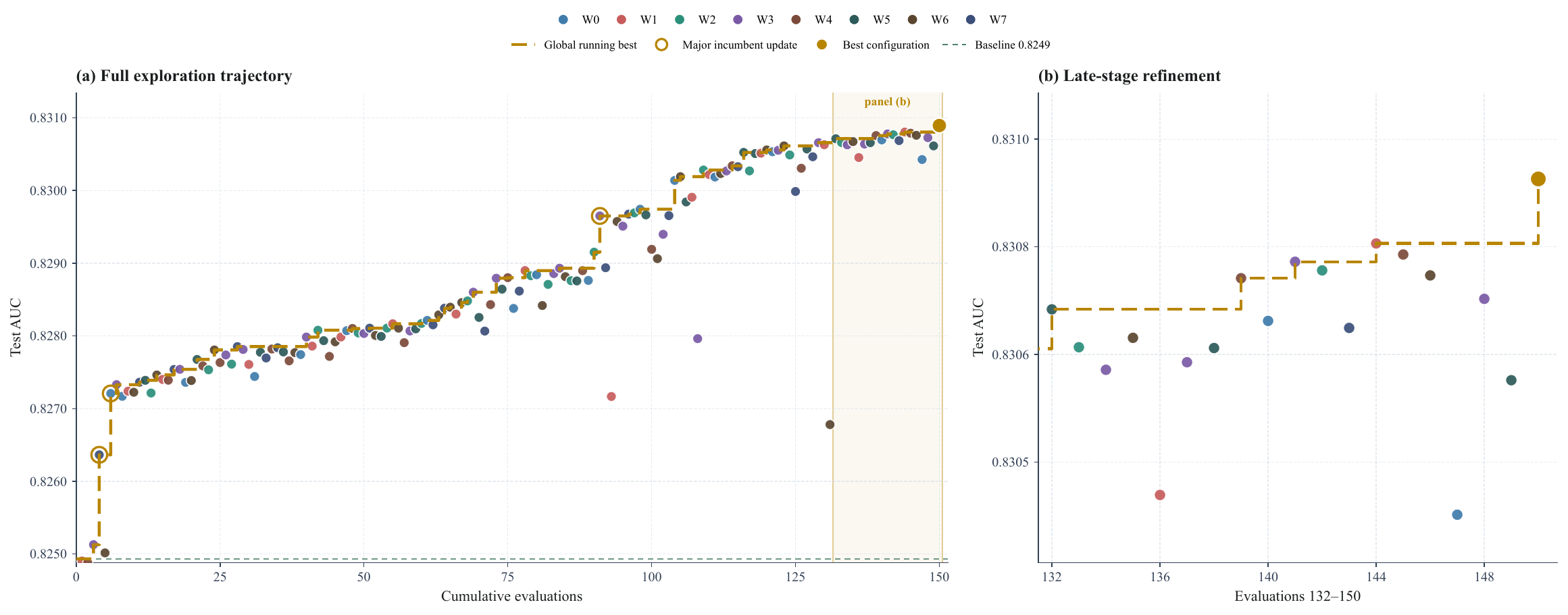}
\Description{Two panels show the TAAC final-round AUC evolution by research agent
across 150 valid evaluations. The left panel covers all 150 evaluations and
shades the interval enlarged on the right; the right panel enlarges evaluations
132--150. Agent-colored candidate evaluations are overlaid with the baseline,
the global running best, major incumbent updates, and the best configuration.}
\caption{AUC evolution by research agent across the 150 TAAC final-round
         evaluations. Panel (a) shows all 150 evaluations; panel (b) enlarges
         evaluations 132--150 with the vertical axis starting at $0.8304$. The
         run improves the inherited $0.824934$ starting point to $0.830895$
         ($+0.005960$), reaching the best configuration
         (\texttt{w2\_session\_033}) at evaluation~150. Open circles mark
         incumbent gains of at least $0.0004$.}
\label{fig:app-taac-agent-evolution}
\end{figure}
\FloatBarrier

\section{Recommendation Benchmark Details}
\label{app:public-benchmark}

This appendix provides preprocessing and evaluation details for
\Cref{sec:benchmark_recommendation}, supplementary performance and exploration
statistics, and the full RankMixer/Taobao Top-5 case.

\subsection{Data and Evaluation Protocol}
\label{app:public-protocol}

ML-1M, Amazon, KuaiRand, and Taobao cover movie-rating, product-review,
short-video click, and e-commerce click prediction, respectively. ML-1M and
Amazon treat ratings of four or higher as positive, KuaiRand retains its
original click label, and Taobao uses a preprocessed binary click label.
The datasets range from approximately one million to 98.2 million training
examples, with item vocabularies spanning thousands to millions and a maximum
history length of 50.

All datasets use a common input format and a chronological per-user
leave-one-out split. The last interaction is assigned to test, the
second-to-last to validation, and all earlier interactions to training.
Interaction histories contain only events preceding the target interaction.
Held-out labels remain confined to the coordination service under the
boundaries in \cref{sec:sys_arch,sec:sys_loop}; research agents submit
predictions but cannot access or modify the labels.

The three backbones use identical splits, evaluation pipelines, and metric
definitions within each dataset. SASRec is a self-attentive sequential
recommender, RankMixer is a hardware-aware feature-mixing ranker, and RankUp
targets high-rank representations in large-scale advertising recommenders.
For each backbone--dataset pair, four research agents using Claude Opus~4.6
explore model and training-code changes for 50 effective full evaluations.
The agents are distinct from the recommendation backbones being trained.
The reproduced default configuration is evaluated before exploration and
does not consume this budget.

The primary metric is Test AUC, computed by the coordination service.
Absolute gain is
$\Delta\mathrm{AUC}=\mathrm{AUC}(\text{\sys{}-50})-
\mathrm{AUC}(\text{Baseline})$, and relative improvement is
$\Delta\mathrm{AUC}/\mathrm{AUC}(\text{Baseline})\times100\%$.
Evaluation indices follow timestamp order among scored candidates in the
exported experiment log. The reported best-result index is the first
evaluation at which the final best score appears.

\subsection{Performance Breakdown}
\label{app:public-performance}

\textbf{By model.} SASRec has the largest mean absolute gain ($+0.0692$), above
RankUp ($+0.0403$) and RankMixer ($+0.0334$). The SASRec Baseline has the lowest
AUC of the three backbones on every dataset. After exploration, SASRec reaches
$0.8204$ on ML-1M and improves from $0.6786$ to $0.8232$ on Taobao. The
fixed-budget search therefore improves both the stronger RankMixer and RankUp
starting points and the weaker SASRec starting point.

\textbf{By dataset.} Mean gains are largest on Taobao ($+0.1177$), followed by
ML-1M ($+0.0357$) and Amazon ($+0.0235$), and smallest on KuaiRand
($+0.0135$). All three backbones show their largest gains on Taobao
($+0.0928$ to $+0.1446$), whereas KuaiRand has the narrowest gain range
($+0.0060$ to $+0.0231$).

\subsection{Recorded Edit Categories}
\label{app:public-edit-categories}

To characterize the recorded focus of exploration, we group changed
\texttt{config\_diff} fields by semantic category, excluding fields marked as
unchanged or used only for result annotation. Each field has one primary
category, but a candidate node with edits in multiple categories contributes to
each of them; category counts therefore overlap and their shares need not sum to
100\%. \Cref{tab:offline_catstats} reports node counts and shares over all 600
effective evaluations. These statistics cover only fields recorded in
\texttt{config\_diff}, not code changes absent from that record.

\begin{table}[tb]
\centering
\caption{Recorded \texttt{config\_diff} categories across the 12
         backbone--dataset pairs. Node shares use all 600 effective evaluations
         as the denominator and may overlap.}
\label{tab:offline_catstats}
\small
\setlength{\tabcolsep}{4pt}
\begin{tabular}{@{}>{\raggedright\arraybackslash}p{0.60\linewidth}rr@{}}
\toprule
\textbf{Edit category} & \textbf{Nodes} & \textbf{Share} \\
\midrule
Training strategy & 286 & 47.7\% \\
Regularization & 227 & 37.8\% \\
Attention and sequence & 177 & 29.5\% \\
Model capacity & 97 & 16.2\% \\
Feature use and fusion & 43 & 7.2\% \\
\midrule
Other exploration directions & 158 & 26.3\% \\
\bottomrule
\end{tabular}
\end{table}

Training strategy appears most often (286 nodes), followed by regularization
(227) and attention and sequence structure (177).

The categories are defined as follows. \textbf{Model capacity} covers embedding
dimensions, \texttt{d\_model}, FFN width, and network depth. \textbf{Feature use
and fusion} covers multi-table or shared embeddings, explicit feature
interactions, and gated fusion. \textbf{Training strategy} covers learning
rates and schedules, early-stopping settings, epoch limits, gradient clipping,
EMA, auxiliary objectives, and robust optimization. \textbf{Attention and
sequence structure} covers target attention, attention-head counts, history
pooling, token mixing, and positional or recency modeling.
\textbf{Regularization} covers weight decay, dropout, label smoothing,
sequence masking, R-Drop, and mixup. \textbf{Other exploration directions}
collects the remaining recorded fields.

\subsection{Search Structure}
\label{app:public-search-structure}

\Cref{tab:offline_behavior} reports best-path
depth (D), average branching factor (B), and related-node rate (R). D is the
number of edges from the Baseline to the best node, and R is the share of
evaluations containing at least one \texttt{related\_nodes} reference. The
exploration tree $T=(V,E)$ contains only primary \texttt{forked\_from}
inheritance edges; auxiliary related-node references are excluded from $E$.
Let $V_{+}=\{v\in V:\deg^{+}(v)>0\}$ be the set of expanded nodes. Then
\[
\bar b=\frac{1}{|V_{+}|}\sum_{v\in V_{+}}\deg^{+}(v)
      =\frac{|E|}{|V_{+}|},
\]
so B averages over expanded nodes and excludes unexpanded leaves.

\begin{table*}[tb]
\centering
\caption{Multi-agent exploration statistics by dataset and backbone.
         D, B, and R denote best-path depth, average branching factor, and
         related-node rate, respectively.}
\label{tab:offline_behavior}
\small
\begin{tabular*}{\textwidth}{@{\extracolsep{\fill}}l*{3}{ccc}@{}}
\toprule
\multirow{2}{*}{\textbf{Dataset}} &
\multicolumn{3}{c}{\textbf{RankMixer}} &
\multicolumn{3}{c}{\textbf{RankUp}} &
\multicolumn{3}{c}{\textbf{SASRec}} \\
\cmidrule(lr){2-4}\cmidrule(lr){5-7}\cmidrule(lr){8-10}
& \textbf{D} & \textbf{B} & \textbf{R}
& \textbf{D} & \textbf{B} & \textbf{R}
& \textbf{D} & \textbf{B} & \textbf{R} \\
\midrule
ML-1M    & 5  & 6.25 & 16\% & 12 & 3.33 & 16\% & 11 & 3.57 & 16\% \\
Amazon   & 8  & 5.00 & 34\% & 9  & 5.00 & 10\% & 10 & 3.33 & 18\% \\
KuaiRand & 8  & 4.55 & 26\% & 12 & 3.57 & 16\% & 13 & 3.12 & 6\%  \\
Taobao   & 11 & 2.38 & 22\% & 13 & 2.78 & 16\% & 13 & 2.50 & 8\%  \\
\bottomrule
\end{tabular*}
\end{table*}

All 12 trees exhibit both \emph{vertical inheritance} and \emph{horizontal
branching}. Best-path depth ranges from $5$ to $13$, average branching factor
from $2.38$ to $6.25$, and related-node rate from $6\%$ to $34\%$. Because R is
nonzero for every backbone--dataset pair, each tree records at least one
explicit cross-node reference in addition to parent inheritance.

\subsection{Top-5 Candidate Metadata and Paths}
\label{app:public-top5}

For RankMixer/Taobao, \cref{fig:app-rankmixer-agent-evolution} colors every
scored candidate by research agent and marks each incumbent update. The first
improvement occurs at evaluation 1, and the final best first appears at
evaluation 47. The Top-5 candidates span AUCs from $0.8104$ to $0.8121$.

\Cref{tab:app-public-top5} lists each candidate with its final AUC, gain over the
Baseline, path depth, and endpoint description.

\begin{table}[tb]
\centering
\caption{RankMixer/Taobao Top-5 candidate metadata. \emph{Depth} is the number of
         edges from the Baseline to the candidate; $\Delta$AUC is measured
         against the Baseline. AUCs and derived gains are computed at full
         precision and rounded independently.}
\label{tab:app-public-top5}
\small
\setlength{\tabcolsep}{4pt}
\begin{tabular}{@{}r l r r c p{0.43\textwidth}@{}}
\toprule
Rank & Session & AUC & $\Delta$AUC & Depth & Endpoint description \\
\midrule
1 & \texttt{w0\_session\_013} & 0.812149 & +0.092849 & 11 &
Use two full-dimensional DIN attention heads to diversify target-aware
sequence weighting. \\
2 & \texttt{w1\_session\_012} & 0.811594 & +0.092294 & 12 &
Reduce internal dropout on top of the multi-head DIN candidate. \\
3 & \texttt{w0\_session\_012} & 0.811419 & +0.092119 & 10 &
Apply sequence-level dropout to regularize target-aware history modeling. \\
4 & \texttt{w3\_session\_010} & 0.810530 & +0.091230 & 9 &
Use a lower learning rate for embedding parameters than for the rest of the
model. \\
5 & \texttt{w0\_session\_014} & 0.810427 & +0.091127 & 12 &
Test dual sequence readouts; the added mean-pooled view regresses from its
multi-head DIN parent. \\
\bottomrule
\end{tabular}
\end{table}

\paragraph{Reading the lineage tables.}
\Cref{tab:app-public-lineage,tab:app-public-top1-steps} provide complementary
views of the same trajectory. The first reports the shared Top-5 prefix once and
then lists the candidate paths after that prefix, including their partial
sharing. The second follows only the Top-1 path and uses \emph{Shared scope} to
show which Top-5 lineages traverse each stage. Step $\Delta$AUC values are
rounded to four decimal places, so their sum may differ slightly from the
six-decimal total in \Cref{tab:app-public-top5}. S1--S9 are shared by all five
lineages, S10 by Top-1--3 and Top-5, and S11 by Top-1, Top-2, and Top-5.

\begingroup
\setlength{\tabcolsep}{3pt}
\scriptsize
\begin{table*}[tb]
\centering
\caption{RankMixer/Taobao shared prefix and candidate paths. \emph{End AUC} is
the AUC of the last node in the listed path segment.}
\label{tab:app-public-lineage}
\begin{tabular}{@{}>{\raggedright\arraybackslash}p{0.14\textwidth} >{\raggedright\arraybackslash}p{0.38\textwidth} r >{\raggedright\arraybackslash}p{0.33\textwidth}@{}}
\toprule
Scope & Path segment & End AUC & Distinguishing outcome \\
\midrule
Shared prefix (Top-5) &
\texttt{S0--S9} &
0.810530 & Builds the common interaction head, target-aware sequence encoder,
shared item representation, and optimization stack. \\
Candidate path \#1 &
\texttt{S9} $\rightarrow$ \texttt{S10} $\rightarrow$ \texttt{S11} &
0.812149 & Adds sequence dropout and full-dimensional multi-head DIN attention. \\
Candidate path \#2 &
\texttt{S9} $\rightarrow$ \texttt{S10} $\rightarrow$ \texttt{S11}
$\rightarrow$ \texttt{w1\_session\_012} &
0.811594 & Reducing internal dropout regresses slightly from the Top-1 parent. \\
Candidate path \#3 &
\texttt{S9} $\rightarrow$ \texttt{S10} &
0.811419 & Ends after sequence-level dropout. \\
Candidate path \#4 &
\texttt{S9} &
0.810530 & Ends at the shared embedding-learning-rate refinement. \\
Candidate path \#5 &
\texttt{S9} $\rightarrow$ \texttt{S10} $\rightarrow$ \texttt{S11}
$\rightarrow$ \texttt{w0\_session\_014} &
0.810427 & A dual-readout validation regresses from the multi-head DIN parent. \\
\bottomrule
\end{tabular}
\end{table*}
\endgroup

\begin{table*}[tb]
\centering
\caption{RankMixer/Taobao Top-1 path: stepwise breakdown with lineage sharing.
Step $\Delta$AUC is measured against the preceding stage. Colors mark the
Top-5 shared prefix (blue) and partially shared stages (yellow). AUCs and
step differences are rounded independently.}
\label{tab:app-public-top1-steps}
\setlength{\tabcolsep}{3.5pt}
\footnotesize
\begin{tabular}{@{}l l r r l >{\raggedright\arraybackslash}p{0.453\textwidth}@{}}
\toprule
Stage & Session & AUC & Step $\Delta$AUC & Shared scope &
Recorded edit summary \\
\midrule
\rowcolor{blue!5}
S0 & \texttt{baseline} & 0.7193 & --- & Top-1--5 & Baseline. \\
\rowcolor{blue!5}
S1 & \texttt{w3\_session\_000} & 0.7306 & +0.0113 & Top-1--5 &
Use a deeper item--context interaction head and recency-weighted pooling, with a
lower learning rate. \\
\rowcolor{blue!5}
S2 & \texttt{w1\_session\_001} & 0.7310 & +0.0005 & Top-1--5 &
Replace parameter-free token mixing with learned multi-head self-attention. \\
\rowcolor{blue!5}
S3 & \texttt{w2\_session\_001} & 0.7321 & +0.0010 & Top-1--5 &
Replace mean sequence pooling with DIN-style target-aware attention. \\
\rowcolor{blue!5}
S4 & \texttt{w2\_session\_002} & 0.7355 & +0.0035 & Top-1--5 &
Add learnable position embeddings to target-aware sequence attention. \\
\rowcolor{blue!5}
S5 & \texttt{w2\_session\_003} & 0.7800 & +0.0445 & Top-1--5 &
Share item embeddings between categorical fields and sequence histories. \\
\rowcolor{blue!5}
S6 & \texttt{w2\_session\_004} & 0.7944 & +0.0145 & Top-1--5 &
Add SwiGLU, DIN normalization, and learned temperature scaling. \\
\rowcolor{blue!5}
S7 & \texttt{w0\_session\_008} & 0.8030 & +0.0085 & Top-1--5 &
Adopt cosine learning-rate decay with warmup. \\
\rowcolor{blue!5}
S8 & \texttt{w1\_session\_008} & 0.8084 & +0.0054 & Top-1--5 &
Increase the embedding dimension from 32 to 48. \\
\rowcolor{blue!5}
S9 & \texttt{w3\_session\_010} & 0.8105 & +0.0021 & Top-1--5 &
Reduce the learning rate for embedding parameters. \\
\midrule
\rowcolor{yellow!9}
S10 & \texttt{w0\_session\_012} & 0.8114 & +0.0009 & Top-1--3, 5 &
Apply sequence-level dropout during training. \\
\rowcolor{yellow!9}
S11 & \texttt{w0\_session\_013} & 0.8121 & +0.0007 & Top-1, 2, 5 &
Upgrade DIN attention to two full-dimensional heads. \\
\bottomrule
\end{tabular}
\end{table*}

\FloatBarrier
\section{Preliminary-Round Experiment Details}
\label{app:competition-prelim-audit}

\subsection{Data, Evaluation, and Leaderboard Context}
\label{app:competition-protocol}

The preliminary- and final-round experiments use approximately 2M and 40M
samples, respectively. Both rounds include 45 sequence fields across four
behavioral domains, while the final round provides additional discrete and
dense user and item features.\footnote{Preliminary-round schema:
\url{https://huggingface.co/datasets/TAAC2026/data_sample_1000}; final-round
schema: \url{https://huggingface.co/datasets/TAAC2026/second_round_sample_1000}.}
Their AUC values are interpreted only within each round because their data and
evaluation settings differ. The official preliminary-round baseline is the
starting point for the 81-evaluation run; its best model is inherited for the
final round. The preliminary-round run starts with eight concurrent research
agents.

Paths, prefixes, and depths follow primary \texttt{forked\_from} inheritance
edges, excluding auxiliary related-node links. Evaluation indices order valid
scored candidates by their recorded timestamps; the initial baseline is not
counted as a candidate evaluation. Agents observe returned AUCs but cannot
access held-out labels or scoring logic, and may modify only
competition-permitted model files.

\Cref{tab:comp_prelim_rank} retains the preliminary-round exploration
milestones and leaderboard thresholds. The two-round summary appears in
\Cref{tab:comp_results}.

\begin{table}[tb]
\centering
\caption{Preliminary-round exploration milestones and leaderboard context
         (2M).}
\label{tab:comp_prelim_rank}
\small
\begin{tabular}{@{}lc@{}}
\toprule
\textbf{Metric} & \textbf{Value} \\
\midrule
\multicolumn{2}{@{}l}{\textit{Exploration outcome}} \\
Official baseline AUC & 0.844166 \\
Absolute $\Delta$AUC & $+0.010446$ \\
Relative AUC improvement & $+1.24\%$ \\
Valid candidate evaluations & 81 \\
First improvement over baseline & Evaluation 1 \\
Best candidate first observed & Evaluation 60 \\
\addlinespace
\multicolumn{2}{@{}l}{\textit{Leaderboard position}} \\
Top-1 threshold & 0.85349 \\
Top-5 threshold & 0.85275 \\
Top-10 threshold & 0.85205 \\
\textbf{\sys{} (1/630)} & \textbf{0.854612} \\
\bottomrule
\end{tabular}
\end{table}

\subsection{Search Structure and Complete Best Path}
\label{app:competition-prelim-path}

\begin{figure*}[tb]
\centering
\includegraphics[width=\linewidth]{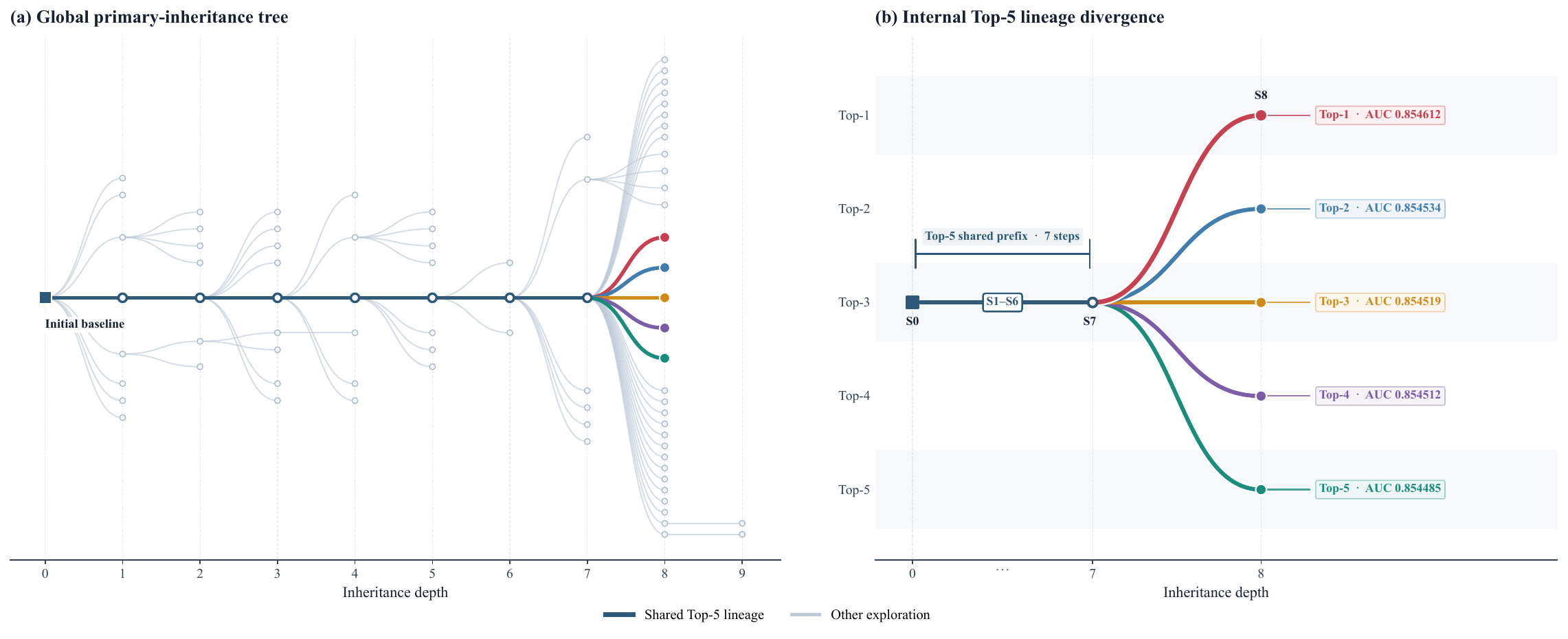}
\Description{The left panel shows the complete 81-candidate preliminary-round
primary-inheritance tree, with the internal Top-5 paths highlighted and other
branches muted. The right panel collapses S1--S6 of the seven-step shared
prefix and expands the terminal divergence at depths 7--8.}
\caption{Preliminary-round primary-inheritance tree and internal Top-5 lineage
         divergence (2M). Horizontal position is inheritance depth; vertical
         placement in the left panel is topological only. Panel (b) collapses
         S1--S6 of the seven-step shared prefix to show the five-way divergence
         at depths 7--8. Auxiliary lineage links are omitted.}
\label{fig:comp_prelim_trajectory}
\end{figure*}

A candidate-level view grouped by research agent appears in
\Cref{fig:app-taac-prelim-agent-evolution}. It colors all 81 evaluated
candidates by agent and enlarges evaluations 42--61, in which the final
incumbent emerges. \Cref{fig:comp_prelim_trajectory} shows the corresponding
primary-inheritance tree, which reaches depth~9 and contains 66 terminal
leaves. All internal Top-5 candidates share seven steps before diverging into
separate depth-8 terminals.

In \Cref{tab:comp_prelim_best_path}, S0 denotes the official baseline and is
excluded from the 81 candidate evaluations; S1--S8 trace the complete
stepwise optimization path to the winning candidate
(\texttt{w3\_session\_020}), which \Cref{fig:comp_best_path_relay}a plots over
cumulative evaluations as a five-agent relay with four cross-agent handoffs.
The internal Top-5 share S1--S7, while S8 is exclusive to Top-1. Complete
metadata and post-prefix distinctions for all five terminal candidates appear in
\Cref{app:competition-prelim-top5}.

\begin{table*}[tb]
\centering
\caption{Stepwise evolution of the preliminary-round Top-1 path (2M). S0 is the
         official baseline rather than an exploration step. Step $\Delta$AUC is
         measured against the preceding stage; AUCs and step differences are
         computed at full precision and rounded independently. Row colors
         distinguish the Top-5 shared prefix (blue) and the Top-1-only stage
         (green).}
\label{tab:comp_prelim_best_path}
\setlength{\tabcolsep}{3.5pt}
\scriptsize
\begin{tabular}{@{}l l r r r l >{\raggedright\arraybackslash}p{0.502\textwidth}@{}}
\toprule
\textbf{Stage} & \textbf{Session} & \textbf{Eval} & \textbf{AUC} &
\textbf{$\Delta$AUC} & \textbf{Scope} &
\textbf{Technical modification} \\
\midrule
\rowcolor{blue!6}
S0 & \texttt{baseline} & --- & 0.844166 & --- & 1--5 &
Official preliminary-round baseline. \\
\rowcolor{blue!6}
S1 & \texttt{w6\_session\_000} & 5 & 0.849579 & +0.005414 & 1--5 &
Per-block rescaling of concatenated \texttt{user\_dense} features so bounded
blocks remain representable alongside high-magnitude count blocks in
\texttt{bf16} before the shared linear projection. \\
\rowcolor{blue!6}
S2 & \texttt{w6\_session\_001} & 13 & 0.850642 & +0.001062 & 1--5 &
Add explicit categorical conjunction lookup tables and a parameter-free FM
second-order interaction operator to the \texttt{RankMixerNSTokenizer}
non-sequential path. \\
\rowcolor{blue!6}
S3 & \texttt{w6\_session\_005} & 24 & 0.851380 & +0.000738 & 1--5 &
Apply per-field stochastic embedding masking at the
\texttt{RankMixerNSTokenizer} field-embedding site, with field rates allocated
by measured out-of-time transfer. \\
\rowcolor{blue!6}
S4 & \texttt{w1\_session\_009} & 26 & 0.851548 & +0.000169 & 1--5 &
Scale per-domain sequence token budgets (\texttt{seq\_max\_lens}) under
compute-neutral \texttt{LongerEncoder} top-$k$ compression. \\
\rowcolor{blue!6}
S5 & \texttt{w7\_session\_007} & 33 & 0.851926 & +0.000377 & 1--5 &
Replace fixed parameter-free channel shuffling in \texttt{RankMixer} blocks
with learned $(G,T,T)$ cross-token routing maps. \\
\rowcolor{blue!6}
S6 & \texttt{w4\_session\_021} & 39 & 0.853179 & +0.001253 & 1--5 &
Combine a 24h sample-age cutoff with parameterless per-age-bucket training
log-odds offsets $c_b=\operatorname{logit}(p_b)-\operatorname{logit}(p_0)$ in
the BCE loss while keeping inference unchanged. \\
\rowcolor{blue!6}
S7 & \texttt{w4\_session\_022} & 48 & 0.854470 & +0.001291 & 1--5 &
Test occupancy-weighted log-domain multiplicative training-logit gains
(\texttt{gain\_mode='hash'} vs.\ age-indexed slope); the near-identity
hash-slot control outperforms age-indexed scaling and is promoted. \\
\midrule
\rowcolor{green!9}
S8 & \texttt{w3\_session\_020} & 60 & 0.854612 & +0.000142 & 1 &
Evaluate duplicate-suppressing event admission (\texttt{seq\_admission\_*})
across all four sequence domains; deduplication regresses by stripping sequence
mass, so the promoted endpoint retains newest-first prefix admission. \\
\bottomrule
\end{tabular}
\end{table*}

Path membership does not imply that every stage contributes a new mechanism
gain: S6 introduces the strongest validated late-stage mechanism on this path,
whereas S7 and S8 promote their control configurations after falsifying
age-slope scaling and event deduplication, respectively. The $0.854612$ score
is therefore the submitted endpoint AUC rather than an effect of deduplication.

\subsection{Top-5 Candidate Details}
\label{app:competition-prelim-top5}

\Cref{tab:app-comp-prelim-audit} reports the five highest-scoring candidates in
the 81-evaluation preliminary-round run alongside their session identifiers and
post-prefix distinctions; aggregate exploration and leaderboard results appear
in \Cref{tab:comp_prelim_rank}, and the full stepwise Top-1 path (S0--S8)
appears in \Cref{tab:comp_prelim_best_path}. All five candidates share the
seven-step prefix S1--S7 ending at \texttt{w4\_session\_022} (evaluation~48,
AUC $0.854470$) before diverging into five depth-8 endpoints. $\Delta$AUC is
measured against the official baseline of $0.844166$.

\begin{table*}[tb]
\centering
\caption{Preliminary-round internal Top-5 candidates and post-prefix
         distinctions beyond S7 (\texttt{w4\_session\_022}).}
\label{tab:app-comp-prelim-audit}
\footnotesize
\setlength{\tabcolsep}{3.5pt}
\begin{tabular*}{\textwidth}{@{\extracolsep{\fill}}r l r r c r >{\raggedright\arraybackslash}p{0.45\textwidth}@{}}
\toprule
Rank & Session & AUC & $\Delta$AUC & Depth & Eval &
Post-prefix mechanism beyond S7 \\
\midrule
1 & \texttt{w3\_session\_020} & 0.854612 & +0.010446 & 8 & 60 &
Fixed-budget event-admission study (\texttt{seq\_admission\_*} across four
domains); duplicate-suppressing admission regresses by stripping sequence mass,
so the promoted endpoint retains newest-first prefix admission. \\
2 & \texttt{w6\_session\_029} & 0.854534 & +0.010368 & 8 & 77 &
Output-space ensemble averaging ($K{=}2$ dense read paths vs.\ $K{=}1$ control,
merging \texttt{w4\_session\_023}); multi-member variants do not improve over
the single-member control, which is promoted. \\
3 & \texttt{w6\_session\_028} & 0.854519 & +0.010353 & 8 & 69 &
Decoupled dropout allocation between the classifier head and 18 interior
\texttt{HyFormer} residual branches; dosed arms do not beat the
\texttt{dropout\_rate=0.01} control replicate. \\
4 & \texttt{w5\_session\_019} & 0.854512 & +0.010346 & 8 & 56 &
Per-position-group conditioning of the shared position-wise \texttt{RankMixer}
FFN transform in the \texttt{token\_mix\_mode='none'} regime. \\
5 & \texttt{w2\_session\_027} & 0.854485 & +0.010319 & 8 & 81 &
Dense learning-rate schedule alignment across epoch-end sparse cold restarts
(merging \texttt{dense\_eps=1e-6} from \texttt{w0\_session\_034}); constant
dense LR outperforms cyclic/warm-restart schedules and is retained. \\
\bottomrule
\end{tabular*}
\end{table*}
\FloatBarrier

\section{Final-Round Experiment Details}
\label{app:competition-audit}

\subsection{Observation Window and Complete Best Path}
\label{app:competition-final-path}

The final-round analysis covers the first 150 valid candidate evaluations on
40M samples, with eight research agents configured at launch.
The inherited preliminary-round model scores $0.824934$ AUC on
these data. The first improvement occurs at evaluation~3
(\texttt{w3\_session\_000}, $0.825130$), and the best candidate
(\texttt{w2\_session\_033}, $0.830895$) first appears at evaluation~150 at
inheritance depth~26. Its absolute gain is $+0.005960$ and relative improvement
is $+0.72\%$, with gains calculated before rounding.

\Cref{fig:app-taac-agent-evolution} colors all 150 evaluated candidates by
research agent and enlarges evaluations 132--150, from the shared-prefix
endpoint S23 to the internal Top-5 and final best. The global
primary-inheritance tree reaches depth~26 and contains 112 terminal leaves
(\Cref{fig:comp_final_trajectory}). All five highest-scoring candidates share
S1--S23, ending at \texttt{w5\_session\_021} (evaluation~132, AUC $0.830713$),
and diverge over the last one to three steps.

\Cref{tab:comp_final_best_path} reports the complete 26-step
primary-inheritance trajectory from the inherited starting point S0
(\texttt{baseline}, excluded from the 150 candidate evaluations) to the best
candidate S26 (\texttt{w2\_session\_033}, evaluation~150, AUC $0.830895$).
Stages S1--S23 are shared by all five internal Top-5 candidates; S24
(\texttt{w2\_session\_032}, itself Top-5) is shared by Top-1, Top-2, and Top-5;
S25 (\texttt{w1\_session\_026}, itself Top-2) is shared by Top-1 and Top-2; and
S26 is exclusive to Top-1. Meanwhile, Top-3 (\texttt{w4\_session\_034},
evaluation~145, $0.830789$) branches from S23 through \texttt{w4\_session\_033}
(evaluation~139, $0.830756$), and Top-4 (\texttt{w3\_session\_037},
evaluation~141, $0.830779$) extends S23 in a single step, as detailed in
\Cref{app:competition-final-top5}.

\begin{table*}[tb]
\centering
\caption{Complete 26-step evolution of the final-round Top-1 path across 150
         evaluations (40M). S0 is the inherited preliminary-round model rescored
         on the final-round dataset. Step $\Delta$AUC is measured against the
         preceding stage; AUCs and step differences are computed at full
         precision and rounded independently. Blue rows mark the Top-5 shared
         prefix (S0--S23), yellow rows mark partially shared post-prefix stages
         (S24--S25), and the green row marks the Top-1-only composition step
         (S26).}
\label{tab:comp_final_best_path}
\setlength{\tabcolsep}{2.8pt}
\fontsize{6.8pt}{7.9pt}\selectfont
\renewcommand{\arraystretch}{1.04}
\begin{tabular*}{\textwidth}{@{\extracolsep{\fill}}l l r r r l >{\raggedright\arraybackslash}p{0.53\textwidth}@{}}
\toprule
\textbf{Stage} & \textbf{Session} & \textbf{Eval} & \textbf{AUC} &
\textbf{$\Delta$AUC} & \textbf{Scope} &
\textbf{Technical modification} \\
\midrule
\rowcolor{blue!6}
S0 & \texttt{baseline} & --- & 0.824934 & --- & 1--5 &
Inherited preliminary-round \texttt{PCVRHyFormer} model rescored on the 40M final-round dataset. \\
\rowcolor{blue!6}
S1 & \texttt{w0\_session\_000} & 6 & 0.827209 & +0.002275 & 1--5 &
Replace heterogeneous dense scaling with frozen per-block signed $\operatorname{asinh}$ normalization (\texttt{BlockAsinhNorm}) at all dense projection sites. \\
\rowcolor{blue!6}
S2 & \texttt{w7\_session\_001} & 11 & 0.827364 & +0.000155 & 1--5 &
Add parameter-free in-batch pairwise ranking surrogate loss ($\mathcal{L}_{\mathrm{BCE}} + w\mathcal{L}_{\mathrm{rank}}$) over positive--negative pairs. \\
\rowcolor{blue!6}
S3 & \texttt{w6\_session\_002} & 14 & 0.827463 & +0.000099 & 1--5 &
Replace uniform mean pooling in the two user$\times$item cross tokens with learnable field-pair weights ($U{\times}I$ Hadamard and $U,I$ differences). \\
\rowcolor{blue!6}
S4 & \texttt{w5\_session\_002} & 21 & 0.827677 & +0.000214 & 1--5 &
Add training-only zero-init nested conversion-delay horizon auxiliary heads supervised by \texttt{label\_time} on the classifier readout. \\
\rowcolor{blue!6}
S5 & \texttt{w6\_session\_004} & 24 & 0.827807 & +0.000131 & 1--5 &
Replace zeroed \texttt{emb\_skip\_threshold} sequence IDs with frequency-compacted top-$K$ head embeddings (mapping rare/unseen IDs to index 0). \\
\rowcolor{blue!6}
S6 & \texttt{w7\_session\_003} & 28 & 0.827854 & +0.000046 & 1--5 &
Add zero-init per-channel, per-position \texttt{is-missing} indicator embeddings to sequence side-info tokens to separate missing values from padding. \\
\rowcolor{blue!6}
S7 & \texttt{w2\_session\_006} & 42 & 0.828079 & +0.000225 & 1--5 &
Add a domain-gated per-token inter-event time-gap bucket embedding alongside absolute event-age embeddings. \\
\rowcolor{blue!6}
S8 & \texttt{w7\_session\_006} & 51 & 0.828107 & +0.000029 & 1--5 &
Inject candidate-conditioned low-rank temporal age-bucket modulation into query$\leftarrow$history cross-attention and DIN pooling logits. \\
\rowcolor{blue!6}
S9 & \texttt{w1\_session\_007} & 55 & 0.828168 & +0.000061 & 1--5 &
Replace single shared DIN history pooling per domain with $M$ per-query-slot target-conditioned multi-interest sub-pools (\texttt{use\_multi\_interest\_din}). \\
\rowcolor{blue!6}
S10 & \texttt{w6\_session\_013} & 63 & 0.828290 & +0.000122 & 1--5 &
Switch \texttt{seq\_encoder\_type} from \texttt{transformer} to \texttt{swiglu}, composing \texttt{w2\_session\_009}'s gated SwiGLU FFN with multi-interest DIN. \\
\rowcolor{blue!6}
S11 & \texttt{w6\_session\_014} & 65 & 0.828395 & +0.000106 & 1--5 &
Add per-event candidate-conditioned FiLM modulation ($b \leftarrow b(1+\gamma)+\beta$, zero-init \texttt{fc2}) in the SwiGLU residual branch. \\
\rowcolor{blue!6}
S12 & \texttt{w3\_session\_019} & 69 & 0.828602 & +0.000206 & 1--5 &
Insert zero-init per-scalar piecewise-linear hinge warp (\texttt{PerScalarWarp} on frozen quantile knots) between \texttt{BlockAsinhNorm} and dense \texttt{Linear}. \\
\rowcolor{blue!6}
S13 & \texttt{w3\_session\_020} & 73 & 0.828794 & +0.000192 & 1--5 &
Untie dense-scalar responses across output channels via a zero-init rank-$b$ shared-direction coefficient bank over the frozen quantile hinge basis. \\
\rowcolor{blue!6}
S14 & \texttt{w1\_session\_010} & 78 & 0.828899 & +0.000105 & 1--5 &
Add training-only in-batch user$\times$item InfoNCE contrastive auxiliary loss over L2-normalized MLP heads on the two NS-token sides. \\
\rowcolor{blue!6}
S15 & \texttt{w3\_session\_024} & 84 & 0.828932 & +0.000033 & 1--5 &
Insert a zero-init padding-masked depthwise temporal \texttt{Conv1D} residual on each domain's event-token stream before the SwiGLU trunk. \\
\rowcolor{blue!6}
S16 & \texttt{w3\_session\_025} & 91 & 0.829651 & +0.000719 & 1--5 &
Introduce $N{=}2$ deep mutual learning: co-train two \texttt{PCVRHyFormer} dense trunks over shared sparse embeddings with peer-probability MSE and logit averaging. \\
\rowcolor{blue!6}
S17 & \texttt{w2\_session\_017} & 97 & 0.829693 & +0.000042 & 1--5 &
Add SDIM-style multi-round hashed target attention (\texttt{sdim\_pool}) over full pre-truncation history, zero-init-gated into each domain's query tokens. \\
\rowcolor{blue!6}
S18 & \texttt{w2\_session\_018} & 109 & 0.830282 & +0.000590 & 1--5 &
Route 2-D dense weights to \texttt{D-Muon} (Newton--Schulz orthogonalized momentum, decoupled WD), keeping \texttt{Adagrad} on sparse and \texttt{AdamW} on 1-D/head params. \\
\rowcolor{blue!6}
S19 & \texttt{w4\_session\_018} & 114 & 0.830340 & +0.000058 & 1--5 &
Add zero-init additive per-token nonlinear logit readout (\texttt{LN+Linear+SiLU+Linear}$\to 1$ on all 8 query tokens) alongside the shared \texttt{Linear(640->80)} head. \\
\rowcolor{blue!6}
S20 & \texttt{w5\_session\_015} & 116 & 0.830525 & +0.000185 & 1--5 &
Compute explicit field-level second-order interactions ($R$ weighted sum-square heads over $\{UU, II, UI\}$) on all 71 raw ID embeddings before \texttt{RankMixerNSTokenizer}. \\
\rowcolor{blue!6}
S21 & \texttt{w6\_session\_024} & 120 & 0.830559 & +0.000034 & 1--5 &
Emit frozen leave-one-day-out smoothed CVR log-odds and exposure-count stats via zero-init rank-4 projection for deleted channels (\texttt{seq\_b:69}, \texttt{seq\_c:29}, \texttt{seq\_c:47}). \\
\rowcolor{blue!6}
S22 & \texttt{w6\_session\_025} & 123 & 0.830614 & +0.000056 & 1--5 &
Extend only the hashed candidate-collision reader (\texttt{sdim\_pool}) beyond the newest-$K$ cap with a strided older-event tail while holding the dense window fixed. \\
\rowcolor{blue!6}
S23 & \texttt{w5\_session\_021} & 132 & 0.830713 & +0.000098 & 1--5 &
Add explicit weight-tied cross-tower match (parameter-free cosine plus shared low-rank dot product) on raw shared-space \texttt{user\_dense} and \texttt{item\_dense} blocks. \\
\midrule
\rowcolor{yellow!9}
S24 & \texttt{w2\_session\_032} & 142 & 0.830767 & +0.000054 & 1, 2, 5 &
Examination-gated asymmetric DML coupling: reweight each peer's agreement loss by a bounded softmax of its own per-row label residual. \\
\rowcolor{yellow!9}
S25 & \texttt{w1\_session\_026} & 144 & 0.830805 & +0.000038 & 1, 2 &
Covariance-matched sparse re-draw at epoch-boundary cold restarts: sample fresh rows as $ZM^{a/2}$ from trained-row second moment $M$, rescaled to Xavier energy. \\
\midrule
\rowcolor{green!9}
S26 & \texttt{w2\_session\_033} & 150 & 0.830895 & +0.000090 & 1 &
Compose three disjoint peer mechanisms onto \texttt{w1\_session\_026}: per-site FFN multipliers (\texttt{w0\_session\_019}), age-windowed DIN sub-pools (\texttt{w5\_session\_020}), and wipe-exempt spectral co-occurrence embeddings for \texttt{seq\_c:29} (\texttt{w3\_session\_033}). \\
\bottomrule
\end{tabular*}
\end{table*}

\subsection{Stagewise Analysis and Cross-Agent Relay}
\label{app:competition-relay}

The trajectory illustrates how \sys{} compounds heterogeneous improvements over
a deep 26-step lineage: early stages condition dense inputs and supervision
objectives (S1--S4), mid-trajectory stages enrich sequence tokenization,
target-aware pooling, and feature-wise nonlinear warps (S5--S15), and later
stages combine $N{=}2$ deep mutual learning (S16, $+0.000719$), full-history
hashed attention (S17, S22), Newton--Schulz orthogonalized dense momentum via
\texttt{D-Muon} (S18, $+0.000590$), raw field- and tower-level interactions
(S20, S23), residual-gated peer coupling and covariance-matched sparse restarts
(S24--S25), and finally cross-branch composition of three disjoint sibling
mechanisms at evaluation~150 (S26, $+0.000090$).

\Cref{fig:comp_best_path_relay} visualizes both winning lineages as
cross-agent relays over cumulative evaluations, directly instantiating the
decentralized coordination mechanism in \Cref{sec:sys_parallel}. Neither
winning model is produced by an isolated agent: the 8-step preliminary-round
path spans five research agents with four cross-agent handoffs
(\texttt{W6} $\to$ \texttt{W1} $\to$ \texttt{W7} $\to$ \texttt{W4} $\to$ \texttt{W3}),
and the 26-step final-round path draws directly on all eight parallel research
agents (\texttt{W0}--\texttt{W7}) with 20 cross-agent handoffs across 25 step
transitions (80\%). Both major regime shifts and late-stage refinements rely on rapid
peer inheritance---for example, \texttt{W3} forks \texttt{W1}'s InfoNCE model
(S14) to introduce $N{=}2$ deep mutual learning (S15--S16), \texttt{W2}
immediately extends \texttt{W3}'s checkpoint with full-history hashed attention
and \texttt{D-Muon} (S17--S18), six agents alternate across S19--S25, and
\texttt{W2} closes the run at S26 by integrating disjoint mechanisms authored
by \texttt{W0}, \texttt{W5}, and \texttt{W3} onto \texttt{W1}'s checkpoint.

\subsection{Top-5 Candidate and Lineage Details}
\label{app:competition-final-top5}

\Cref{tab:app-comp-audit} reports the five highest-scoring candidates across the
150 final-round evaluations alongside their session identifiers, post-prefix
lineage segments beyond S23 (\texttt{w5\_session\_021}, evaluation~132, AUC
$0.830713$), and distinguishing technical mechanisms; aggregate results and the
complete 26-step Top-1 path (S0--S26) appear in \Cref{sec:comp_final} and
\Cref{tab:comp_final_best_path}. $\Delta$AUC is measured against the inherited
starting point of $0.824934$. Depth counts primary \texttt{forked\_from} edges
from S0, and evaluation indices follow recorded timestamp order among scored
candidates.

\begin{table*}[tb]
\centering
\caption{Final-round internal Top-5 candidates across 150 evaluations and
         post-prefix lineage distinctions beyond S23
         (\texttt{w5\_session\_021}).}
\label{tab:app-comp-audit}
\footnotesize
\setlength{\tabcolsep}{3.5pt}
\begin{tabular*}{\textwidth}{@{\extracolsep{\fill}}r l r r c r >{\raggedright\arraybackslash}p{0.45\textwidth}@{}}
\toprule
Rank & Session & AUC & $\Delta$AUC & Depth & Eval &
Post-prefix path and mechanism beyond S23 \\
\midrule
1 & \texttt{w2\_session\_033} & 0.830895 & +0.005960 & 26 & 150 &
\texttt{S23} $\rightarrow$ \texttt{S24} $\rightarrow$ \texttt{S25} $\rightarrow$
\texttt{w2\_session\_033}: merges per-site FFN expansion multipliers
(\texttt{w0\_session\_019}), age-windowed DIN sub-pools
(\texttt{w5\_session\_020}), and wipe-exempt frozen spectral co-occurrence
embeddings for \texttt{seq\_c:29} (\texttt{w3\_session\_033}). \\
2 & \texttt{w1\_session\_026} & 0.830805 & +0.005870 & 25 & 144 &
\texttt{S23} $\rightarrow$ \texttt{S24} $\rightarrow$ \texttt{S25}:
covariance-matched sparse embedding re-draw ($ZM^{a/2}$) from the table's
trained-row second moment $M$ at epoch-boundary cold restarts. \\
3 & \texttt{w4\_session\_034} & 0.830789 & +0.005855 & 25 & 145 &
\texttt{S23} $\rightarrow$ \texttt{w4\_session\_033} $\rightarrow$
\texttt{w4\_session\_034}: frozen per-block orthogonal dense rotation
(\texttt{w4\_session\_033}, AUC $0.830756$, eval~139) followed by full-coverage
hashed embedding recovery of skipped \texttt{user\_int} \texttt{fid~116}. \\
4 & \texttt{w3\_session\_037} & 0.830779 & +0.005845 & 24 & 141 &
\texttt{S23} $\rightarrow$ \texttt{w3\_session\_037}: group-pooled
\texttt{Adagrad} second-moment accumulator across $s$ adjacent embedding
coordinates, rebuilt at each epoch cold restart. \\
5 & \texttt{w2\_session\_032} & 0.830767 & +0.005833 & 24 & 142 &
\texttt{S23} $\rightarrow$ \texttt{S24}: examination-gated asymmetric DML
coupling that reweights peer agreement by a bounded softmax of per-row label
residuals. \\
\bottomrule
\end{tabular*}
\end{table*}
\FloatBarrier

\end{document}